%% file: main.tex
\documentclass[10pt,twocolumn,letterpaper]{article}
\usepackage[T1]{fontenc}
\usepackage[pagenumbers]{cvpr}
\usepackage{cuted}
\usepackage{caption}
\usepackage{booktabs}
\usepackage{multirow}
\usepackage{amsmath,amssymb}
\usepackage{graphicx}
\usepackage{xspace}
\usepackage{tikz}
\usetikzlibrary{positioning,arrows.meta,fit,calc,backgrounds}
\definecolor{cvprblue}{rgb}{0.21,0.49,0.74}
\usepackage[pagebackref,breaklinks,colorlinks,allcolors=cvprblue]{hyperref}
\usepackage[capitalize]{cleveref}
\crefname{section}{Sec.}{Secs.}
\Crefname{section}{Section}{Sections}
\crefname{table}{Tab.}{Tabs.}
\Crefname{table}{Table}{Tables}
\input{figures/snapfig}
\input{sections/names}
\input{sections/numbers}
\input{sections/numbers_extra}\input{sections/numbers_fly}
\input{sections/numbers_retrain}
\input{sections/numbers_focal}\input{sections/numbers_tuned}\input{sections/numbers_new}\input{sections/numbers_reread}\input{sections/numbers_seeds}\input{sections/numbers_metric}\input{sections/numbers_flick2}\input{sections/refs_supp}
\input{sections/numbers_disp}\input{sections/numbers_shift}\input{sections/numbers_focal_extra}\input{sections/numbers_flick_all}\input{sections/numbers_exp16}\input{sections/numbers_exp17}\input{sections/numbers_figs}
\title{\vspace{-.48in}\papertitle\vspace{-6pt}}
\input{authors}
\begin{document}
\twocolumn[{%
\renewcommand\twocolumn[1][]{#1}%
\maketitle
\input{sections/floats/teaser}
}]
\begingroup\renewcommand\thefootnote{*}\footnotetext{Equal contribution.}\endgroup
\input{sections/0_abstract}\par
\input{sections/1_intro}
\input{sections/2_related}
\input{sections/3_method}

\input{sections/4_experiments}
\input{sections/5_conclusion}\par
{\small\input{main.bbl}}

\clearpage
\renewcommand{\thetitle}{\papertitle}\maketitlesupplementary
\appendix
\setcounter{table}{0}\setcounter{figure}{0}\setcounter{equation}{0}
\renewcommand{\thetable}{S\arabic{table}}\renewcommand{\thefigure}{S\arabic{figure}}\renewcommand{\theHtable}{S\arabic{table}}\renewcommand{\theHfigure}{S\arabic{figure}}\renewcommand{\theHequation}{S\arabic{equation}}

\section{Architecture}
\label{sec:s-arch}

\paragraph{Correction network.}
The U-Net has four levels at $1$, $1/2$, $1/4$ and $1/8$ of the input grid with 64, 128, 256 and 384 channels.
A block consists of two $3{\times}3$ convolutions with group normalization~\cite{wu2018groupnorm} and GELU~\cite{hendrycks2016gelu}, and a residual connection.
The input has 12 channels: the frame (3), the base log depth minus its median (1), the gradient of the base log depth (2), and the differences between the base log depth and its local minimum and maximum at radii of 2, 4 and 8 pixels (6).
The output layer is initialized to zero, so that the untrained network leaves the base depth unchanged.

\paragraph{Image features.}
DINOv3 ViT-B/16~\cite{simeoni2026dinov3} receives a resized frame. At 240p, 360p and 480p, neighboring tokens are about 16, 14 and 12 pixels apart in the input frame of \method.
The patch tokens after blocks 3, 6, 9 and 12 are normalized, projected by $1{\times}1$ convolutions to 64, 128, 256 and 384 channels and resampled to the four levels, with the shallowest block at the finest level.

\paragraph{Learned upsampling.}
The network that predicts the six coefficients of the scores
\begin{equation}
  s_i = \theta_i^{\top}\big(1, r_i^x, r_i^y, (r_i^x)^2, (r_i^y)^2, r_i^x r_i^y\big)
  \label{eq:s-score}
\end{equation}
has 78{,}278 parameters, and the scores are multiplied by $\gamma=12$.
The displacement layer is one $3{\times}3$ convolution with 1{,}731 parameters.
Its offset is $6\tanh(\cdot)$ output pixels, and the bias of its blend weight is initialized to $-4$.

\paragraph{Return to the base depth.}
A pixel lies on a boundary of the refined map $D$ if its depth and that of a direct neighbor differ by more than a factor of 1.05.
Let $d(x)$ be the distance from $x$ to the nearest such pixel. The weight is $\omega(x)=\min(1,\max(0,(12-d(x))/8))$, which is 1 up to a distance of 4 pixels and 0 beyond 12 pixels. The distances refer to maps with a height of 540 pixels and are scaled proportionally for other sizes.
These values were chosen on videos that are used neither for training nor for evaluation. The step takes \nNearMs{}~ms per frame.

\section{Training}
\label{sec:s-train}

\paragraph{Losses.}
Let $e=D-\tilde\ell$ be the difference between the output, which is a log depth, and the training target on valid pixels, and let $e^{(j)}$ be this difference after applying $2{\times}2$ average pooling $j$ times. The main loss is
\begin{align}
  \mathcal{L}_\mathrm{d} ={}& \operatorname{mean}|e| + \sum_{j=0}^{2}\Big(\operatorname{mean}\big|\partial_x e^{(j)}\big| + \operatorname{mean}\big|\partial_y e^{(j)}\big|\Big) \nonumber\\
  &+ 0.02\,\mathcal{L}_\mathrm{pair}.
\end{align}
The boundary loss $\mathcal{L}_\mathrm{pair}$ compares the differences $\Delta g$ and $\Delta D$ between neighboring pixels in the ground truth and in the output, both in log depth.
Let $\tau=\log 1.05$ and $\bar g=\min(|\Delta g|,\log 1.25)$. The set $\mathcal{E}_{+}$ contains the boundary pairs with $|\Delta g|\ge\tau$, and $\mathcal{E}_{0}$ contains the pairs with $|\Delta g|<\tau/2$ that are at most one pixel away from a boundary pair. The loss is averaged over horizontal and vertical pairs:
\begin{align}
  \mathcal{L}_\mathrm{pair} ={}& \tfrac{1}{\tau}\operatorname*{mean}_{\mathcal{E}_{+}} \max\!\big(0,\ \bar g - \operatorname{sign}(\Delta g)\,\Delta D\big) \nonumber\\
  &+ \tfrac{0.25}{\tau}\operatorname*{mean}_{\mathcal{E}_{0}} \max\!\big(0,\ |\Delta D| - \tau/2\big).
\end{align}
The blend weight $\beta$ is supervised with a binary cross-entropy loss, weighted by 0.1. Its target is $\operatorname{sigmoid}((2-d)/0.5)$, where $d$ is the distance in pixels to the nearest ground-truth boundary.

\paragraph{Schedule.}
\Cref{tab:s-schedule} lists the training phases. The first two use the depth of a version of VGGT that we fine-tuned for video and are shared by both sets of weights. The others use the depth of \pif.
VGGT was fine-tuned for 42{,}000 iterations on PointOdyssey~\cite{zheng2023pointodyssey}, Dynamic Replica~\cite{karaev2023dynamicstereo}, Kubric~\cite{greff2022kubric}, Waymo~\cite{sun2020waymo}, DL3DV~\cite{ling2024dl3dv}, MVS-Synth~\cite{huang2018deepmvs} and ScanNet++~\cite{yeshwanth2023scannetpp}.
Each phase uses AdamW with a weight decay of 0.01, gradient clipping at a norm of 1, batches of eight crops, 100 warm-up iterations (200 in the first phase) and a cosine decay to 5\% of the peak learning rate.
When ViT-B replaces the larger image encoder, the four projections of the image features are randomly initialized, and their learning rate is multiplied by 1.25.
In the last phase for 480p, the base depth of half of the crops is first downsampled by a factor of 2 to 4 and upsampled again, while the target stays the same.
Half of the batches use crops of $384{\times}384$ pixels as input. For the other half, the frame and the base depth are downsampled by a factor drawn from $\{1.25, 1.5, 2, 3\}$.

The version trained on \pif alone is trained once, in two phases of 12{,}000 iterations each, with all trainable parts randomly initialized.
The variants of the ablation study in the main text, including the full model, are trained in the same way for one phase of 12{,}000 iterations, at input heights of 240 and 360 pixels. Each is trained three times with different random seeds; within one run, all variants see the same samples in the same order. Their scores are averaged over \pif, Depth Anything~3, MoGe-3 and \hp H+.
\Cref{tab:s-train} lists the training clips.

\begin{table}[t]
  \centering\footnotesize
  \setlength{\tabcolsep}{2.4pt}
  \input{tables/s_schedule}
  \caption{\textbf{Training phases.} The first two are shared by both sets of weights; the others belong to the set for 240p and 360p or to that for 480p. Encoder: DINOv3 ViT-L/16 or ViT-B/16. Correction only: only the correction network is trained. Coarser: half of the base depth maps are downsampled further.}
  \label{tab:s-schedule}
\end{table}

\paragraph{Point refinement.}
A third upsampling step, in which a small network re-estimates the depth of selected pixels near a boundary, as in PointRend~\cite{kirillov2020pointrend}, does not improve \method.
On training clips, F1 is higher without it. On photographs that are not part of the evaluation, recall is lower without it, because the step also produces many additional edges.
\method therefore omits it. The weights for 480p were trained with this step, which is disabled at test time. Training them without it increases F1 on the same clips but slightly lowers recall on the photographs.

\begin{table}[t]
  \centering\footnotesize
  \input{tables/s_train}
  \caption{\textbf{Training clips.} All datasets are synthetic.}
  \label{tab:s-train}
\end{table}

\paragraph{Training with a single base model.}
\Cref{tab:scratch} gives the F1 of the version trained on \pif alone. At 240p and 360p, it is close to that of \method, which is trained on the depth of both the fine-tuned VGGT and \pif. At 480p, it is slightly lower for every base model. On \pif itself, which the table does not list, this version reaches an F1 of \nScrPi{} at 480p, compared with \nScrPiO{} for \method.

\input{sections/floats/scratch}

\section{Evaluation protocol}
\label{sec:s-eval}

\paragraph{Inputs.}
Frames are downsampled with area interpolation. In the 480p setting, the frames of Sintel ($872{\times}436$ pixels, $1024{\times}436$ for the standard depth metrics) and KITTI ($1242{\times}375$ pixels) are smaller and are upsampled to a height of 480 pixels for all methods.
The same applies to \nSmallPh{} of the 3{,}670 photographs. Without them, no value of the photo recall changes by more than \dSmallPh{} points.
Each base model then applies the resizing of its official code: 518 pixels on the longer side for VGGT, 504 pixels on the longer side for Depth Anything~3, and the default resolution level for MoGe-3. For \hp, both sides are rounded to multiples of 16; H+ and L denote its versions with a ViT-H+ and a ViT-L backbone.
When \pif is combined with \method, 16:9 frames are resized to $432{\times}240$, $512{\times}288$ and $672{\times}368$ pixels at 240p, 360p and 480p. At 240p and 360p, the longer side of a very wide frame is limited to 592 pixels. At 480p, we instead limit the range of the positions, as described below. The same input sizes are used for \pif without \method, except in the comparison of complete systems, where \pif alone uses its default sizes of $432{\times}240$, $640{\times}368$ and $848{\times}480$. \method itself receives the frames at $424{\times}240$, $640{\times}360$ and $856{\times}480$. The input frames of $\pi^3$ have at most 255{,}000 pixels, as in its official code.

\paragraph{Positions in \pif at 480p.}
The depth decoder of \pif encodes the position of every image patch by its pixel coordinates.
For wide frames at 480p, these coordinates exceed the range of the smaller inputs, and without a correction, AbsRel on Sintel and KITTI is higher than at 360p although the input shows more detail.
If the longer side $L$ of the input exceeds 592 pixels, we therefore scale the positions of the patch centers by $592/L$ in both directions, in the frame attention and in the readout of the decoder. The frame, the weights and the amount of computation stay the same. The limit of 592 pixels was chosen on videos that are not part of the evaluation. It lowers the AbsRel of \pif with \method at 480p from \nStdPosSinOff{} to \nStdPosSinOn{} on Sintel and from \nStdPosKitOff{} to \nStdPosKitOn{} on KITTI, and the boundary F1 rises slightly, from \nStdPosFOff{} to \nStdPosFOn. The frames of Bonn and NYUv2 are not affected. We use the limit for \pif with \method and for \pif as a base model, but not for \pif alone as a complete system.

\paragraph{Refiner of \pif and depth of the sky.}
\pif contains a depth refiner of its own. It is disabled when \pif serves as a base model, since \method takes its place, and it is used when \pif alone is compared as a complete system. Its \nPiRefM{} million parameters are therefore not counted for \pif with \method.
The depth that \hp predicts for the sky can be far larger than the median depth. Before a refinement method is applied to it, and for the standard depth metrics, depth beyond 30 times the median of the sequence is clamped.
Depth on Spring is compared with ground truth resampled to the pixel centers of the frames.

\paragraph{Boundary scores.}
F1, precision and recall follow the official code of Depth Pro, including its weights for the ten thresholds. Scores are averaged over the frames of a sequence, over the sequences of a dataset and over the five datasets.
$\delta_1$ is the share of valid pixels with $\max(\hat d/d,\,d/\hat d)<1.25$, where $d$ is the true depth and $\hat d$ is the predicted depth, multiplied by one scale factor per sequence so that the medians agree.
Confidence intervals are the 2.5th and 97.5th percentiles of 1{,}500 paired bootstrap samples, in which the sequences or photographs are drawn within each dataset.

\paragraph{Accuracy of the entire depth map.}
For AbsRel, $\delta_1$ and the related metrics, we follow the protocols of earlier work on video depth~\cite{zhang2025monst3r,wang2025cut3r,wang2026pi3} and compute the metrics with the official code of CUT3R~\cite{wang2025cut3r}.
We use 14 sequences of the final pass of Sintel, evaluated up to a depth of 70~m; five sequences of Bonn with 110 frames each; the 13 validation sequences of the KITTI depth benchmark~\cite{uhrig2017sparsity} with up to 110 frames each; and the 654 test images of NYUv2.
The predicted depth of each sequence, or of each NYUv2 image, is multiplied by a single scale factor that aligns it with the ground truth. Results are averaged over sequences or images, weighted by the number of valid pixels.
As with the other metrics, the frames are first resized to 240p, 360p or 480p. Here, \pif, VGGT and $\pi^3$ receive all frames of a sequence at once.

\paragraph{Runtime.}
We report the median of at least nine runs on an otherwise idle RTX~5090.
The return to the base depth was timed separately and is included. The models receive up to 32 frames per forward pass; for the accuracy of complete systems, \pif processes each sequence in a single pass. Timing starts when 32 frames of $960{\times}540$ pixels are on the GPU, before they are downsampled to the input size, and ends when depth maps of the same size are on the GPU. Depth Anything~3 and MoGe-3 process eight images per pass.
Every model is timed with and without compilation, and the faster result is reported.

\section{Results per dataset}
\label{sec:s-sets}
\Cref{tab:s-sets} splits the F1 of the five base models by dataset, and \cref{tab:s-pr} gives precision, recall and $\delta_1$, on the subset of up to five frames per sequence used in the main text.
\method changes $\delta_1$ by at most \dDeltaMax{} points.

F1 improves on every dataset, for every base model and every resolution. The smallest gain, that for \hp H+ on Monkaa at 480p, is not statistically significant.
Some of the datasets were used to train base models: Monkaa and Spring for \pif, and Monkaa and UrbanSyn for \hp.

As a complete system on all frames, \pif with \method has a higher F1 than \hp H+ on every dataset at every resolution (\cref{tab:s-setsall}). The smallest lead, \dAllLeadMin{} points on Spring at 480p, is not statistically significant.

\begin{table*}[t]
  \centering\footnotesize
  \setlength{\tabcolsep}{6.6pt}
  \input{tables/s_sets}
  \caption{\textbf{Boundary F1 per dataset} (Sintel, Monkaa, Spring, UnrealStereo4K, UrbanSyn). Better values are bold.}
  \label{tab:s-sets}
\end{table*}

\begin{table}[t]
  \centering\footnotesize
  \setlength{\tabcolsep}{2.95pt}
  \input{tables/s_pr}
  \caption{\textbf{Precision, recall and $\delta_1$}, mean of the five datasets. Better values are bold.}
  \label{tab:s-pr}
\end{table}

\begin{table}[t]
  \centering\footnotesize
  \input{tables/s_setsall}
  \caption{\textbf{Boundary F1 per dataset on all frames} for \hp H+ and for \pif with \method (ours). Better values are bold.}
  \label{tab:s-setsall}
\end{table}

\Cref{tab:s-syspr} gives precision and recall of \hp H+ and of \pif with \method on all frames.

\begin{table}[t]
  \centering\footnotesize
  \input{tables/s_syspr}
  \caption{\textbf{Precision and recall on all frames.} Tuned: fine-tuned by us (\cref{sec:s-tuned}).}
  \label{tab:s-syspr}
\end{table}

\paragraph{Photographs with measured depth.}
iBims-1~\cite{koch2018ibims} contains 100 photographs of indoor scenes with dense depth from a laser scanner. We compute the boundary F1 as on the videos, between neighboring pixels that both have a valid depth, and average it over the photographs (\cref{tab:s-ibims}).
\method raises the F1 of every base model at every resolution, by \ibGainMin{} to \ibGainMax{} points. With the mean of the three training runs of \cref{sec:s-refiners}, the 95\% confidence interval of the gain lies above zero in all cases.
For VGGT, \pif and Depth Anything~3, both precision and recall rise. For MoGe-3 and \hp H+, the gain comes mainly from the recall: the precision of MoGe-3 falls at all resolutions and that of \hp H+ at 360p and 480p.
As a complete system, \pif with \method outperforms \hp H+ by \ibLeadA{} points at 240p and \ibLeadB{} points at 360p. At 480p, \hp H+ is better by \ibLeadC{} points.

\begin{table*}[t]
  \centering\footnotesize
  \setlength{\tabcolsep}{6.6pt}
  \input{tables/s_ibims}
  \caption{\textbf{Boundary accuracy on iBims-1}, 100 photographs with measured depth. For \method: first training run. Tuned: fine-tuned by us (\cref{sec:s-tuned}). Better values are bold.}
  \label{tab:s-ibims}
\end{table*}

\Cref{tab:s-ibims-ref} compares \method with other refinement methods on these photographs, with the settings of \cref{sec:s-refiners}.
On average, \method has the highest recall, and its F1 is higher than that of Prior Depth Anything for every base model and resolution.
For the three base models that it has not seen during training, its F1 is on par with that of Prompt Depth Anything, which is trained on indoor scenes. For VGGT and \pif, whose depth contains the fewest of these boundaries, Prompt Depth Anything is better.
Averaged over the five video datasets and iBims-1, \method has the highest F1 for every base model and resolution, on average \ixOurs{} compared with \ixPrompt{} for Prompt Depth Anything.

\begin{table*}[t]
  \centering\footnotesize
  \setlength{\tabcolsep}{4.6pt}
  \input{tables/s_ibims_ref}
  \caption{\textbf{Refinement methods on iBims-1.} For \method: mean of three training runs. HairGuard$^{\dagger}$ is our reimplementation; version A is trained on our data (\cref{sec:s-refiners}). Best values are bold.}
  \label{tab:s-ibims-ref}
\end{table*}

\section{Individual boundaries}
\label{sec:s-edges}
The analysis of individual boundaries uses 1.87 million boundary points from the ground truth of all five datasets.
At these points, the depth changes by more than a factor of 1.1, and there is no second boundary within four pixels.
\Cref{tab:s-edges} compares \method with Prompt Depth Anything at 360p.
Its last two columns count flying pixels. On a line of ten pixels across the boundary, these are the pixels whose log depth lies between 20\% and 80\% of the change from one surface to the other. This count is limited to boundaries that are present both in the base depth and after \method.

\begin{table}[t]
  \centering\footnotesize
  \setlength{\tabcolsep}{2.35pt}
  \input{tables/s_edges}
  \caption{\textbf{Individual boundaries at 360p.} Boundaries that are missing in the base depth, which retains less than 30\% of the true depth change (\% of all boundaries); boundaries preserved (\% of those present in the base depth) and restored (\% of those missing) by Prompt Depth Anything (Prompt) and by \method (ours); flying pixels per boundary.}
  \label{tab:s-edges}
\end{table}

\paragraph{Flying pixels in the figures.}
Figures 1 to 3 of the main text mark flying pixels by the same rule.
In Figs.~2 and~3, the two surfaces are those of the ground truth.
The video in Fig.~1 has no ground truth. There, we take the smallest and the largest predicted depth on a horizontal or vertical line of 11 pixels around each pixel. They must differ by more than a factor of 1.25, and the smaller one must lie within this factor of the depth of the horse.
For better visibility, the marked pixels are drawn larger. Points beyond 2.6 times the depth of the horse are not shown.

In the example of Fig.~1, the number of flying pixels falls by \flyHorse{}\%. We also count them by the same rule in all frames of the five datasets that contain at least 1{,}000 such pixels. On average, their number falls by \flyAllVg{}\% for VGGT, \flyAllPi{}\% for \pif, \flyAllDa{}\% for Depth Anything~3 and \flyAllHp{}\% for \hp H+, and it rises by \flyAllMoUp{}\% for MoGe-3.
These changes are smaller than those per boundary in \cref{tab:s-edges} because \method also adds boundaries that the base depth lacks. Where the base depth already has a discontinuity, \flyJumpMin{} to \flyJumpMax{}\% of the flying pixels disappear. The boundaries that \method adds bring new ones, \flyNewMin{} to \flyNewMax{}\% of the original number.

\paragraph{Pixels near boundaries.}
\Cref{tab:s-outline} covers all valid pixels within three pixels of a boundary, where the true depths of two neighbors differ by more than a factor of 1.25. Each of these pixels belongs to one of the two surfaces that meet there.
A pixel counts as correct if its predicted log depth deviates from the true one toward the other surface by less than 20\% of the step between the two surfaces, as wrong if it deviates by more than 80\%, and as between the surfaces otherwise. We use the frames of \cref{sec:s-sets} and the per-sequence scale of \cref{sec:s-eval}.
With \method, the share of correct pixels rises for every base model at every resolution, on average by \olGainMin{} to \olGainMax{} points, and the mean error of the log depth falls by \olErrMin{} to \olErrMax{}\%.
There are two exceptions: the log error of \hp H+ stays about the same, and the AbsRel near the boundaries rises for \hp H+ and slightly for MoGe-3.
Even with \method, \olRestMin{} to \olRestMax{}\% of these pixels are not on the correct surface. This share includes objects whose depth is wrong as a whole, which \method does not correct.

\begin{table*}[t]
  \centering\footnotesize
  \setlength{\tabcolsep}{2.9pt}
  \input{tables/s_outline}
  \caption{\textbf{Pixels within three pixels of a boundary}: share on the correct surface, between the two surfaces and on the wrong surface (\%), mean absolute error of the log depth, and AbsRel. Better values are bold.}
  \label{tab:s-outline}
\end{table*}

\paragraph{A constant spatial shift of the base depth.}
The depth maps of VGGT, \pif and Depth Anything~3 are shifted in the image plane by a constant 0.2 to 0.6 cells of the model's output grid along each axis, as measured on 42 clips of the training datasets.
Correcting this shift, without any network, raises the F1 of the base models by \shBaseMin{} to \shBaseMax{} points, which is \shShareMin{} to \shShareMax{}\% of the gain of \method (\cref{tab:s-shift}).
The F1 of \method changes by at most \shSnapAbs{} points.
Prompt Depth Anything also benefits: the lead of \method over it falls from \shLeadOldMin--\shLeadOldMax{} to \shLeadMin--\shLeadMax{} points.

\begin{table*}[t]
  \centering\footnotesize
  \setlength{\tabcolsep}{4.6pt}
  \input{tables/s_shift}
  \caption{\textbf{Boundary F1 before (\emph{as is}) and after (\emph{moved}) a constant spatial shift of the base depth is removed.} Share of the gain: fraction of the gain of \method that is obtained by removing the shift alone. Prompt: Prompt Depth Anything. MoGe-3 and \hp H+ (not listed) have no shift. Brackets: 95\% bootstrap confidence intervals over the sequences; those for the lead \emph{as is} are given in \cref{tab:s-ci}. All values use the first training run of \method.}
  \label{tab:s-shift}
\end{table*}

\paragraph{Pixels without ground truth.}
Our scores treat pixels without ground truth as very close to the camera, so the border of a region without ground truth counts as a boundary. If only pairs of pixels with ground truth are counted, \method still has the highest F1 among the scored methods for all base models and resolutions, \vpLeadMin{} to \vpLeadMax{} points above the second-best one. HairGuard was scored in this way only on VGGT, \pif and Depth Anything~3. One result changes sign: with \hp H+ at 480p on the eight sequences of Monkaa, \method is \vpMonkHpC{} points below the base model.

\section{Refinement methods}
\label{sec:s-refiners}

\paragraph{Input format.}
We test Prior Depth Anything and Prompt Depth Anything with the frame at its input size and upsampled to the output size, and Prompt Depth Anything also with log depth.
For all sizes and base models, we use the variant with the highest F1 in a preliminary comparison at 360p. Both methods work best with the upsampled frame. Prompt Depth Anything also works better with log depth than with linear depth, by 0.3 to 1.4 points.
For HairGuard, of which we train two versions (see below), version A works better with the upsampled frame and version B with the frame at its input size. On photographs, both versions receive the upsampled frame.
For MonoManiac, the best of six variants uses the input size of the official code, the upsampled frame, and a depth map scaled to a median of 2.5~m. The scaling is needed because the method separates points by their distance in meters. MonoManiac also receives the true focal length of the camera on the videos and on iBims-1, and a field of view of $60^\circ$ on the photographs whose focal length is unknown.

\paragraph{Upsampling without training.}
Joint bilateral upsampling~\cite{kopf2007joint} and the guided filter~\cite{he2013guided} receive the same base depth in log space, and the upsampled frame as the guide image.
One setting per method, chosen by the F1 on 125 of the training clips, is used for all base models and sizes. Joint bilateral upsampling uses a spatial standard deviation of 2 input pixels, a color standard deviation of 0.05 and a radius of 4 input pixels. The guided filter uses a radius of 4 output pixels and $\epsilon=10^{-5}$. Color values lie between 0 and 1.
\method outperforms the better of the two by \clFMin{} to \clFMax{} points in F1 and by \clPMin{} to \clPMax{} points in photo recall (\cref{tab:s-classic}).

\begin{table*}[t]
  \centering\footnotesize
  \setlength{\tabcolsep}{5.2pt}
  \input{tables/s_classic}
  \caption{\textbf{Upsampling methods without training} on the same frames and base depth as in \cref{tab:s-refiners}. Best values are bold.}
  \label{tab:s-classic}
\end{table*}

\paragraph{HairGuard.}
The reimplementation follows the description in the original paper and has 336 million parameters.
Version A is trained for 12{,}000 iterations on the data of \method, which itself is trained for 38{,}000 iterations for 240p and 360p.
With the same 12{,}000 iterations, \method reaches an F1 of \nSbEqA{} at 240p and \nSbEqB{} at 360p on average over the four base models of the ablation study, compared with \nHgEqA{} and \nHgEqB{} for version A.
Version B is trained for 70{,}000 iterations on composites of AM-2k foregrounds; the original recipe uses two further foreground sets.
Its boundaries move toward the outer end of the hair, as in its training labels. We also test version B on 250 photographs of P3M-500 at a size of 960 pixels, with the depth of Depth Anything~V2~\cite{yang2024depthanythingv2}. If the boundary is defined at an alpha value of 0.02, version B increases the recall by 12.1 points over the base depth; if it is defined at the steepest part of the matte, the recall decreases by 15.1 points.

\paragraph{MonoManiac.}
\input{sections/tol_reading}

\begin{table}[t]
  \centering\footnotesize
  \setlength{\tabcolsep}{4pt}
  \input{tables/s_tol}
  \caption{\textbf{Boundary F1 at 360p with a tolerance} of zero, one or two pixels between predicted and true boundaries. For \method: first training run. Best values are bold.}
  \label{tab:s-tol}
\end{table}

\begin{table*}[t]
  \centering\footnotesize
  \setlength{\tabcolsep}{5.45pt}
  \input{tables/refiners_full}
  \caption{\textbf{Refinement methods}, as in the main text but with version B of HairGuard$^{\dagger}$ (our reimplementation). Best values are bold, second-best underlined.}
  \label{tab:s-refiners}
\end{table*}

\paragraph{Refinement methods per dataset.}
\Cref{tab:s-refiners} repeats the comparison of the main text with both versions of HairGuard.
\Cref{tab:s-prompt} compares \method with Prompt Depth Anything on each dataset, and \cref{tab:s-ci} gives confidence intervals for the lead of \method over each method.
\method has the higher F1 in all cases but one, the depth of VGGT on Sintel at 480p.

\begin{table*}[t]
  \centering\footnotesize
  \setlength{\tabcolsep}{4.35pt}
  \input{tables/s_prompt}
  \caption{\textbf{Boundary F1 per dataset} (Sintel, Monkaa, Spring, UnrealStereo4K, UrbanSyn) for Prompt Depth Anything and \method (first training run). Best values are bold.}
  \label{tab:s-prompt}
\end{table*}

\begin{table*}[t]
  \centering\footnotesize
  \setlength{\tabcolsep}{4pt}
  \input{tables/s_ci}
  \caption{\textbf{Lead of \method over the other methods} in percentage points, with 95\% confidence intervals from a paired bootstrap over the sequences or the photographs, for the first training run of \method. HairGuard$^{\dagger}$ is our reimplementation.}
  \label{tab:s-ci}
\end{table*}

\paragraph{Photographs.}
\Cref{tab:s-photos} gives the photo recall per dataset.
\method has the highest recall on P3M-500 in all cases. On DIS5K, only Prompt Depth Anything with VGGT at 480p has a higher recall.
On AM-2k, a dataset of animals with fur, other methods are better in three of the 15 cases: Prompt Depth Anything with VGGT at 480p, MonoManiac with \hp H+ at 240p and version A of HairGuard with \hp H+ at 480p. Version B, which is trained on the training images of AM-2k, is never the best.

\begin{table*}[t]
  \centering\footnotesize
  \setlength{\tabcolsep}{5.9pt}
  \input{tables/s_photos}
  \caption{\textbf{Photo recall per dataset} (734 photographs in total). Best values are bold, second-best underlined. For \method: first training run. HairGuard$^{\dagger}$ is our reimplementation.}
  \label{tab:s-photos}
\end{table*}

\paragraph{Training runs with different random seeds.}
We repeat the entire training of \method twice with different random seeds and evaluate the new weights in the same way. The seed determines the initial weights and the order and augmentation of the training samples. Only the four layers that project the image features start from the same values in all runs.
\Cref{tab:s-seeds} gives the scores of the three runs, their mean and their standard deviation, which is at most \sdFMax{} points in F1 and \sdPMax{} points in photo recall.
Each run improves all base models at every resolution. In \sdCases{} of the 30 cases, even the lowest of the three scores is higher than that of the best other method in \cref{tab:s-refiners}. The exception is the photo recall for VGGT at 480p, where the lowest run reaches \sdLow{} and Prompt Depth Anything \sdLowPda.
The comparison of refinement methods in the main text and in \cref{tab:s-refiners} gives the mean. Unless stated otherwise, all other results use the weights of the first run. At 480p, this run has the highest scores of the three for all base models, on average \sdFHigh{} points in F1 and \sdPHigh{} points in photo recall above the mean.

\begin{table*}[t]
  \centering\footnotesize
  \setlength{\tabcolsep}{5.45pt}
  \input{tables/s_seeds}
  \caption{\textbf{Three training runs} of \method with different random seeds. The standard deviation is the sample standard deviation in percentage points.}
  \label{tab:s-seeds}
\end{table*}

\Cref{tab:s-sys-seeds} repeats the comparison of complete systems with the three runs. With both the public and the tuned \pif, each of the three runs has a higher F1, a higher photo recall and a lower AbsRel than \hp H+ at all three resolutions.

\begin{table*}[t]
  \centering\footnotesize
  \setlength{\tabcolsep}{4pt}
  \input{tables/s_sys_seeds}
  \caption{\textbf{Complete systems with \method, three training runs}: mean and sample standard deviation, on all frames and photographs. AbsRel is the mean over Sintel, Bonn, KITTI and NYUv2. Tuned: fine-tuned by us (\cref{sec:s-tuned}).}
  \label{tab:s-sys-seeds}
\end{table*}

\section{Disabling components after training}
\label{sec:s-parts}
The ablation study in the main text trains every variant from scratch. Here, we instead disable single components of the final model (\cref{tab:parts}), also at 480p: the image features are set to zero, convex upsampling is replaced by bilinear interpolation, and the displacement is left out. This shows how much the trained network relies on each component.
At 240p and 360p, the learned upsampling again contributes most to F1; at 360p, F1 drops by \pBilB{} points without it. At 480p, F1 drops more without the image encoder.
Without the displacement, F1 falls at all three resolutions, whereas photo recall rises at 360p and 480p. A variant that is trained without this step from the beginning loses little, however, as the ablation study in the main text shows.
The final weights benefit slightly from the displacement. We repeated their last training phase without it. F1 on 125 of the training clips is then \ndFlow{} points lower with the weights for 240p and 360p and \ndFhigh{} points lower with those for 480p. Photo recall on 64 photographs that are not part of the evaluation is \ndPc{} to \ndPa{} points lower. The accuracy of the entire depth map hardly changes. The effect is small, and the earlier phases of both versions include the step. For 480p, both versions in this comparison are trained without the point refinement described in \cref{sec:s-train}.
Without the image encoder, F1 drops by \pNofeatB{} points at 360p. The network was never trained to work without these features.
Without the return to the base depth, the average AbsRel over the four datasets of \cref{sec:s-standard} is \roOffA{}, \roOffB{} and \roOffC{} at 240p, 360p and 480p instead of \roOnA{}, \roOnB{} and \roOnC{}, and F1 is at most \roF{} points higher.

\input{sections/floats/parts}

\section{Accuracy of the entire depth map}
\label{sec:s-standard}
\Cref{tab:s-standard-a,tab:s-standard-b} give the depth metrics at all three resolutions: AbsRel, the squared relative error (SqRel), the root mean square error of depth (RMSE, in meters) and of log depth (RMSE$_\mathrm{log}$), and $\delta_1$, $\delta_2$ and $\delta_3$, the shares of pixels whose depth is within a factor of $1.25$, $1.25^2$ and $1.25^3$ of the true depth. Other papers feed larger frames to the models, so their values can differ from ours.
On one sequence, \emph{temple\_3} of Sintel, the scale alignment of the official code fails for \hp H+ at 240p and 360p and for \hp H+ with \method at all three resolutions: the aligned depth is almost zero, $\delta_1$ is below 1\%, and AbsRel is about 1.
Without this sequence, the AbsRel of \hp H+ on Sintel is \nStdTplA{} at 240p, \nStdTplB{} at 360p and \nStdTplC{} at 480p, and with \method{} \nStdTplHA, \nStdTplHB{} and \nStdTplHC. \pif with \method reaches \nStdTplPiA, \nStdTplPiB{} and \nStdTplPiC{} on the same 13 sequences.
The averages over the four datasets are then \nStdNoTplHpA, \nStdNoTplHpB{} and \nStdNoTplHpC{} for \hp H+ and \nStdNoTplPiA, \nStdNoTplPiB{} and \nStdNoTplPiC{} for \pif with \method, so the ranking of the two systems does not depend on this sequence.
For \pif with \method, the input size matters most on Bonn, where its AbsRel is higher than that of \hp H+ at 240p and 360p but lower at 480p.
If \pif receives frames of $320{\times}176$ instead of $432{\times}240$ pixels at 240p, the complete system takes \nMsSmall{}~ms per frame and reaches an F1 of \nSysFSmall. The AbsRel on Bonn is then lower (\nStdBonS{} instead of \nStdBonL), and that on the other three datasets is higher.
\Cref{tab:s-sysabs} adds the three complete systems of the main text that these tables do not contain: $\pi^3$, \pif with its own refiner, and \hp L.

\begin{table*}[t]
  \centering\footnotesize
  \setlength{\tabcolsep}{4.2pt}
  \input{tables/s_standard_a}
  \caption{\textbf{Depth metrics on Sintel and Bonn.} \pif: without its own refiner. Tuned: fine-tuned by us (\cref{sec:s-tuned}). Better values are bold.}
  \label{tab:s-standard-a}
\end{table*}

\begin{table*}[t]
  \centering\footnotesize
  \setlength{\tabcolsep}{4.2pt}
  \input{tables/s_standard_b}
  \caption{\textbf{Depth metrics on KITTI and NYUv2.} \pif: without its own refiner. Tuned: fine-tuned by us (\cref{sec:s-tuned}). Better values are bold.}
  \label{tab:s-standard-b}
\end{table*}

\begin{table*}[t]
  \centering\footnotesize
  \setlength{\tabcolsep}{5pt}
  \input{tables/s_sysabs}
  \caption{\textbf{AbsRel per dataset} for the complete systems that are not listed in \cref{tab:s-standard-a,tab:s-standard-b}.}
  \label{tab:s-sysabs}
\end{table*}

\section{Fine-tuning the base model}
\label{sec:s-tuned}
\method leaves the geometry of its base model almost unchanged. A more accurate geometry therefore requires a better base model.
We fine-tune \pif for low-resolution frames and leave \method unchanged.

\paragraph{Training.}
We add LoRA layers~\cite{hu2022lora} of rank 64 to the 18 blocks of the encoder and of rank 32 to the three blocks of the decoder, \tnTrained{} million parameters in total. After training, they are merged into the weights, so the size and the speed of the model stay the same.
The first term of the loss is the relative error of the predicted depth with respect to the ground truth, after alignment with one scale factor per clip. A second term keeps the log depth and its differences between neighboring pixels close to those of the public model, with a higher weight at depth boundaries and for single frames.
We use AdamW with a learning rate of $5{\times}10^{-5}$ and four clips of up to eight frames per iteration. For the final model, we average the weights over the last iterations.
The training data are \tnClips{} clips from the \tnDatasets{} sources of \cref{tab:s-tuned-data}. Input heights of 240, 360 and 480 pixels are used equally often, and 40\% of the training iterations use a single frame.

\paragraph{Checkpoint selection.}
The model is trained with one random seed, and its checkpoints are compared on eleven other datasets that are neither used for this training nor part of the evaluation of the depth (\cref{tab:s-tuned-choice}).
A checkpoint must lower AbsRel by at least 2\% on average at each resolution and by at least 1\% when the dataset that improves most is left out, and it must not be worse than the public \pif on single frames. In addition, the boundary F1 with \method may fall by at most 0.2 points on 72 further clips. The last checkpoint, after \tnUpdates{} iterations, was selected in this way.
A shorter training run of 1{,}000 iterations did not lower AbsRel on the evaluation data at 240p and 480p. Since the final training run was designed after we had seen this result, the evaluation data were used twice in this experiment.

\paragraph{Results.}
On Sintel, Bonn, KITTI and NYUv2, the AbsRel of \pif falls by \tnRelBaseA{}\% at 240p, \tnRelBaseB{}\% at 360p and \tnRelBaseC{}\% at 480p on average, and with \method by \tnRelSnapA{}\%, \tnRelSnapB{}\% and \tnRelSnapC{}\%. These values are the means of the relative changes on the four datasets. The large gain at 360p comes mostly from Bonn; without this dataset, AbsRel still falls at all three resolutions, by \tnRelBaseNoBonnMin{} to \tnRelBaseNoBonnMax{}\%.
With \method, the averages of the tuned model are \tnAvgRelMA, \tnAvgRelMB{} and \tnAvgRelMC, compared with \nStdAvgRelHpBA, \nStdAvgRelHpBB{} and \nStdAvgRelHpBC{} for \hp H+, which remains better on NYUv2 and, at 240p and 360p, on Bonn (\cref{tab:s-standard-a,tab:s-standard-b}).
With \method, the boundary F1 rises slightly, by \tnFChMin{} to \tnFChMax{} points, and the depth does not flicker more near boundaries (\cref{tab:s-flick}). Over all pixels whose true depth stays constant, the average flicker rises slightly, by up to \fxFlickAllMax{} percentage points, and the 95\% confidence intervals of this change include zero.
The gain is not uniform. On five of the eleven datasets in \cref{tab:s-tuned-choice}, AbsRel rises at one or more resolutions, on Argoverse~2 at all three. The table also gives the mean without 7-Scenes and ICL-NUIM, two datasets of static indoor scenes.
All focal lengths in the main text are estimated with the public \pif. With the features of the tuned model, the error of the same estimator on held-out clips of three data sources, averaged over \tnFocCells{} settings (source, resolution, and one or eight frames), changes from \tnFocPub{}\% to \tnFocTun{}\%.

\begin{table*}[t]
  \centering\footnotesize
  \setlength{\tabcolsep}{6pt}
  \input{tables/s_tuned_choice}
  \caption{\textbf{Change in AbsRel (\%) due to fine-tuning \pif}, measured on the datasets used for checkpoint selection. Negative values are better; increases are in italics.}
  \label{tab:s-tuned-choice}
\end{table*}

\begin{table*}[t]
  \centering\footnotesize
  \setlength{\tabcolsep}{5pt}
  \input{tables/s_tuned_data}
  \caption{\textbf{Training data for fine-tuning \pif.} Iterations: share of the training iterations. Per subset: the license differs between the parts of the dataset.}
  \label{tab:s-tuned-data}
\end{table*}

\section{Flicker}
\label{sec:s-flick}
\input{sections/flicker}

\input{sections/s_focal}

\input{sections/s_examples_figs}
\input{sections/s_metric}

\input{sections/s_examples}

\end{document}

%% file: figures/snapfig.tex
\definecolor{snapink}{HTML}{1F2933}\definecolor{snapblue}{HTML}{2F6DB5}\definecolor{snapfly}{HTML}{E85D1F}\definecolor{snapgrey}{HTML}{E9ECEF}
\newcommand{\ring}[3]{\draw[white, line width=2.0pt] (#1,#2) circle (#3); \draw[snapblue, line width=1.0pt] (#1,#2) circle (#3);}

%% file: sections/names.tex
\newcommand{\method}{SnapBack\xspace}
\newcommand{\pif}{$\pi^4$\xspace}
\newcommand{\hp}{Depth Pro~2\xspace}
\newcommand{\papertitle}{\method: Sharp Object Boundaries without Retraining the Depth Model}

%% file: sections/numbers.tex
\newcommand{\nVggtB}{6.5\xspace}
\newcommand{\nVggtHB}{21.9\xspace}
\newcommand{\nPiB}{7.6\xspace}
\newcommand{\nPiHB}{23.3\xspace}
\newcommand{\dMogeB}{7.7\xspace}
\newcommand{\dDpB}{6.8\xspace}
\newcommand{\nScrPi}{25.6\xspace}
\newcommand{\nScrPiO}{26.6\xspace}
\newcommand{\nKeepPdaMin}{88\xspace}
\newcommand{\nKeepPdaMax}{90\xspace}
\newcommand{\nKeepOursMin}{96\xspace}
\newcommand{\dGapMin}{3.6\xspace}
\newcommand{\dGapMax}{6.2\xspace}
\newcommand{\nMsSmall}{6.5\xspace}
\newcommand{\nNearMs}{0.04\xspace}
\newcommand{\nSysFSmall}{18.5\xspace}
\newcommand{\nSysHB}{18.9\xspace}
\newcommand{\nSysFB}{23.7\xspace}
\newcommand{\pBilB}{6.2\xspace}
\newcommand{\pNofeatB}{3.7\xspace}
\newcommand{\nDrawn}{38\xspace}
\newcommand{\nLack}{37\xspace}
\newcommand{\nBoBefore}{63\xspace}
\newcommand{\nHasAll}{97\xspace}
\newcommand{\nMsFB}{17.3\xspace}
\newcommand{\nMsHB}{20.5\xspace}
\newcommand{\dDeltaMax}{0.6\xspace}
\newcommand{\nSmallPh}{twelve\xspace}
\newcommand{\dSmallPh}{0.1\xspace}
\newcommand{\dTolMin}{9.8\xspace}
\newcommand{\dTolMax}{12.2\xspace}
\newcommand{\nStdBonS}{.050\xspace}
\newcommand{\nStdBonL}{.057\xspace}
\newcommand{\nStdTplA}{.243\xspace}
\newcommand{\nStdTplHA}{.244\xspace}
\newcommand{\nStdTplPiA}{.181\xspace}
\newcommand{\nStdTplB}{.217\xspace}
\newcommand{\nStdTplHB}{.218\xspace}
\newcommand{\nStdTplPiB}{.180\xspace}
\newcommand{\nStdTplC}{.217\xspace}
\newcommand{\nStdTplHC}{.217\xspace}
\newcommand{\nStdTplPiC}{.182\xspace}
\newcommand{\nStdPosSinOff}{.204\xspace}
\newcommand{\nStdPosSinOn}{.184\xspace}
\newcommand{\nStdPosKitOff}{.060\xspace}
\newcommand{\nStdPosKitOn}{.041\xspace}
\newcommand{\nStdPosFOff}{26.8\xspace}
\newcommand{\nStdPosFOn}{26.9\xspace}
\newcommand{\nStdAvgRelPiBA}{.083\xspace}
\newcommand{\nStdAvgRelPiBB}{.086\xspace}
\newcommand{\nStdAvgRelPiBC}{.079\xspace}
\newcommand{\nStdAvgRelHpBA}{.102\xspace}
\newcommand{\nStdAvgRelHpBB}{.095\xspace}
\newcommand{\nStdAvgRelHpBC}{.089\xspace}

%% file: sections/numbers_extra.tex
\newcommand{\dAvgR}{.007\xspace}
\newcommand{\dAvgD}{0.6\xspace}

%% file: sections/numbers_fly.tex
\newcommand{\flyJumpMin}{39\xspace}
\newcommand{\flyJumpMax}{54\xspace}
\newcommand{\flyNewMin}{25\xspace}
\newcommand{\flyNewMax}{47\xspace}
\newcommand{\flyAllVg}{3\xspace}
\newcommand{\flyAllPi}{14\xspace}
\newcommand{\flyAllDa}{17\xspace}
\newcommand{\flyAllHp}{20\xspace}
\newcommand{\flyAllMoUp}{2\xspace}
\newcommand{\flyHorse}{35\xspace}
\newcommand{\flyDropMin}{43\xspace}
\newcommand{\flyDropMax}{51\xspace}

%% file: sections/numbers_retrain.tex
\newcommand{\rtLowFA}{4.6\xspace}
\newcommand{\rtPairFA}{1.5\xspace}
\newcommand{\rtUpFA}{5.0\xspace}
\newcommand{\rtDspFA}{0.3\xspace}
\newcommand{\rtEncFA}{2.4\xspace}

%% file: sections/numbers_focal.tex
\newcommand{\fcVid}{331\xspace}
\newcommand{\fcSets}{17\xspace}
\newcommand{\fcOursMin}{6.7\xspace}
\newcommand{\fcOursMax}{8.5\xspace}
\newcommand{\fcOursA}{8.5\xspace}
\newcommand{\fcLoA}{$-12.5$\xspace}
\newcommand{\fcHiA}{$0.2$\xspace}
\newcommand{\fcOursB}{7.2\xspace}
\newcommand{\fcLoB}{$-15.3$\xspace}
\newcommand{\fcHiB}{$-0.6$\xspace}
\newcommand{\fcOursC}{6.7\xspace}
\newcommand{\fcLoC}{$-15.5$\xspace}
\newcommand{\fcHiC}{$-1.0$\xspace}
\newcommand{\fcCamBetter}{45\xspace}
\newcommand{\fcCams}{91\xspace}
\newcommand{\fcTeleOurs}{36\xspace}
\newcommand{\fcTeleDp}{19\xspace}
\newcommand{\fcInCams}{22\xspace}
\newcommand{\fcDpSmMin}{12.4\xspace}
\newcommand{\fcDpSmMax}{15.2\xspace}
\newcommand{\fcOldA}{10.2\xspace}
\newcommand{\fcOldB}{7.9\xspace}
\newcommand{\fcOldC}{7.5\xspace}
\newcommand{\fcNyOurs}{4.2\xspace}
\newcommand{\fcNyDp}{3.0\xspace}
\newcommand{\fcVgA}{9.1\xspace}
\newcommand{\fcAnLoA}{$-5.7$\xspace}
\newcommand{\fcAnHiA}{$0.5$\xspace}
\newcommand{\fcVgLoA}{$-4.7$\xspace}
\newcommand{\fcVgHiA}{$2.4$\xspace}
\newcommand{\fcVgB}{8.5\xspace}
\newcommand{\fcAnLoB}{$-7.9$\xspace}
\newcommand{\fcAnHiB}{$-0.5$\xspace}
\newcommand{\fcVgLoB}{$-4.9$\xspace}
\newcommand{\fcVgHiB}{$1.4$\xspace}
\newcommand{\fcVgC}{7.2\xspace}
\newcommand{\fcAnLoC}{$-8.1$\xspace}
\newcommand{\fcAnHiC}{$-0.9$\xspace}
\newcommand{\fcVgLoC}{$-3.8$\xspace}
\newcommand{\fcVgHiC}{$1.3$\xspace}
\newcommand{\fcVgMin}{7.2\xspace}
\newcommand{\fcVgMax}{9.1\xspace}

%% file: sections/numbers_tuned.tex
\newcommand{\tnAvgRelMA}{.080\xspace}
\newcommand{\tnAvgRelMB}{.080\xspace}
\newcommand{\tnAvgRelMC}{.076\xspace}
\newcommand{\tnRelBaseA}{5.5\xspace}
\newcommand{\tnRelBaseB}{9.4\xspace}
\newcommand{\tnRelBaseC}{5.8\xspace}
\newcommand{\tnRelBaseNoBonnMin}{3.1\xspace}
\newcommand{\tnRelBaseNoBonnMax}{7.0\xspace}
\newcommand{\tnRelSnapA}{5.6\xspace}
\newcommand{\tnRelSnapB}{9.1\xspace}
\newcommand{\tnRelSnapC}{5.1\xspace}
\newcommand{\tnFChMin}{0.06\xspace}
\newcommand{\tnFChMax}{0.09\xspace}
\newcommand{\tnFocPub}{5.25\xspace}
\newcommand{\tnFocTun}{5.02\xspace}
\newcommand{\tnFocCells}{18\xspace}
\newcommand{\tnTrained}{20.4\xspace}
\newcommand{\tnUpdates}{18{,}000\xspace}
\newcommand{\tnClips}{7{,}470\xspace}
\newcommand{\tnDatasets}{25\xspace}

%% file: sections/numbers_new.tex
\newcommand{\ibGainMin}{0.5\xspace}
\newcommand{\ibGainMax}{11.9\xspace}
\newcommand{\ibLeadA}{6.8\xspace}
\newcommand{\ibLeadB}{3.1\xspace}
\newcommand{\ibLeadC}{1.3\xspace}
\newcommand{\olGainMin}{5.0\xspace}
\newcommand{\olGainMax}{5.9\xspace}
\newcommand{\olBaseB}{57.8\xspace}
\newcommand{\olOursB}{62.8\xspace}
\newcommand{\olBaseBtw}{28.4\xspace}
\newcommand{\olOursBtw}{25.8\xspace}
\newcommand{\olErrMin}{7\xspace}
\newcommand{\olErrMax}{8\xspace}
\newcommand{\olRestMin}{35\xspace}
\newcommand{\olRestMax}{39\xspace}

%% file: sections/numbers_reread.tex
\newcommand{\nRetainMin}{53\xspace}
\newcommand{\nRetainMax}{78\xspace}
\newcommand{\nHgEqA}{14.2\xspace}
\newcommand{\nSbEqA}{19.5\xspace}
\newcommand{\nHgEqB}{16.9\xspace}
\newcommand{\nSbEqB}{23.3\xspace}
\newcommand{\dAllLeadMin}{0.4\xspace}
\newcommand{\nStdNoTplHpA}{.097\xspace}
\newcommand{\nStdNoTplPiA}{.083\xspace}
\newcommand{\nStdNoTplHpB}{.089\xspace}
\newcommand{\nStdNoTplPiB}{.085\xspace}
\newcommand{\nStdNoTplHpC}{.089\xspace}
\newcommand{\nStdNoTplPiC}{.078\xspace}
\newcommand{\fcFitA}{18.1\xspace}
\newcommand{\fcFitB}{11.8\xspace}
\newcommand{\fcFitC}{9.8\xspace}
\newcommand{\nPiRefM}{49\xspace}

%% file: sections/numbers_seeds.tex
\newcommand{\sdFMax}{0.4\xspace}
\newcommand{\sdFHigh}{0.3\xspace}
\newcommand{\sdPMax}{0.5\xspace}
\newcommand{\sdPHigh}{0.4\xspace}
\newcommand{\sdLow}{4.3\xspace}
\newcommand{\sdLowPda}{4.4\xspace}
\newcommand{\sdCases}{29\xspace}

%% file: sections/numbers_metric.tex
\newcommand{\nMtOursA}{.099\xspace}
\newcommand{\nMtOursB}{.126\xspace}
\newcommand{\nMtOursC}{.091\xspace}
\newcommand{\nMtHpA}{.188\xspace}
\newcommand{\nMtHpB}{.166\xspace}
\newcommand{\nMtHpC}{.172\xspace}
\newcommand{\nMtHfA}{.151\xspace}
\newcommand{\nMtHfB}{.160\xspace}
\newcommand{\nMtHfC}{.157\xspace}
\newcommand{\nMtHoA}{.095\xspace}
\newcommand{\nMtHoB}{.084\xspace}
\newcommand{\nMtHoC}{.083\xspace}
\newcommand{\nMtHtA}{.089\xspace}
\newcommand{\nMtHtB}{.102\xspace}
\newcommand{\nMtHtC}{.096\xspace}
\newcommand{\nMtCiLoA}{$-$.114\xspace}
\newcommand{\nMtCiHiA}{$-$.066\xspace}
\newcommand{\nMtCiLoB}{$-$.072\xspace}
\newcommand{\nMtCiHiB}{$-$.011\xspace}
\newcommand{\nMtCiLoC}{$-$.096\xspace}
\newcommand{\nMtCiHiC}{$-$.068\xspace}
\newcommand{\nMtCfLoA}{$-$.074\xspace}
\newcommand{\nMtCfHiA}{$-$.027\xspace}
\newcommand{\nMtCfLoB}{$-$.048\xspace}
\newcommand{\nMtCfHiB}{$-$.021\xspace}
\newcommand{\nMtCfLoC}{$-$.081\xspace}
\newcommand{\nMtCfHiC}{$-$.053\xspace}
\newcommand{\nMtBonnPub}{.295\xspace}
\newcommand{\nMtBonnOurs}{.188\xspace}

%% file: sections/numbers_flick2.tex
\newcommand{\fkAvgT}{4.81\xspace}
\newcommand{\fkAvgTS}{4.20\xspace}
\newcommand{\fkAvgH}{4.34\xspace}
\newcommand{\fkDropMin}{9\xspace}
\newcommand{\fkDropMax}{15\xspace}
\newcommand{\fkSeq}{68\xspace}

%% file: sections/refs_supp.tex
\newcommand{\sEval}{C\xspace}
\newcommand{\sEdgesSec}{E\xspace}
\newcommand{\sParts}{G\xspace}
\newcommand{\sTuned}{I\xspace}
\newcommand{\sFocal}{K\xspace}
\newcommand{\sSingle}{S3\xspace}
\newcommand{\sIbims}{S8\xspace}
\newcommand{\sEdges}{S10\xspace}
\newcommand{\sNear}{S11\xspace}
\newcommand{\sTol}{S14\xspace}
\newcommand{\sSeeds}{S19\xspace}
\newcommand{\sStdA}{S22\xspace}
\newcommand{\sStdB}{S23\xspace}
\newcommand{\sClassic}{S13\xspace}
\newcommand{\sSysSeeds}{S20\xspace}
\newcommand{\sStdSec}{H\xspace}
\newcommand{\sMetric}{L\xspace}
\newcommand{\sIbimsRef}{S9\xspace}
\newcommand{\sFlick}{J\xspace}
\newcommand{\sExamples}{M\xspace}

%% file: sections/numbers_disp.tex
\newcommand{\ndFlow}{0.2\xspace}
\newcommand{\ndFhigh}{0.5\xspace}
\newcommand{\ndPa}{0.5\xspace}
\newcommand{\ndPc}{0.1\xspace}

%% file: sections/numbers_shift.tex
\newcommand{\shShareMin}{7\xspace}
\newcommand{\shShareMax}{17\xspace}
\newcommand{\shLeadMin}{3.7\xspace}
\newcommand{\shLeadMax}{6.1\xspace}
\newcommand{\shLeadOldMin}{4.5\xspace}
\newcommand{\shLeadOldMax}{6.5\xspace}
\newcommand{\shSnapAbs}{0.2\xspace}
\newcommand{\shBaseMin}{0.9\xspace}
\newcommand{\shBaseMax}{2.2\xspace}
\newcommand{\vpMonkHpC}{2.1\xspace}
\newcommand{\vpLeadMin}{3.4\xspace}
\newcommand{\vpLeadMax}{7.5\xspace}

%% file: sections/numbers_focal_extra.tex
\newcommand{\fxAllOA}{9.3\xspace}
\newcommand{\fxZoomOB}{17.2\xspace}
\newcommand{\fxDydOB}{11.9\xspace}
\newcommand{\fxAllOB}{8.0\xspace}
\newcommand{\fxAllOC}{7.5\xspace}
\newcommand{\fxZoomDp}{7.1\xspace}
\newcommand{\fxDydDp}{7.8\xspace}
\newcommand{\fxAllDp}{12.9\xspace}

%% file: sections/numbers_flick_all.tex
\newcommand{\fxFlickAllMax}{0.02\xspace}

%% file: sections/numbers_exp16.tex
\newcommand{\clFMin}{5.5\xspace}
\newcommand{\clFMax}{12.1\xspace}
\newcommand{\clPMin}{0.9\xspace}
\newcommand{\clPMax}{5.8\xspace}

%% file: sections/numbers_exp17.tex
\newcommand{\ixOurs}{22.7\xspace}
\newcommand{\ixPrompt}{18.8\xspace}
\newcommand{\roOnA}{.084\xspace}
\newcommand{\roOffA}{.085\xspace}
\newcommand{\roOnB}{.086\xspace}
\newcommand{\roOffB}{.087\xspace}
\newcommand{\roOnC}{.079\xspace}
\newcommand{\roOffC}{.080\xspace}
\newcommand{\roF}{0.2\xspace}

%% file: sections/numbers_figs.tex
\newcommand{\exGain}{11.3\xspace}
\newcommand{\exGainMed}{11.9\xspace}
\newcommand{\exLeadA}{5.5\xspace}
\newcommand{\exLeadB}{2.8\xspace}
\newcommand{\exLeadMed}{2.8\xspace}

%% file: authors.tex
\author{Donghun Ryu\textsuperscript{*} \quad Seokhyun Kim\textsuperscript{*} \quad Minhyeok Lee\\
Chung-Ang University\\
{\tt\small \{donghun0621, lll6610, mlee\}@cau.ac.kr}\vspace{-15pt}}

%% file: sections/floats/teaser.tex
\begin{center}
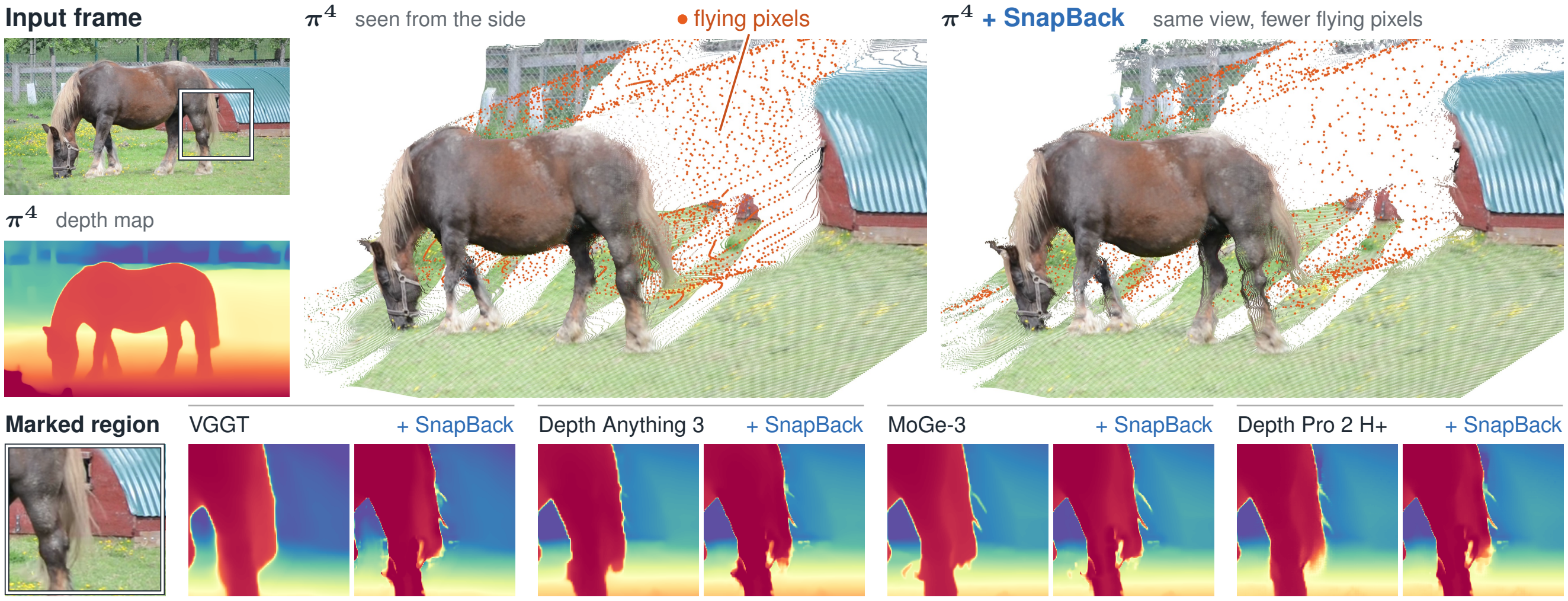

  \captionsetup{type=figure}
  \input{figures/teaser_main}
  \captionof{figure}{\textbf{\method sharpens the depth of existing models at object boundaries.}
  Top: for a video frame~\cite{seb35horse} at 360p, the depth map of the multi-view model \pif~\cite{wang2026pi4} looks plausible, but seen from the side, many pixels from the boundary of the horse float in the empty space behind it. These flying pixels (orange) have a depth between that of the horse and that of the background. The white area behind the horse was hidden from the camera. With \method, the depth changes more abruptly and fewer pixels float, although \pif is not changed.
  Bottom: the marked region for four other depth models before and after \method. Red is near, blue is far.}
  \label{fig:teaser}
\end{center}

%% file: figures/teaser_main.tex
\begin{tikzpicture}[x=1cm, y=1cm, hd/.style={font=\sffamily\bfseries\fontsize{8}{9}\selectfont, text=snapink, inner sep=0}, lb/.style={font=\sffamily\fontsize{7.2}{8}\selectfont, text=snapink}, sm/.style={font=\sffamily\fontsize{6.6}{7.2}\selectfont, text=snapink!70},
  card/.style={draw=snapink!35, fill=white, rounded corners=2pt, line width=.5pt, font=\sffamily\fontsize{7.2}{8}\selectfont, text=snapink}, fl/.style={-{Latex[length=1.6mm, width=1.4mm]}, draw=snapink!80, line width=.7pt}]
\useasboundingbox (0,0) rectangle (17.40,-6.632);
\node[hd, anchor=base west] at (0,-.26) {Input frame};
\node[hd, anchor=base west] at (3.340,-.26) {$\boldsymbol{\pi}^{\mathbf{4}}$};
\node[sm, anchor=base west] at (3.790,-.26) {seen from the side};
\node[hd, anchor=base west] at (10.450,-.26) {$\boldsymbol{\pi}^{\mathbf{4}}$ \textcolor{snapblue}{+ SnapBack}};
\node[sm, anchor=base west] at (12.700,-.26) {same view, fewer flying pixels};
\begin{scope}\clip (0,-0.400) rectangle (3.18,-2.140); \node[inner sep=0, anchor=center] at (1.59,-1.270) {\includegraphics[width=3.18cm]{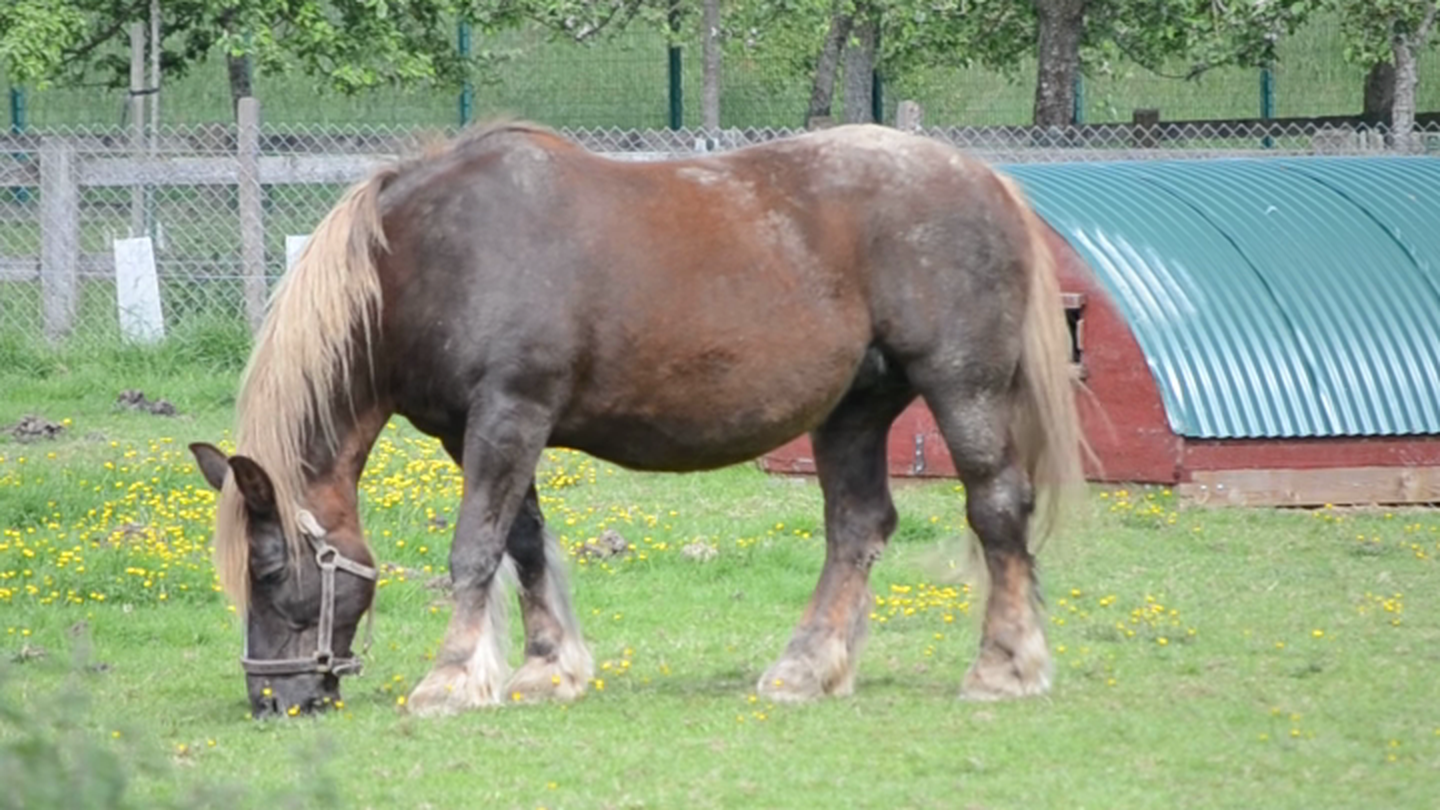}};\end{scope}
\draw[snapink, line width=1.5pt] (1.965,-0.985) rectangle (2.760,-1.736); \draw[white, line width=.8pt] (1.965,-0.985) rectangle (2.760,-1.736);
\node[hd, anchor=base west] at (0,-2.505) {$\boldsymbol{\pi}^{\mathbf{4}}$}; \node[sm, anchor=base west] at (.45,-2.505) {depth map};
\begin{scope}\clip (0,-2.660) rectangle (3.18,-4.400); \node[inner sep=0, anchor=center] at (1.59,-3.530) {\includegraphics[width=3.18cm]{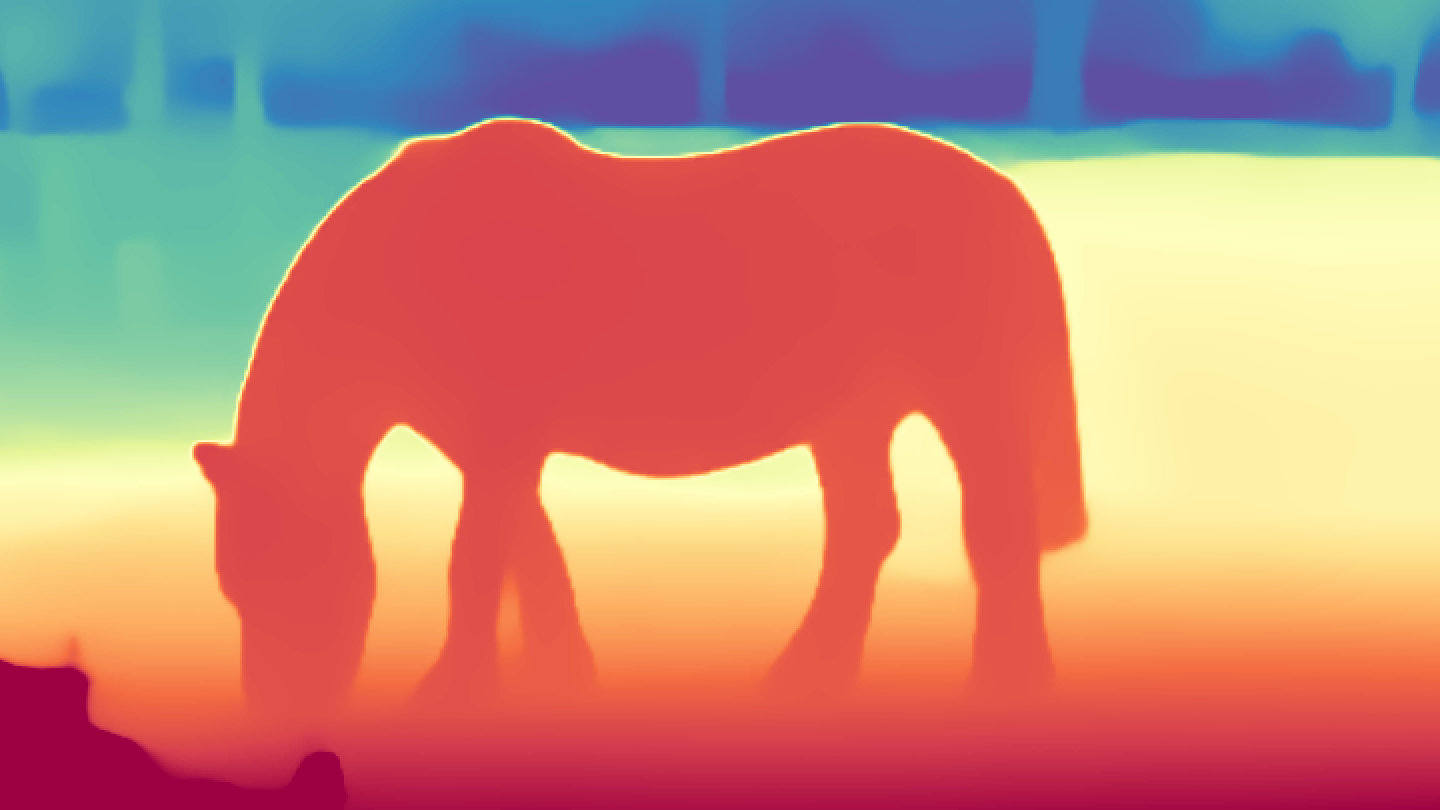}};\end{scope}
\node[inner sep=0, anchor=north west] at (3.340,-0.4) {\includegraphics[width=6.950cm, height=4.0cm]{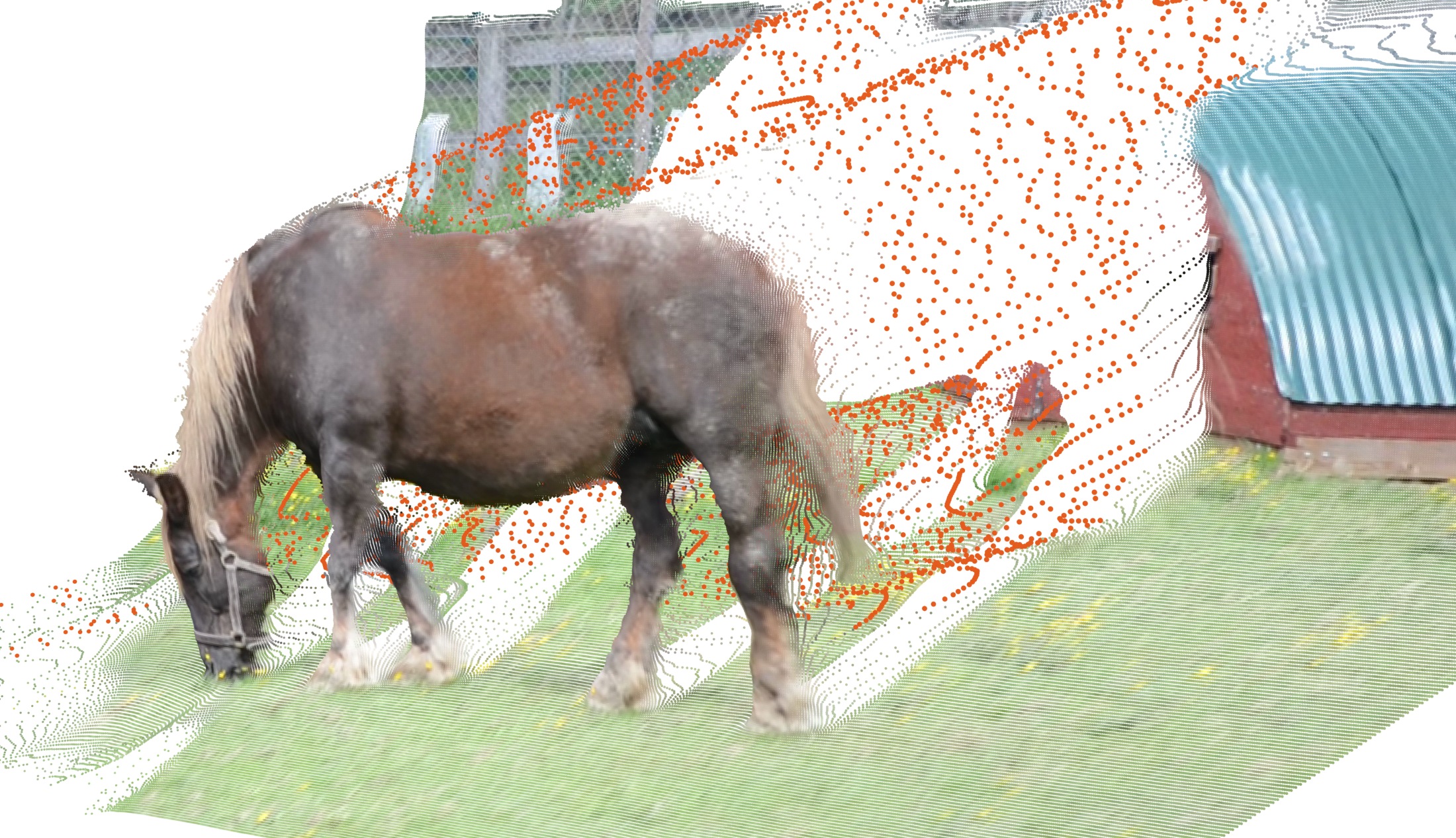}};
\node[inner sep=0, anchor=north west] at (10.450,-0.4) {\includegraphics[width=6.950cm, height=4.0cm]{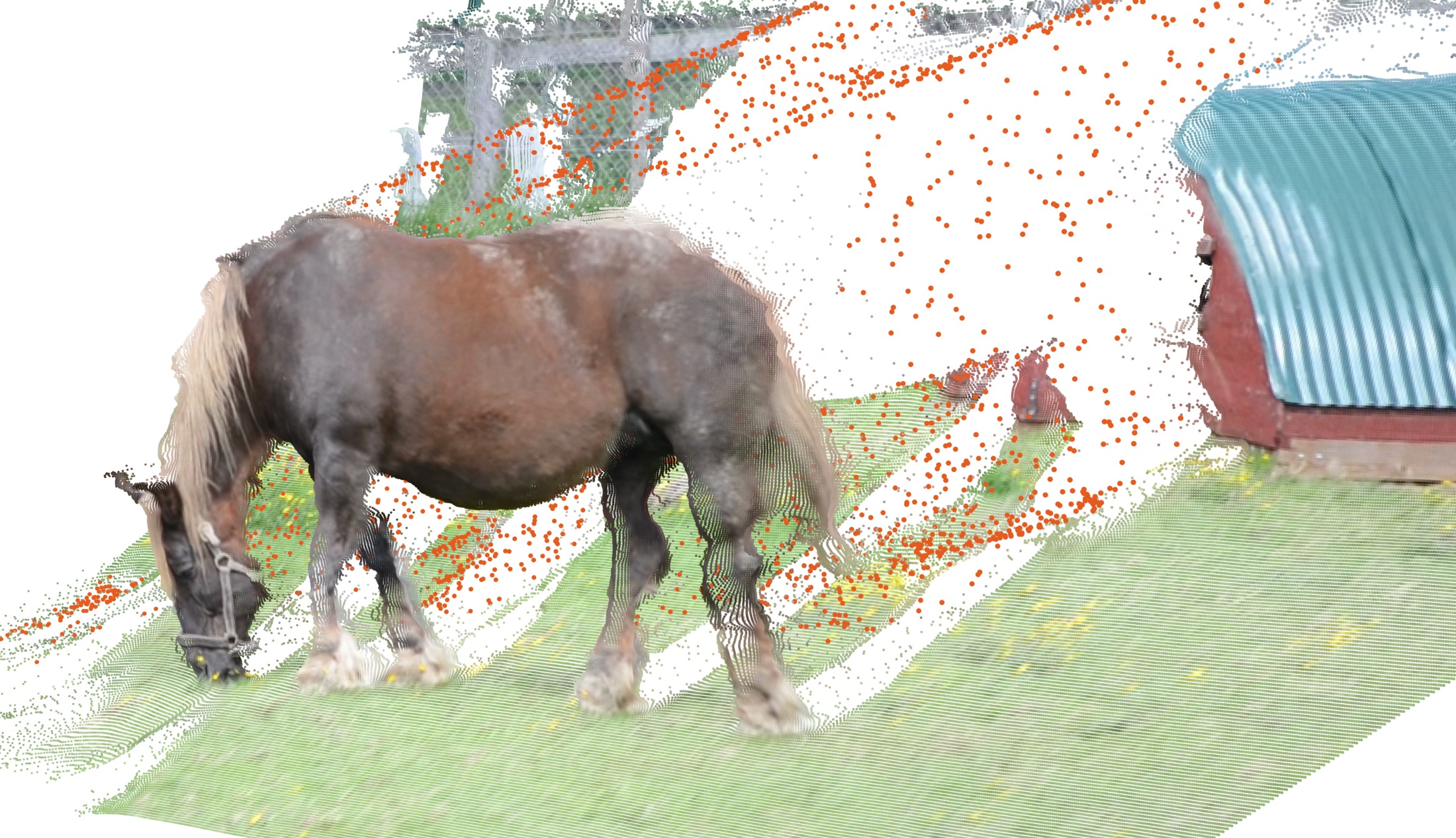}};
\node[lb, text=snapfly!86!black, anchor=base west, inner sep=0] (fp) at (7.690,-.26) {flying pixels}; \fill[snapfly] (7.570,-.185) circle (.055);
\draw[white, line width=2.2pt, line cap=round] (8.310,-.36) -- (7.990,-1.42);
\draw[snapfly!86!black, line width=0.7pt, line cap=round] (8.310,-.36) -- (7.990,-1.42);
\node[lb, anchor=base west, inner sep=0] at (0,-4.795) {\textbf{Marked region}};
\node[inner sep=0, anchor=north west] at (0,-4.920) {\includegraphics[width=1.791cm]{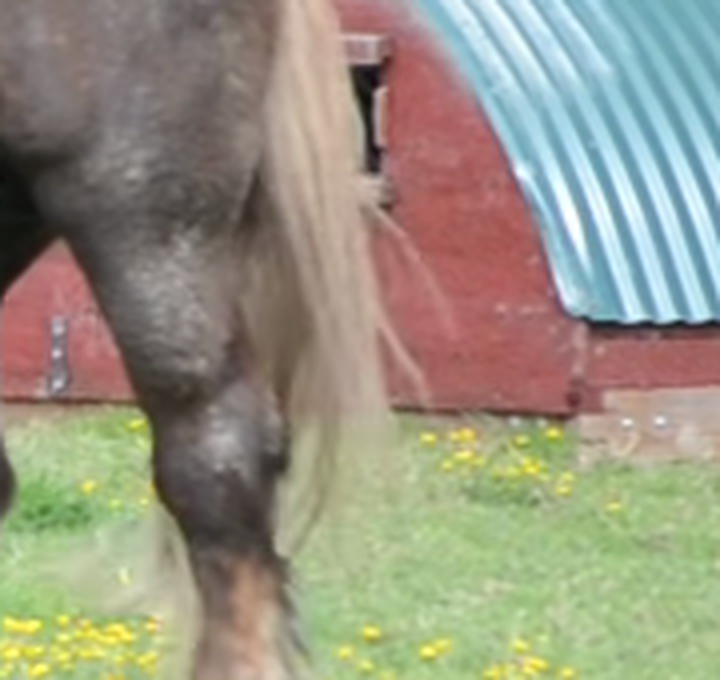}};
\draw[snapink, line width=1.5pt] (0.027,-4.947) rectangle (1.764,-6.585); \draw[white, line width=.8pt] (0.027,-4.947) rectangle (1.764,-6.585);
\draw[black!32, line width=.5pt] (2.051,-4.495) -- (5.693,-4.495);
\node[lb, anchor=base west, inner sep=0, font=\sffamily\fontsize{6.9}{7.6}\selectfont] at (2.051,-4.795) {VGGT}; \node[lb, anchor=base east, inner sep=0, text=snapblue, font=\sffamily\fontsize{6.9}{7.6}\selectfont] at (5.693,-4.795) {+ SnapBack};
\node[inner sep=0, anchor=north west] at (2.051,-4.920) {\includegraphics[width=1.791cm]{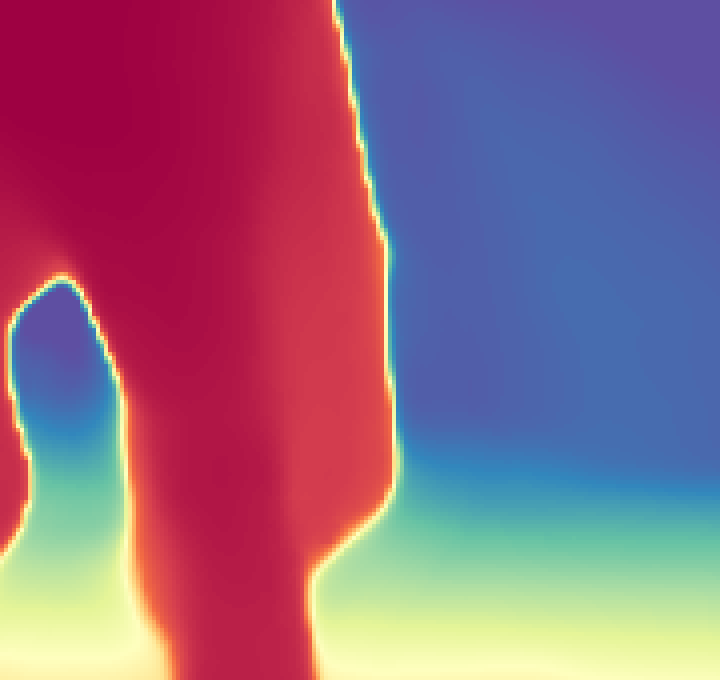}};
\node[inner sep=0, anchor=north west] at (3.902,-4.920) {\includegraphics[width=1.791cm]{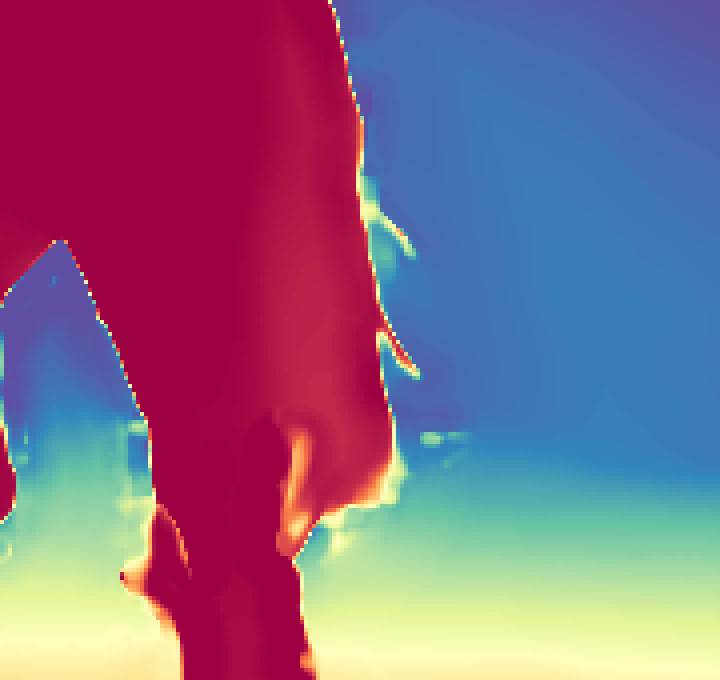}};
\draw[black!32, line width=.5pt] (5.953,-4.495) -- (9.596,-4.495);
\node[lb, anchor=base west, inner sep=0, font=\sffamily\fontsize{6.9}{7.6}\selectfont] at (5.953,-4.795) {Depth Anything 3}; \node[lb, anchor=base east, inner sep=0, text=snapblue, font=\sffamily\fontsize{6.9}{7.6}\selectfont] at (9.596,-4.795) {+ SnapBack};
\node[inner sep=0, anchor=north west] at (5.953,-4.920) {\includegraphics[width=1.791cm]{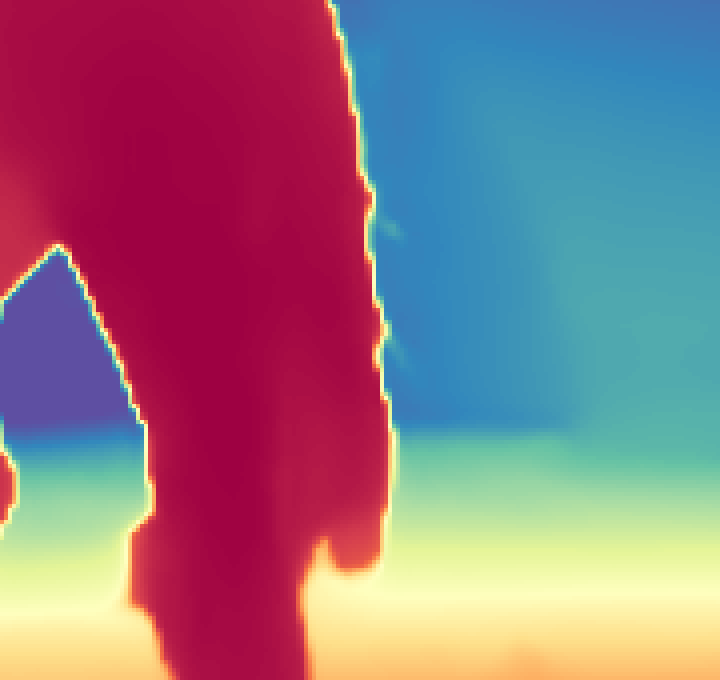}};
\node[inner sep=0, anchor=north west] at (7.804,-4.920) {\includegraphics[width=1.791cm]{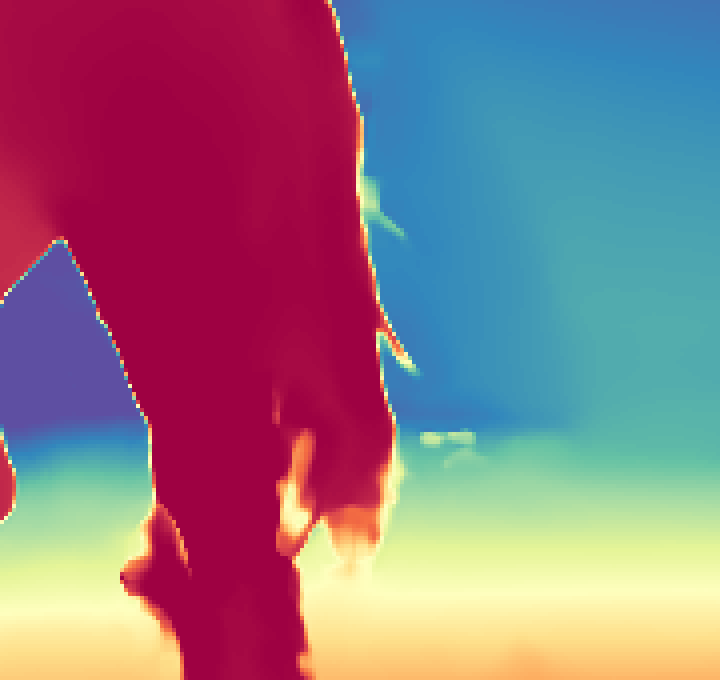}};
\draw[black!32, line width=.5pt] (9.856,-4.495) -- (13.498,-4.495);
\node[lb, anchor=base west, inner sep=0, font=\sffamily\fontsize{6.9}{7.6}\selectfont] at (9.856,-4.795) {MoGe-3}; \node[lb, anchor=base east, inner sep=0, text=snapblue, font=\sffamily\fontsize{6.9}{7.6}\selectfont] at (13.498,-4.795) {+ SnapBack};
\node[inner sep=0, anchor=north west] at (9.856,-4.920) {\includegraphics[width=1.791cm]{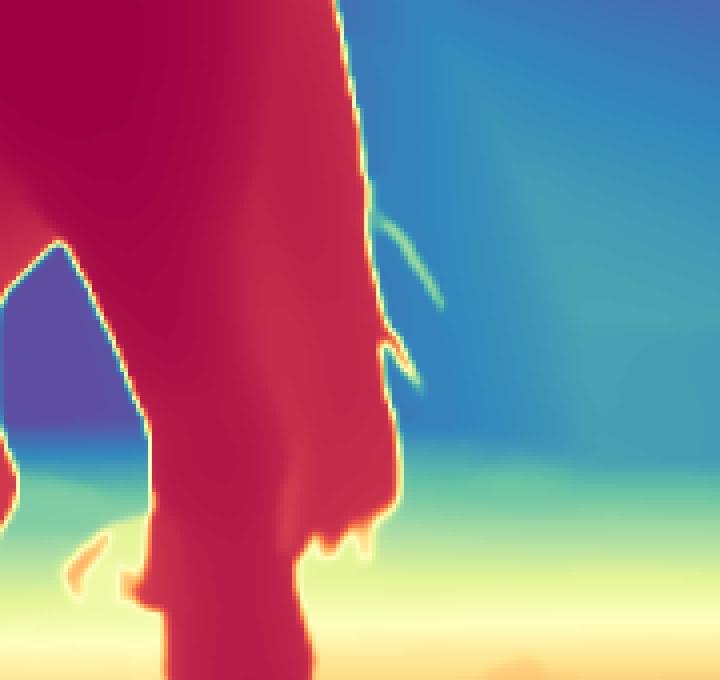}};
\node[inner sep=0, anchor=north west] at (11.707,-4.920) {\includegraphics[width=1.791cm]{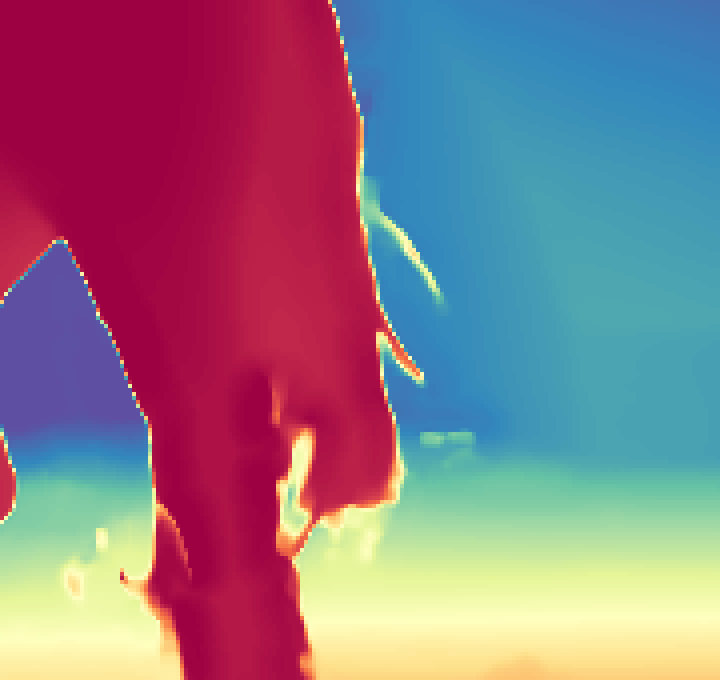}};
\draw[black!32, line width=.5pt] (13.758,-4.495) -- (17.400,-4.495);
\node[lb, anchor=base west, inner sep=0, font=\sffamily\fontsize{6.9}{7.6}\selectfont] at (13.758,-4.795) {Depth Pro 2 H+}; \node[lb, anchor=base east, inner sep=0, text=snapblue, font=\sffamily\fontsize{6.9}{7.6}\selectfont] at (17.400,-4.795) {+ SnapBack};
\node[inner sep=0, anchor=north west] at (13.758,-4.920) {\includegraphics[width=1.791cm]{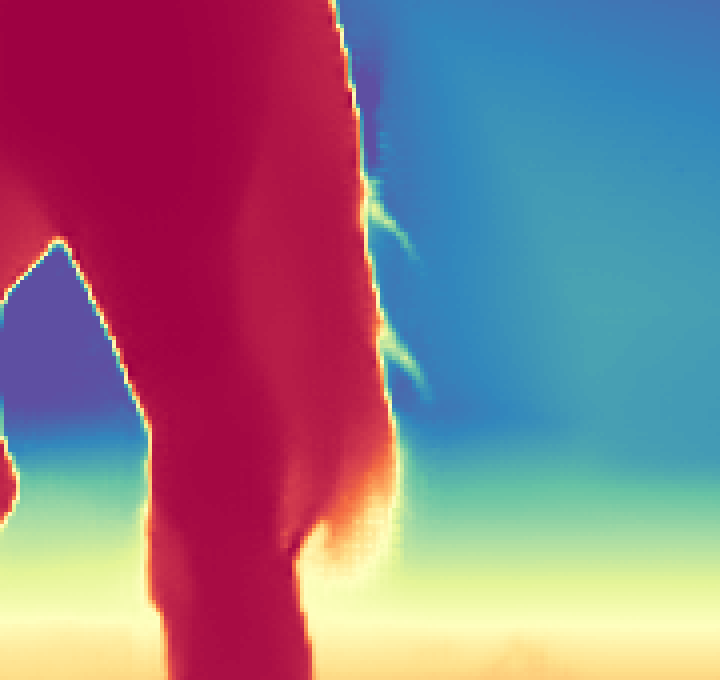}};
\node[inner sep=0, anchor=north west] at (15.609,-4.920) {\includegraphics[width=1.791cm]{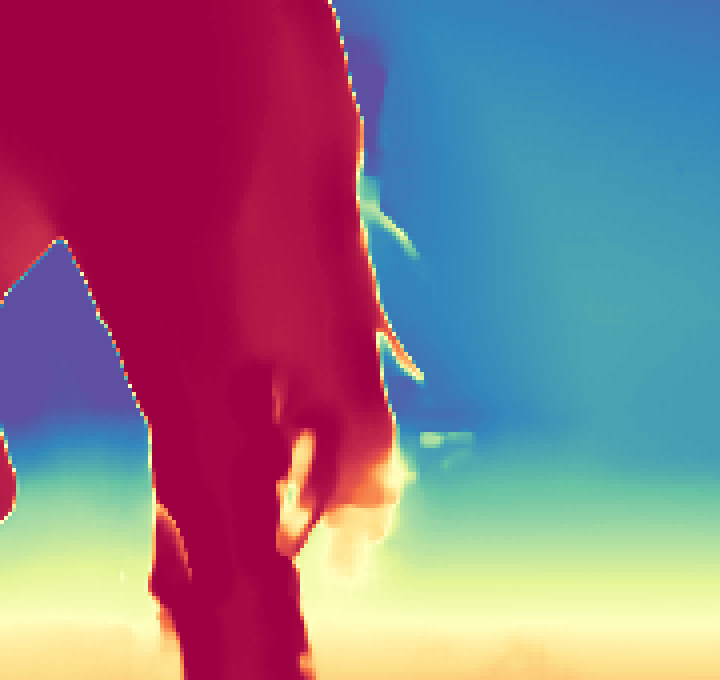}};
\end{tikzpicture}%

%% file: sections/0_abstract.tex
\begin{abstract}
Predicted depth maps are often blurred at object boundaries, especially at the low resolution common in multi-view models and robotics.
In 3D, the pixels there float between an object and its background.
Designing a model for sharp boundaries helps only that model, and existing refiners mainly address single-image models.
We observe that a blurred map often still contains the depths of both surfaces, while the image shows the boundary.
What remains is to decide to which surface each pixel belongs, and this decision is the same for every depth model.
We propose \method, a network that learns this decision. From an image and its depth map, it produces a sharper, higher-resolution map without retraining the model.
\method sharpens the depth of single-image, multi-view and video models, including unseen ones. It places more boundary pixels on the correct surface and on average outperforms recent refiners.
A multi-view model with \method is sharper and on average more accurate on low-resolution video than a model designed for sharp video depth, at less than half the size.
\end{abstract}

%% file: sections/1_intro.tex
\section{Introduction}
\label{sec:intro}

A depth map stores the distance to the visible surface for every pixel of an image.
A neural network can predict such a map from ordinary images, and applications use it to show a photograph from a new viewpoint, to blur its background, or to insert objects into a video~\cite{niklaus2019kenburns,bochkovskii2025depthpro,hu2026depthpro2}.
All of these uses depend on accurate object boundaries.
\Cref{fig:teaser} shows a horse in front of a barn.
The predicted depth map looks plausible, but when its pixels are back-projected into 3D, many lie in the empty space behind the horse.
They come from the boundary of the horse, where the predicted depth changes gradually although the true depth is discontinuous.
Such pixels are called flying pixels~\cite{bochkovskii2025depthpro,xu2025ppd}.

\input{sections/floats/line}
The problem is common in multi-view models, which take many frames of a scene at once and estimate its depth together with the camera motion~\cite{wang2025vggt,wang2026pi3,wang2026pi4,lin2026depthanything3}.
Since attention across all frames is costly, they work at low resolution, which smooths the boundaries~\cite{hu2026depthpro2}.
One remedy is to design a depth model for sharp boundaries~\cite{bochkovskii2025depthpro,hu2026depthpro2,kong2026moge3}, but the benefit is then tied to that model.
A model chosen for another strength, such as geometry that agrees across many views, would have to be retrained or extended by a trained adapter~\cite{han2026crossbow}.

Another remedy is to refine a depth map after it has been predicted.
Existing refiners have been developed for the depth of single-image models~\cite{ramamonjisoa2020displacement,zhang2024betterdepth,pham2025sharpdepth,olech2026monomaniac}, for depth sensor measurements~\cite{lin2025promptda,wang2025priorda}, for geometry models when a high-resolution image is also available~\cite{zhang2026retrofit2k}, or for hair and fur~\cite{zhang2026hairguard}.
Some of them already apply to several single-image models without retraining~\cite{ramamonjisoa2020displacement,zhang2024betterdepth,olech2026monomaniac}.
In video, however, the depth often comes from multi-view or video models, and the resolution is often low, as in robotics, where most applications use low-resolution images to save computation and bandwidth~\cite{vuong2026evggt,pohland2026offload}.
We ask whether one refiner works for single-image, multi-view and video models, given only a low-resolution frame and its depth map.

We introduce \method, a network that sharpens and upsamples a predicted depth map without retraining the model that produced it.
It builds on the observation that the frame and the predicted depth map often suffice to sharpen a boundary.
On both sides of a blurred boundary, the depth map still holds the depths of the two surfaces (\cref{fig:line}), and the image shows where the boundary lies.
Each input alone is insufficient: the depth map does not show where the discontinuity lies, and many image edges, such as those of a painted pattern, are unrelated to depth.
With both, it remains to decide for each pixel near a boundary from which side to take its depth.
This decision is the same for all depth models, although they blur boundaries in different ways, so a network that has learned it should help many models.
Standard interpolation averages the depths of the two surfaces. \method instead learns to snap a pixel near a boundary back to the depth of its own surface and keeps the original depth elsewhere.

\method sharpens the depth of single-image, multi-view and video models, including unseen models and models designed for sharp boundaries. For all of them, its boundaries are on average more accurate than those of existing refiners.
A multi-view model with \method has sharper boundaries and on average more accurate depth on low-resolution video than a larger model that was designed for sharp video depth~\cite{hu2026depthpro2}.
With small additional networks, the multi-view model also provides the focal length of the camera, which is needed to back-project the depth into 3D.
\method relies on the original depth map, however: most boundaries that are entirely missing there stay missing.

Our contributions are as follows:
\begin{itemize}
  \item We propose \method, a network that sharpens the depth maps of very different models without retraining them, including models unseen during training.
  \item We develop a learned upsampling stage that supports different output sizes and keeps the surfaces on the two sides of a boundary separate.
  \item We obtain sharp video depth from a multi-view model and estimate the focal length of a video more accurately on average than models made for camera calibration.
\end{itemize}

%% file: sections/floats/line.tex
\begin{figure}[t]
  \centering
  \includegraphics[width=\linewidth]{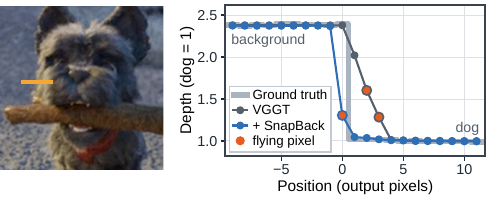}
  \caption{\textbf{Depth along one line of pixels} that crosses the boundary of a dog, relative to the depth of the dog.
  The true depth changes in one step, the depth of VGGT over several pixels. Flying pixels (orange) lie at 20 to 80\% of the change in log depth. With \method, the change is steeper and one flying pixel remains. Frame from Spring~\cite{mehl2023spring} at 360p.}
  \label{fig:line}
\end{figure}

%% file: sections/2_related.tex
\section{Related Work}
\label{sec:related}

\paragraph{Sharp monocular depth.}
Affine-invariant and metric estimators~\cite{ranftl2022midas,ranftl2021dpt,yang2024depthanything,yang2024depthanythingv2,piccinelli2024unidepth,hu2024metric3dv2,wang2025moge} provide accurate global structure from one image.
Depth Pro~\cite{bochkovskii2025depthpro} aims at sharp boundaries with a multi-scale vision transformer on high-resolution images and introduces the boundary metrics that we use.
\hp~\cite{hu2026depthpro2} extends it to video, and MoGe-2~\cite{wang2025moge2} and MoGe-3~\cite{kong2026moge3} recover fine detail with refined training labels and a sparse volumetric refiner, respectively.
Other approaches use diffusion models~\cite{ke2024marigold,xu2025ppd}, implicit depth fields~\cite{yu2026infinidepth}, or predictions for overlapping image tiles~\cite{miangoleh2021boosting,li2024patchfusion,li2024patchrefiner}.

\input{sections/floats/overview}
\paragraph{Multi-view models.}
DUSt3R~\cite{wang2024dust3r} and its successors predict the geometry of a scene from many views in one pass~\cite{leroy2024mast3r,zhang2025monst3r,wang2025cut3r,wang2025vggt,wang2026pi3,lin2026depthanything3}. \pif~\cite{wang2026pi4} extends this approach to dynamic scenes.
DAGE~\cite{ngo2026dage} adds detail to such a model with a second branch for single frames at high resolution, and CROSSBOW~\cite{han2026crossbow} with features of an image model.

\paragraph{Refining a given depth map.}
Classical filters transfer edges from an image to a depth map~\cite{kopf2007joint,he2013guided,barron2016bilateral}, and learned methods increase the resolution of a depth map with the help of a high-resolution image~\cite{tang2021jiif,metzger2023dada}.
Prompt Depth Anything~\cite{lin2025promptda}, Prior Depth Anything~\cite{wang2025priorda} and ADEPT~\cite{wang2026adept} predict a dense depth map from an image and a coarse or incomplete measurement, such as that of a LiDAR sensor.
SharpDepth~\cite{pham2025sharpdepth} and BetterDepth~\cite{zhang2024betterdepth} add detail to the depth of single-image models with a diffusion model.
2K~Retrofit~\cite{zhang2026retrofit2k} re-estimates uncertain pixels of a geometry model from a 2K image.
HairGuard~\cite{zhang2026hairguard}, trained on matting data, improves hair and other soft boundaries for different depth models.
MonoManiac~\cite{olech2026monomaniac} predicts which neighboring points belong to one surface and can remove flying pixels from the depth of other models.
Like most of these methods, \method leaves the depth model unchanged. It needs only the low-resolution frame and its depth map, targets boundaries between solid surfaces, and applies to multi-view and video models.

\paragraph{Learned upsampling and boundary refinement.}
Learned upsampling replaces fixed interpolation with weights that depend on the content~\cite{wang2019carafe,teed2020raft} or with a continuous function~\cite{chen2021liif}.
For segmentation, PointRend~\cite{kirillov2020pointrend} re-estimates uncertain points at high resolution, and SegFix~\cite{yuan2020segfix} replaces labels at a boundary with labels from the interior of the object. Displacement fields apply the latter idea to depth from a single image~\cite{ramamonjisoa2020displacement}.
\method combines learned upsampling and displacement in one stage and is trained on inputs of several resolutions~\cite{touvron2019fixres,beyer2023flexivit}.

%% file: sections/floats/overview.tex
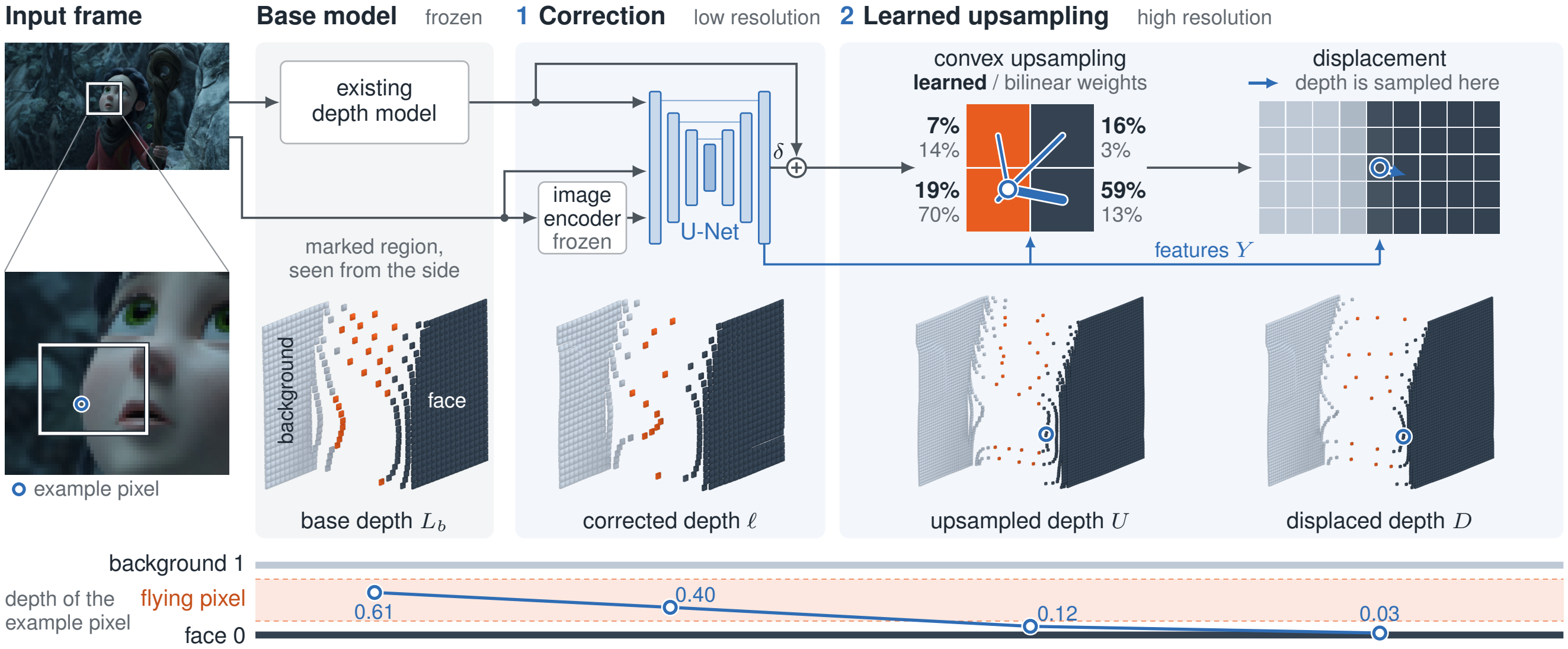
\begin{figure*}[t]
  \centering
  \input{figures/overview_main}
  \caption{\textbf{Overview of \method.}
  \method corrects the depth $L_b$ of an existing model at low resolution and then computes a higher-resolution map in two steps.
  The middle row shows the marked region from the side after each step. Each pixel is a small tile at its predicted depth, and flying pixels between the face and the background are orange.
  The bottom row shows the depth of one example pixel, which belongs to the face.
  The return to the base depth is not shown.
  Frame from Spring~\cite{mehl2023spring}, base depth from \pif at 240p.}
  \label{fig:overview}
\end{figure*}

%% file: figures/overview_main.tex
\begin{tikzpicture}[x=1cm, y=1cm, hd/.style={font=\sffamily\bfseries\fontsize{8}{9}\selectfont, text=snapink, inner sep=0}, lb/.style={font=\sffamily\fontsize{7.2}{8}\selectfont, text=snapink}, sm/.style={font=\sffamily\fontsize{6.6}{7.2}\selectfont, text=snapink!70},
  card/.style={draw=snapink!35, fill=white, rounded corners=2pt, line width=.5pt, font=\sffamily\fontsize{7.2}{8}\selectfont, text=snapink}, fl/.style={-{Latex[length=1.6mm, width=1.4mm]}, draw=snapink!80, line width=.7pt}]
\useasboundingbox (0,0) rectangle (17.40,-7.170);
\fill[snapgrey!55, rounded corners=3pt] (2.8,-0.46) rectangle (5.46,-6.0);
\fill[snapblue!6, rounded corners=3pt] (5.7,-0.46) rectangle (9.16,-6.0);
\fill[snapblue!6, rounded corners=3pt] (9.32,-0.46) rectangle (17.4,-6.0);
\node[hd, anchor=base west] (h) at (0,-.26) {Input frame}; \node[sm, anchor=base west] at ([xshift=.18cm]h.base east) {};
\node[hd, anchor=base west] (h) at (2.8,-.26) {Base model}; \node[sm, anchor=base west] at ([xshift=.18cm]h.base east) {frozen};
\node[hd, anchor=base west] (h) at (5.7,-.26) {\textcolor{snapblue}{1}\hspace{.35em}Correction}; \node[sm, anchor=base west] at ([xshift=.18cm]h.base east) {low resolution};
\node[hd, anchor=base west] (h) at (9.32,-.26) {\textcolor{snapblue}{2}\hspace{.35em}Learned upsampling}; \node[sm, anchor=base west] at ([xshift=.18cm]h.base east) {high resolution};
\node[inner sep=0, anchor=north west] at (0,-0.46) {\includegraphics[width=2.5cm]{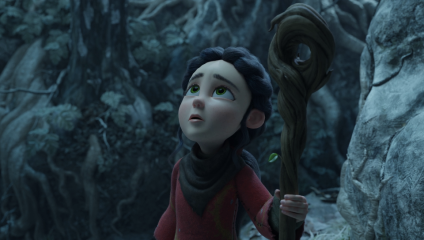}};
\draw[snapink!50, line width=.4pt] (0.926,-1.256) -- (0,-3.02) (1.297,-1.256) -- (2.5,-3.02); \draw[snapink, line width=1.5pt] (0.926,-0.920) rectangle (1.297,-1.256); \draw[white, line width=.8pt] (0.926,-0.920) rectangle (1.297,-1.256);
\node[inner sep=0, anchor=north west] at (0,-3.02) {\includegraphics[width=2.5cm]{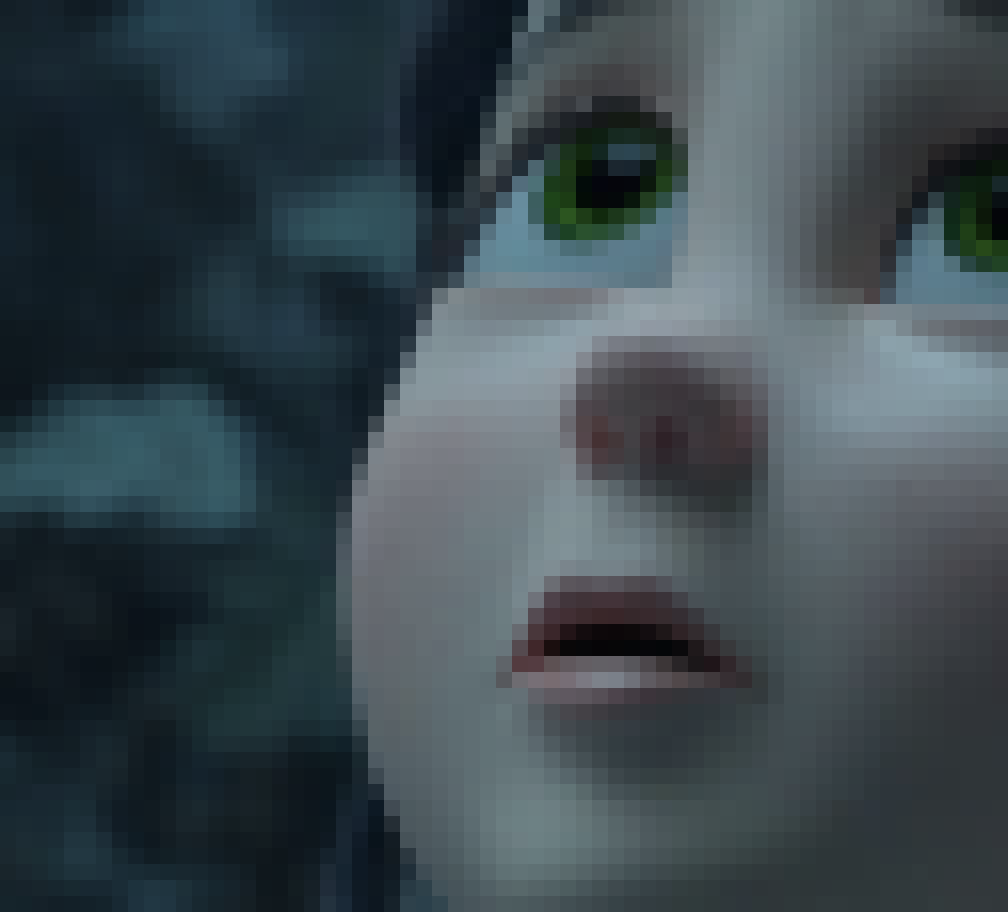}};
\draw[snapink, line width=1.8pt] (0.395,-3.840) rectangle (1.587,-4.828); \draw[white, line width=1pt] (0.395,-3.840) rectangle (1.587,-4.828);
\ring{0.859}{-4.501}{.06}
\ring{.16}{-5.452}{.06} \node[sm, anchor=base west, inner sep=0] at (.32,-5.522) {example pixel};
\node[card, minimum width=2.10cm, minimum height=.92cm, align=center, inner sep=1pt] (bm) at (4.13,-1.13) {existing\\depth model};
\draw[snapblue!55, line width=.4pt] (7.325,-1.110) -- (8.418,-1.110);
\draw[snapblue!55, line width=.4pt] (7.528,-1.350) -- (8.215,-1.350);
\draw[snapblue!55, line width=.4pt] (7.731,-1.540) -- (8.012,-1.540);
\draw[draw=snapblue, fill=snapblue!26, line width=.5pt, rounded corners=.6pt] (7.200,-1.010) rectangle (7.325,-2.710);
\draw[draw=snapblue, fill=snapblue!26, line width=.5pt, rounded corners=.6pt] (7.403,-1.250) rectangle (7.528,-2.470);
\draw[draw=snapblue, fill=snapblue!26, line width=.5pt, rounded corners=.6pt] (7.606,-1.440) rectangle (7.731,-2.280);
\draw[draw=snapblue, fill=snapblue!45, line width=.5pt, rounded corners=.6pt] (7.809,-1.600) rectangle (7.934,-2.120);
\draw[draw=snapblue, fill=snapblue!26, line width=.5pt, rounded corners=.6pt] (8.012,-1.440) rectangle (8.137,-2.280);
\draw[draw=snapblue, fill=snapblue!26, line width=.5pt, rounded corners=.6pt] (8.215,-1.250) rectangle (8.340,-2.470);
\draw[draw=snapblue, fill=snapblue!26, line width=.5pt, rounded corners=.6pt] (8.418,-1.010) rectangle (8.543,-2.710);
\node[lb, text=snapblue, anchor=base] at (7.871,-2.660) {U-Net};
\node[card, minimum width=.98cm, minimum height=.80cm, align=center, inner sep=1pt, font=\sffamily\fontsize{6.8}{7.4}\selectfont] (en) at (6.45,-2.42) {image\\encoder\\\textcolor{snapink!70}{frozen}};
\draw[fl] (2.5,-1.13) -- (bm.west |- 0,-1.13);
\draw[draw=snapink!80, line width=.7pt] (bm.east |- 0,-1.13) -- (5.93,-1.13); \draw[fl] (5.93,-1.13) -- (7.170,-1.13);
\fill[snapink!80] (5.930,-1.130) circle (.045);
\draw[fl] (5.93,-1.13) |- (8.840,-0.7) -- (8.840,-1.745);
\draw[draw=snapink!80, line width=.7pt] (2.5,-1.52) -- (2.65,-1.52) |- (5.58,-2.420); \draw[fl] (5.58,-2.420) -- (en.west);
\fill[snapink!80] (5.580,-2.420) circle (.045);
\draw[fl] (5.58,-2.420) |- (7.170,-1.900);
\draw[fl] (en.east) -- (7.170,-2.420);
\draw[draw=snapink!80, line width=.7pt] (8.543,-1.86) -- (8.740,-1.86); \draw[fill=white, draw=snapink!80, line width=.7pt] (8.840,-1.86) circle (.105); \draw[draw=snapink!80, line width=.7pt] (8.780,-1.86) -- (8.900,-1.86) (8.840,-1.9200000000000002) -- (8.840,-1.8); \node[sm, text=snapink, anchor=base, inner sep=0] at (8.641,-1.760) {$\delta$};
\node[lb, anchor=base] at (11.45,-0.72) {convex upsampling};
\node[lb, anchor=base] at (15.35,-0.72) {displacement};
\node[sm, anchor=base] at (11.45,-0.985) {\textcolor{snapink}{\textbf{learned}} / bilinear weights};
\node[sm, anchor=base] (k) at (15.549999999999999,-0.985) {depth is sampled here}; \draw[snapblue, line width=1pt, -{Latex[length=1.4mm, width=1.3mm]}] ([xshift=-.40cm, yshift=.07cm]k.base west) -- ([xshift=-.06cm, yshift=.07cm]k.base west);
\fill[fill=snapfly] (10.742,-1.152) rectangle (11.438,-1.848);
\fill[fill={rgb,255:red,52;green,66;blue,81}] (11.462,-1.152) rectangle (12.158,-1.848);
\fill[fill=snapfly] (10.742,-1.872) rectangle (11.438,-2.568);
\fill[fill={rgb,255:red,52;green,66;blue,81}] (11.462,-1.872) rectangle (12.158,-2.568);
\draw[white, line cap=round, line width=2.04pt] (11.201,-2.100) -- (11.090,-1.500);
\draw[white, line cap=round, line width=2.33pt] (11.201,-2.100) -- (11.810,-1.500);
\draw[white, line cap=round, line width=2.43pt] (11.201,-2.100) -- (11.090,-2.220);
\draw[white, line cap=round, line width=3.80pt] (11.201,-2.100) -- (11.810,-2.220);
\draw[snapblue, line cap=round, line width=0.94pt] (11.201,-2.100) -- (11.090,-1.500);
\draw[snapblue, line cap=round, line width=1.23pt] (11.201,-2.100) -- (11.810,-1.500);
\draw[snapblue, line cap=round, line width=1.33pt] (11.201,-2.100) -- (11.090,-2.220);
\draw[snapblue, line cap=round, line width=2.70pt] (11.201,-2.100) -- (11.810,-2.220);
\node[lb, anchor=east, inner sep=0] at (10.670,-1.390) {\textbf{7\%}}; \node[sm, anchor=east, inner sep=0] at (10.670,-1.660) {14\%};
\node[lb, anchor=west, inner sep=0] at (12.230,-1.390) {\textbf{16\%}}; \node[sm, anchor=west, inner sep=0] at (12.230,-1.660) {3\%};
\node[lb, anchor=east, inner sep=0] at (10.670,-2.110) {\textbf{19\%}}; \node[sm, anchor=east, inner sep=0] at (10.670,-2.380) {70\%};
\node[lb, anchor=west, inner sep=0] at (12.230,-2.110) {\textbf{59\%}}; \node[sm, anchor=west, inner sep=0] at (12.230,-2.380) {13\%};
\fill[white] (11.201,-2.100) circle (.085); \ring{11.201}{-2.100}{.085}
\fill[fill={rgb,255:red,190;green,201;blue,213}] (14.010,-1.120) rectangle (14.290,-1.400);
\fill[fill={rgb,255:red,190;green,201;blue,213}] (14.310,-1.120) rectangle (14.590,-1.400);
\fill[fill={rgb,255:red,189;green,200;blue,212}] (14.610,-1.120) rectangle (14.890,-1.400);
\fill[fill={rgb,255:red,173;green,184;blue,197}] (14.910,-1.120) rectangle (15.190,-1.400);
\fill[fill={rgb,255:red,64;green,78;blue,93}] (15.210,-1.120) rectangle (15.490,-1.400);
\fill[fill={rgb,255:red,53;green,67;blue,82}] (15.510,-1.120) rectangle (15.790,-1.400);
\fill[fill={rgb,255:red,51;green,65;blue,80}] (15.810,-1.120) rectangle (16.090,-1.400);
\fill[fill={rgb,255:red,51;green,65;blue,80}] (16.110,-1.120) rectangle (16.390,-1.400);
\fill[fill={rgb,255:red,51;green,65;blue,80}] (16.410,-1.120) rectangle (16.690,-1.400);
\fill[fill={rgb,255:red,190;green,201;blue,213}] (14.010,-1.420) rectangle (14.290,-1.700);
\fill[fill={rgb,255:red,190;green,201;blue,213}] (14.310,-1.420) rectangle (14.590,-1.700);
\fill[fill={rgb,255:red,188;green,199;blue,211}] (14.610,-1.420) rectangle (14.890,-1.700);
\fill[fill={rgb,255:red,174;green,185;blue,198}] (14.910,-1.420) rectangle (15.190,-1.700);
\fill[fill={rgb,255:red,67;green,81;blue,95}] (15.210,-1.420) rectangle (15.490,-1.700);
\fill[fill={rgb,255:red,54;green,68;blue,83}] (15.510,-1.420) rectangle (15.790,-1.700);
\fill[fill={rgb,255:red,51;green,65;blue,80}] (15.810,-1.420) rectangle (16.090,-1.700);
\fill[fill={rgb,255:red,51;green,65;blue,80}] (16.110,-1.420) rectangle (16.390,-1.700);
\fill[fill={rgb,255:red,51;green,65;blue,80}] (16.410,-1.420) rectangle (16.690,-1.700);
\fill[fill={rgb,255:red,190;green,201;blue,213}] (14.010,-1.720) rectangle (14.290,-2.000);
\fill[fill={rgb,255:red,190;green,201;blue,213}] (14.310,-1.720) rectangle (14.590,-2.000);
\fill[fill={rgb,255:red,188;green,199;blue,211}] (14.610,-1.720) rectangle (14.890,-2.000);
\fill[fill={rgb,255:red,174;green,185;blue,198}] (14.910,-1.720) rectangle (15.190,-2.000);
\fill[fill={rgb,255:red,68;green,82;blue,97}] (15.210,-1.720) rectangle (15.490,-2.000);
\fill[fill={rgb,255:red,54;green,68;blue,83}] (15.510,-1.720) rectangle (15.790,-2.000);
\fill[fill={rgb,255:red,51;green,65;blue,80}] (15.810,-1.720) rectangle (16.090,-2.000);
\fill[fill={rgb,255:red,51;green,65;blue,80}] (16.110,-1.720) rectangle (16.390,-2.000);
\fill[fill={rgb,255:red,51;green,65;blue,80}] (16.410,-1.720) rectangle (16.690,-2.000);
\fill[fill={rgb,255:red,190;green,201;blue,213}] (14.010,-2.020) rectangle (14.290,-2.300);
\fill[fill={rgb,255:red,190;green,201;blue,213}] (14.310,-2.020) rectangle (14.590,-2.300);
\fill[fill={rgb,255:red,189;green,200;blue,212}] (14.610,-2.020) rectangle (14.890,-2.300);
\fill[fill={rgb,255:red,178;green,189;blue,202}] (14.910,-2.020) rectangle (15.190,-2.300);
\fill[fill={rgb,255:red,69;green,83;blue,97}] (15.210,-2.020) rectangle (15.490,-2.300);
\fill[fill={rgb,255:red,54;green,68;blue,83}] (15.510,-2.020) rectangle (15.790,-2.300);
\fill[fill={rgb,255:red,51;green,65;blue,80}] (15.810,-2.020) rectangle (16.090,-2.300);
\fill[fill={rgb,255:red,51;green,65;blue,80}] (16.110,-2.020) rectangle (16.390,-2.300);
\fill[fill={rgb,255:red,51;green,65;blue,80}] (16.410,-2.020) rectangle (16.690,-2.300);
\fill[fill={rgb,255:red,190;green,201;blue,213}] (14.010,-2.320) rectangle (14.290,-2.600);
\fill[fill={rgb,255:red,190;green,201;blue,213}] (14.310,-2.320) rectangle (14.590,-2.600);
\fill[fill={rgb,255:red,189;green,200;blue,212}] (14.610,-2.320) rectangle (14.890,-2.600);
\fill[fill={rgb,255:red,179;green,190;blue,202}] (14.910,-2.320) rectangle (15.190,-2.600);
\fill[fill={rgb,255:red,69;green,83;blue,97}] (15.210,-2.320) rectangle (15.490,-2.600);
\fill[fill={rgb,255:red,54;green,68;blue,83}] (15.510,-2.320) rectangle (15.790,-2.600);
\fill[fill={rgb,255:red,51;green,65;blue,80}] (15.810,-2.320) rectangle (16.090,-2.600);
\fill[fill={rgb,255:red,51;green,65;blue,80}] (16.110,-2.320) rectangle (16.390,-2.600);
\fill[fill={rgb,255:red,51;green,65;blue,80}] (16.410,-2.320) rectangle (16.690,-2.600);
\draw[white, line width=2.6pt] (15.446,-1.887) -- (15.503,-1.903); \draw[snapblue, line width=1.1pt, -{Latex[length=1.7mm, width=1.6mm]}] (15.427,-1.882) -- (15.647,-1.944); \ring{15.350}{-1.860}{.085}
\draw[fl] (8.945,-1.86) -- (10.170,-1.86);
\draw[fl] (12.750,-1.86) -- (13.930,-1.86);
\draw[snapblue, line width=.7pt] (8.480,-2.710) |- (15.35,-2.94);
\draw[snapblue, line width=.7pt, -{Latex[length=1.3mm, width=1.2mm]}] (11.45,-2.94) -- (11.45,-2.620);
\draw[snapblue, line width=.7pt, -{Latex[length=1.3mm, width=1.2mm]}] (15.35,-2.94) -- (15.35,-2.650);
\node[sm, text=snapblue, anchor=base, inner sep=0] at (13.400,-2.855) {features $Y$};
\node[inner sep=0, anchor=north] at (4.13,-3.26) {\includegraphics[height=2.22cm]{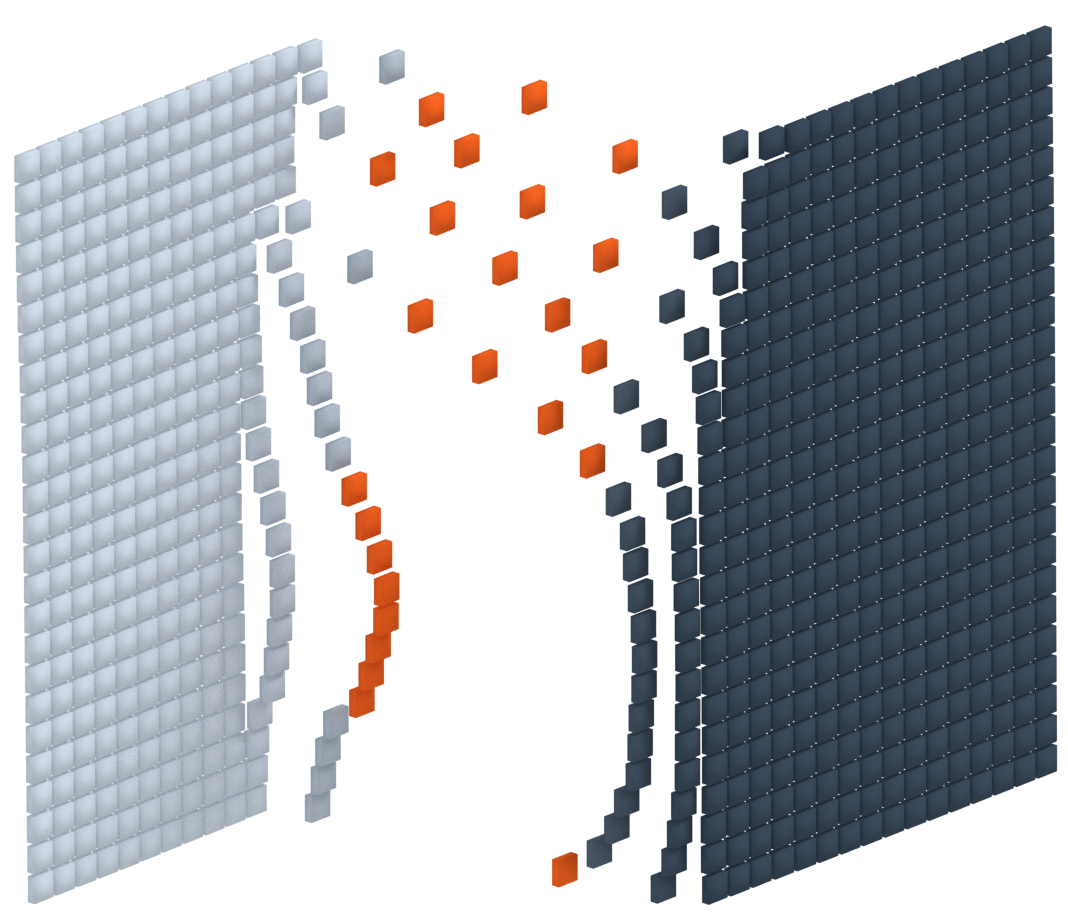}};
\node[lb, anchor=base] at (4.13,-5.885) {base depth $L_b$};
\node[inner sep=0, anchor=north] at (7.43,-3.26) {\includegraphics[height=2.22cm]{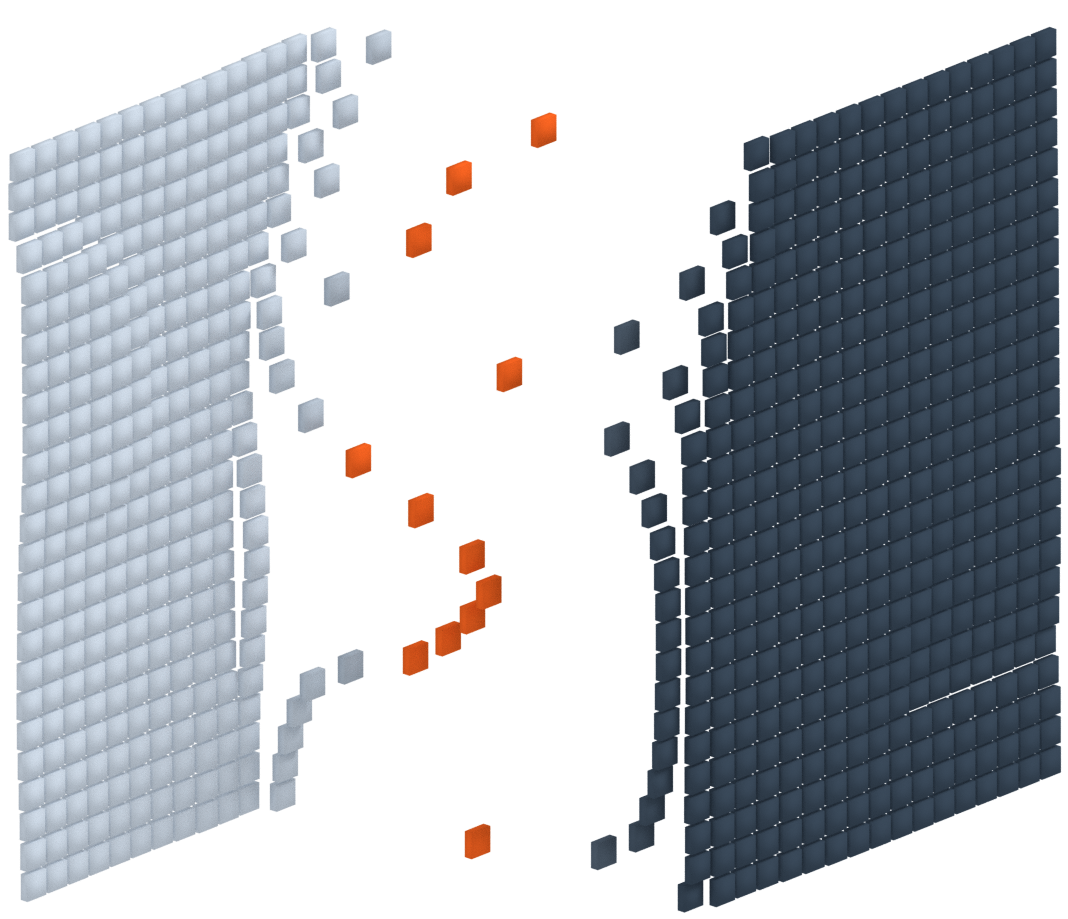}};
\node[lb, anchor=base] at (7.43,-5.885) {corrected depth $\ell$};
\node[inner sep=0, anchor=north] at (11.45,-3.26) {\includegraphics[height=2.22cm]{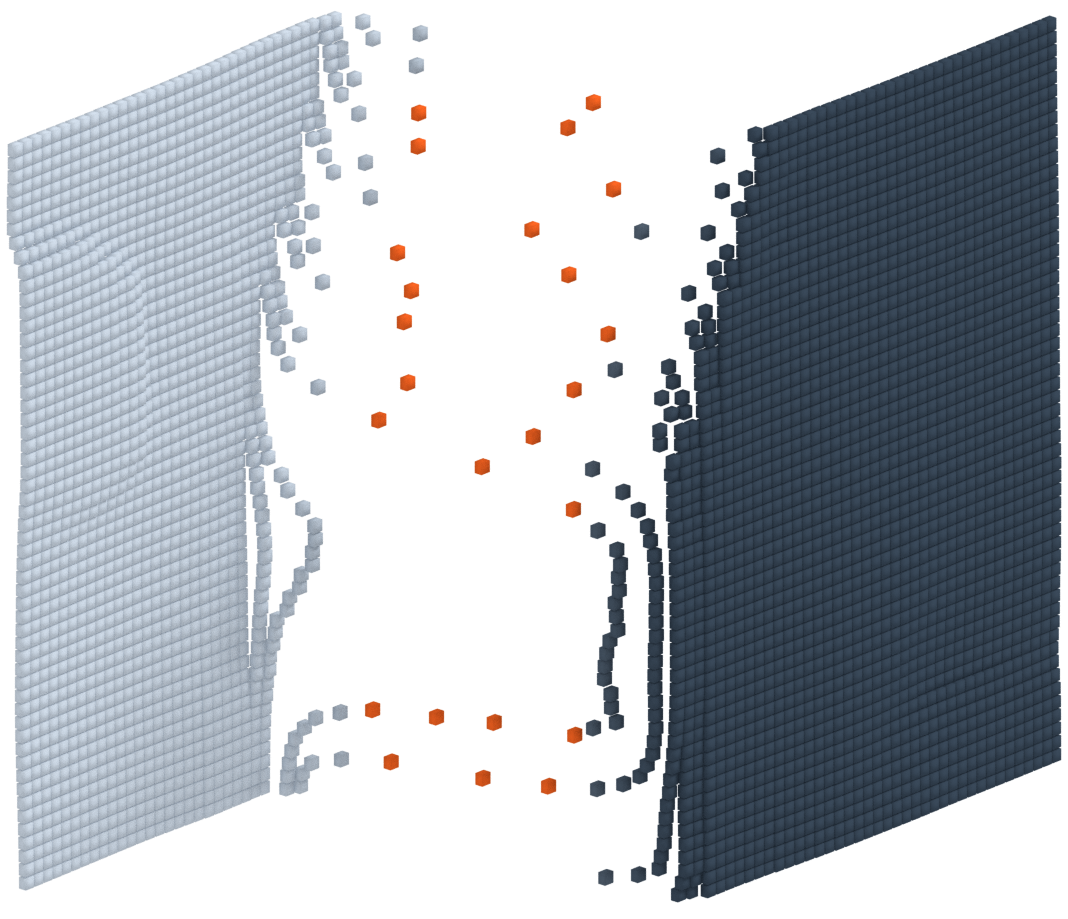}};
\ring{11.626}{-4.837}{.07}
\node[lb, anchor=base] at (11.45,-5.885) {upsampled depth $U$};
\node[inner sep=0, anchor=north] at (15.35,-3.26) {\includegraphics[height=2.22cm]{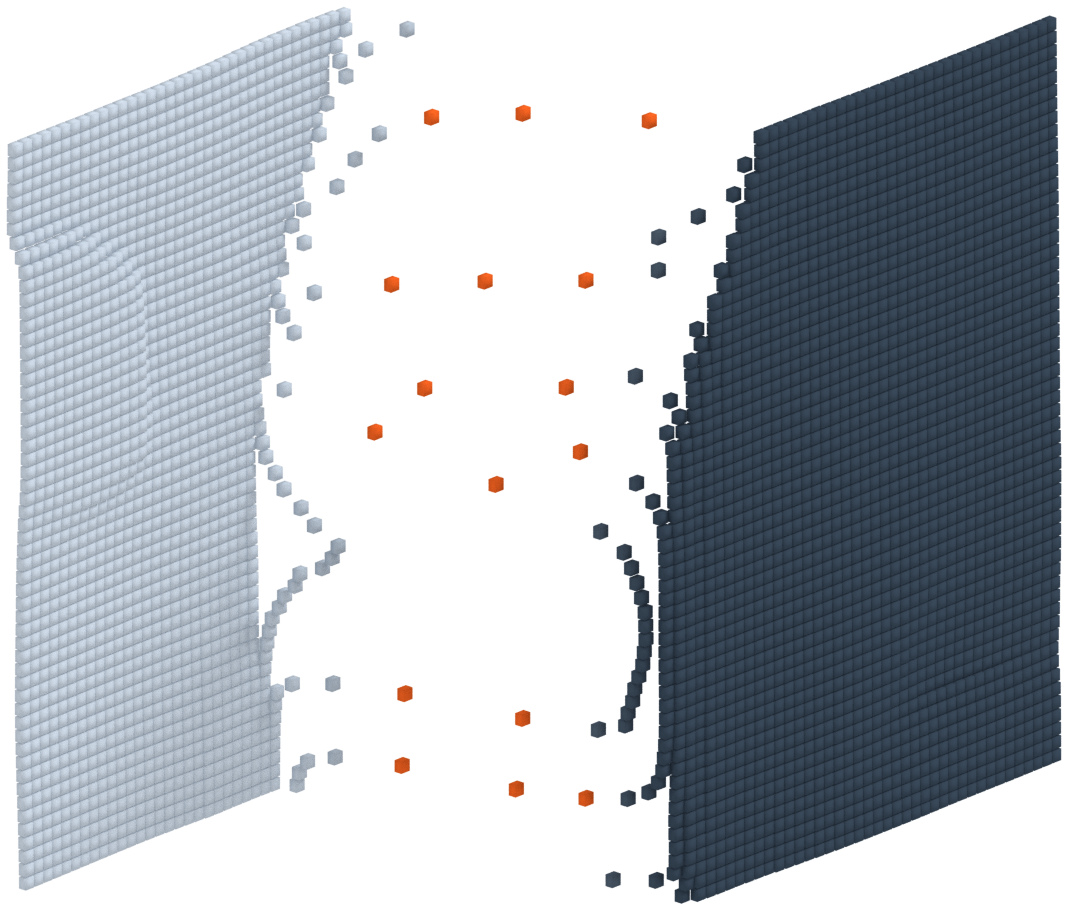}};
\ring{15.613}{-4.865}{.07}
\node[lb, anchor=base] at (15.35,-5.885) {displaced depth $D$};
\node[sm, align=center, anchor=base, inner sep=0] at (4.13,-2.820) {marked region,}; \node[sm, align=center, anchor=base, inner sep=0] at (4.13,-3.080) {seen from the side};
\node[sm, text=white, anchor=center, inner sep=0] at (4.941,-4.456) {face}; \node[sm, text=snapink, rotate=90, anchor=center, inner sep=0] at (3.160,-4.347) {background};
\fill[snapfly!14] (2.8,-6.456) rectangle (17.4,-6.924);
\draw[draw={rgb,255:red,190;green,201;blue,213}, line width=2.2pt] (2.8,-6.3) -- (17.4,-6.3); \draw[draw={rgb,255:red,51;green,65;blue,80}, line width=2.2pt] (2.8,-7.08) -- (17.4,-7.08);
\draw[snapfly!70, line width=.35pt, dash pattern=on 1.6pt off 1.3pt] (2.8,-6.924) -- (17.4,-6.924);
\draw[snapfly!70, line width=.35pt, dash pattern=on 1.6pt off 1.3pt] (2.8,-6.456) -- (17.4,-6.456);
\node[lb, anchor=east, inner sep=0, text=snapink] at (2.700,-6.300) {background 1};
\node[lb, anchor=east, inner sep=0, text=snapfly!85!black] at (2.700,-6.690) {flying pixel};
\node[lb, anchor=east, inner sep=0, text=snapink] at (2.700,-7.080) {face 0};
\node[sm, anchor=west, inner sep=0] at (0,-6.690) {depth of the}; \node[sm, anchor=west, inner sep=0] at (0,-6.960) {example pixel};
\draw[snapblue, line width=1.0pt] (4.130,-6.605) -- (7.430,-6.771) -- (11.450,-6.983) -- (15.350,-7.058);
\fill[white] (4.130,-6.605) circle (.066); \ring{4.130}{-6.605}{.066}
\fill[white] (7.430,-6.771) circle (.066); \ring{7.430}{-6.771}{.066}
\fill[white] (11.450,-6.983) circle (.066); \ring{11.450}{-6.983}{.066}
\fill[white] (15.350,-7.058) circle (.066); \ring{15.350}{-7.058}{.066}
\node[sm, text=snapblue, anchor=north, inner sep=0] at (4.130,-6.725) {0.61};
\node[sm, text=snapblue, anchor=south west, inner sep=0] at (7.480,-6.721) {0.40};
\node[sm, text=snapblue, anchor=south west, inner sep=0] at (11.520,-6.933) {0.12};
\node[sm, text=snapblue, anchor=south, inner sep=0] at (15.350,-6.928) {0.03};
\end{tikzpicture}%

%% file: sections/3_method.tex
\section{Method}
\label{sec:method}

\method refines the output of a frozen depth model, the base model.
Its input is a low-resolution frame and the depth map that the base model predicts for it (base depth). Its output is a higher-resolution depth map (\cref{fig:overview}).
The first stage corrects the depth at the resolution of the frame (\cref{sec:correction}).
The second stage upsamples the corrected map and keeps the surfaces on the two sides of a boundary separate (\cref{sec:upsampling}).
Since each frame is processed separately, \method can be combined with single-image, multi-view and video models.

We represent depth by its logarithm. The discontinuity at a boundary then corresponds to the ratio of the two depths, and multiplying all depths by a constant only shifts the map.
The first stage therefore receives the map minus its median, and its output is added to the base depth. This makes the correction independent of the depth scale.

\subsection{Correcting the predicted depth}
\label{sec:correction}
Let $I$ be the frame and $L_b$ the predicted log depth, resampled to the size of $I$.
In addition to the frame, \method uses the features $F$ of a pretrained image encoder, DINOv3 ViT-B/16~\cite{simeoni2026dinov3}, which stays frozen.
A U-Net~\cite{ronneberger2015unet} $g$ combines the frame, the depth and these features. It predicts a correction $\delta$ of the depth and a feature map $Y$ for the second stage:
\begin{equation}
  (\delta, Y) = g\big(I,\; L_b - \mathrm{med}(L_b),\; F\big),\qquad \ell = L_b + \delta.
  \label{eq:correction}
\end{equation}
The correction can move a boundary to its position in the image.
In \cref{fig:overview}, for example, the example pixel belongs to the face, but its interpolated base depth lies closer to the background. After the correction, its depth lies closer to the face.

\subsection{Learned upsampling}
\label{sec:upsampling}
A map that is sharp at low resolution loses its sharpness when it is upsampled by interpolation.
Near a boundary, bilinear interpolation averages the depths of both sides, and the average lies between the two surfaces.
\method replaces the interpolation with two learned steps and finally returns to the base depth away from the boundaries.

\paragraph{Convex upsampling.}
An output pixel $x$ lies between four pixels of the corrected map, with log depths $v_1,\dots,v_4$.
Bilinear interpolation weights them by factors $b_i$ that depend only on the position of $x$.
We let the network change these weights, so that $x$ can take its depth from the pixels on its own side of the boundary:
\begin{equation}
  U(x) = \sum_{i=1}^{4} w_i v_i,\qquad
  w_i = \frac{b_i \exp(\gamma s_i)}{\sum_{j} b_j \exp(\gamma s_j)}. \label{eq:convex}
\end{equation}
The score $s_i$ is a quadratic function of the offset $(r_i^x, r_i^y)$ between $x$ and the $i$-th pixel,
\begin{equation}
  s_i = \theta_i^{\top}\big(1,\, r_i^x,\, r_i^y,\, (r_i^x)^2,\, (r_i^y)^2,\, r_i^x r_i^y\big), \label{eq:score}
\end{equation}
and a small convolutional network predicts its coefficients $\theta_i$ from $Y$, the frame and the depth differences between neighboring pixels.
If one score is much larger than the others, $U(x)$ approaches the depth of a single pixel. If all scores are equal, the result is bilinear interpolation. The constant $\gamma$ sets how quickly the weights change between these two cases.
Convex upsampling was introduced for optical flow, where the upsampling factor is fixed~\cite{teed2020raft}. Because our scores are functions of the position, the same network can produce maps of different sizes.

\paragraph{Displacement.}
A weighted average always lies within the range of the four depths that it combines. Where the base model has blurred a boundary over several pixels, all four can lie between the two surfaces.
The second step lets a pixel take its depth from farther away, from the interior of a surface, as has been done for segmentation masks~\cite{yuan2020segfix} and for single-image depth~\cite{ramamonjisoa2020displacement}:
\begin{equation}
  D(x) = U(x) + \beta(x)\,\big(U(x+\Delta(x)) - U(x)\big).
  \label{eq:disp}
\end{equation}
For every pixel, a convolution on $Y$ predicts an offset $\Delta(x)$ of up to six pixels in each direction, which determines where the new depth is sampled, and a weight $\beta(x)\in(0,1)$, which determines how much of the old depth is replaced.

\paragraph{Return to the base depth.}
The two steps are meant to change only the boundaries. We therefore keep their result near the boundaries and restore the depth of the base model everywhere else:
\begin{equation}
  \hat D(x) = \bar L_b(x) + \omega(x)\,\big(D(x) - \bar L_b(x)\big).
  \label{eq:near}
\end{equation}
Here, $\bar L_b$ is the logarithm of the base depth after bilinear interpolation to the output size. The weight $\omega(x)$ is 1 next to a boundary in $D$ and falls to 0 at a short distance. This step is not learned and is used only at inference.

\subsection{Training}
\label{sec:training}

\paragraph{Training target.}
The error of a base model has two parts.
One is smooth over the image, for example when a whole wall is predicted too far away. The other is concentrated at the boundaries.
\method is meant to correct the second part and to keep the overall geometry of the base model.
We therefore remove the first part from the target:
\begin{equation}
  \tilde\ell = \ell^{*} - G_\sigma * (\ell^{*} - L_b).
  \label{eq:target}
\end{equation}
Here, $\ell^{*}$ is the ground-truth log depth, $L_b$ is resampled to its size, and $G_\sigma *$ denotes smoothing with a Gaussian of $\sigma=32$ pixels.

\input{sections/floats/realclip}
\paragraph{Low-resolution inputs.}
To train the upsampling, we need inputs that are smaller than the ground truth.
In half of the batches, we downsample the frame and the base depth by a random factor of 1.25 to 3 and compute the loss at full resolution.

\paragraph{Loss.}
We use an $L_1$ loss between the map $D$ of \cref{eq:disp} and the target, an $L_1$ loss on the gradient of their difference at three scales, and a boundary loss.
The boundary loss considers neighboring pixels on the two sides of a ground-truth boundary. It penalizes predicted discontinuities that have the wrong sign or are too small, and false ones next to the boundary.
An auxiliary loss supervises the weight $\beta$. The supplement gives all definitions and settings.

\paragraph{Training data.}
We train on 2{,}796 clips from seven synthetic datasets~\cite{zheng2023pointodyssey,karaev2023dynamicstereo,greff2022kubric,huang2018deepmvs,wang2020tartanair,roberts2021hypersim,cabon2020vkitti2}, none of which is used for evaluation.
The base depth for training comes first from a version of VGGT that we fine-tuned for video and then from the public \pif.
We train one set of weights for input heights of 240 and 360 pixels and another for 480 pixels. Each set is used with all base models.
The trained parts of \method have 15.1 million parameters in total, and the image encoder has 85.6 million.

\input{sections/focal_method}

%% file: sections/floats/realclip.tex
\begin{figure*}[t]
  \centering
  \includegraphics[width=\linewidth]{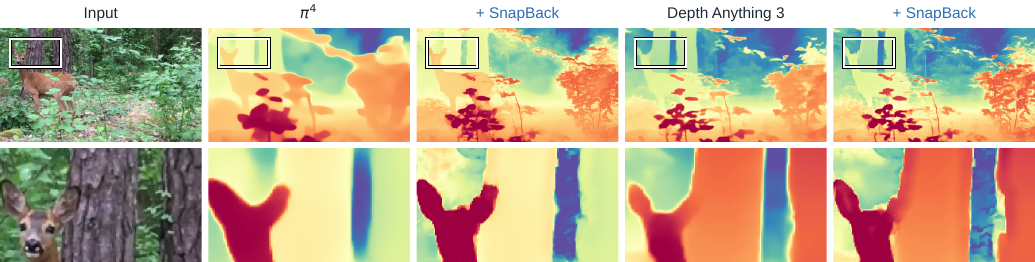}
  \caption{\textbf{Depth of a real video frame}~\cite{siil2021deer} at 360p before and after \method. Bottom: marked region with its own color range.}
  \label{fig:realclip}
\end{figure*}

%% file: sections/focal_method.tex
\subsection{Focal length from video}
\label{sec:focal}
To back-project a depth map into 3D, one also needs the focal length of the camera, which is unknown for most videos.
All frames of a video usually share one camera, so a multi-view model can use all of them.
\pif predicts the viewing direction of every pixel, and fitting the pixel positions to these directions gives a first, unreliable focal length.
A small attention network corrects it. Its inputs are the fit and the features of \pif for all frames, and the features of a second image encoder that we train to predict the field of view of a single frame, as in \hp~\cite{hu2026depthpro2}.
Both networks are trained on perspective views of panoramas, on photographs and on videos with known cameras, and \pif remains unchanged.

%% file: sections/4_experiments.tex
\section{Experiments}
\label{sec:experiments}

\subsection{Experimental setup}
\label{sec:setup}

\paragraph{Datasets.}
We evaluate boundaries on five synthetic video datasets with exact depth: Sintel~\cite{butler2012sintel}, Monkaa~\cite{mayer2016sceneflow}, Spring~\cite{mehl2023spring}, UnrealStereo4K~\cite{tosi2021smdnets} and UrbanSyn~\cite{gomez2025urbansyn}, 87 sequences in total.
For real images, we use photographs of animals, people and objects with accurate foreground masks from AM-2k~\cite{li2022am2k}, P3M-500~\cite{li2021p3m} and DIS5K~\cite{qin2022dis}.
For the standard depth metrics, we follow the protocols of earlier work~\cite{zhang2025monst3r,wang2025cut3r,wang2026pi3} on Sintel, Bonn~\cite{palazzolo2019bonn}, KITTI~\cite{geiger2013kitti} and NYUv2~\cite{silberman2012nyu}.
The comparison of complete systems in \cref{sec:systems} uses all 5{,}508 frames and 3{,}670 photographs. The other experiments on boundaries use up to five frames per sequence and every fifth photograph.
Since Monkaa and Spring belong to the training data of \pif, and Monkaa and UrbanSyn to that of \hp, the supplement also lists the results for each dataset.

\paragraph{Input and output.}
We give all methods the same frames and resize their shorter side to 240, 360 or 480 pixels (240p, 360p, 480p). Robots stream video at these sizes, 480p in manipulation~\cite{zhao2023aloha,pohland2026offload} and 360p or 240p in navigation~\cite{ko2026safernav}. A model can also take an upsampled frame, which sharpens its boundaries but takes longer; we compare the models at equal resolution. The frames of Sintel and KITTI are only 436 and 375 pixels high and are upsampled to 480p. \method outputs its maps at the resolution of the ground truth, at which we evaluate all methods.

\paragraph{Metrics.}
We use the boundary F1 of Depth Pro~\cite{bochkovskii2025depthpro}.
Two neighboring pixels form a boundary if the ratio of their depths exceeds a threshold.
F1 is the harmonic mean of precision (the share of predicted boundaries that are correct) and recall (the share of true boundaries that are found), and we report its weighted average over ten thresholds between 1.05 and 1.25.
A boundary that is one pixel off counts as wrong. The photographs come with foreground masks instead of ground-truth depth. These mark only some of the boundaries, so we report only the recall and call it photo recall.
For the entire depth map, we use the absolute relative error (AbsRel, lower is better) and $\delta_1$, the share of pixels whose depth is within a factor of 1.25 of the true depth. We align the predicted depth with the ground truth by one scale factor per video or single image.
F1 and photo recall are averages with equal weight for each dataset.

\paragraph{Base models.}
We refine the depth of five publicly available models. VGGT~\cite{wang2025vggt} and \pif~\cite{wang2026pi4} reconstruct a scene from many frames. The metric version of Depth Anything~3~\cite{lin2026depthanything3} and MoGe-3~\cite{kong2026moge3} predict depth from a single image. \hp H+~\cite{hu2026depthpro2}, the largest model of its family, is a video depth model designed for sharp boundaries.
Each model processes up to 32 frames at once. For the standard depth metrics, the multi-view models receive an entire sequence at once, as does \pif in \cref{tab:systems}. As a base model, \pif runs without its own depth refiner. The settings of all models are listed in Sec.~\sEval{} (supplement).

\input{sections/floats/five}
\input{sections/floats/refiners}
\input{sections/floats/qualitative}
\subsection{Improving different depth models}
\label{sec:transfer}

\method improves all five models at every resolution (\cref{tab:refiners,fig:realclip,fig:five}).
VGGT and \pif gain most in F1. At 360p, the F1 of VGGT rises from \nVggtB{} to \nVggtHB{} and that of \pif from \nPiB{} to \nPiHB.
The other three models are unseen during training. Of these, MoGe-3 and \hp H+, both designed for fine detail, gain \dMogeB{} and \dDpB{} points.
Photo recall improves for all models as well, although all training scenes are synthetic, and so does the F1 on iBims-1~\cite{koch2018ibims}, 100 indoor photographs with measured depth (Tab.~\sIbims). A version trained on the depth of \pif alone improves the other four models almost as much (Tab.~\sSingle).
F1 improves on all five datasets for every base model and resolution.
In \cref{fig:realclip}, \method sharpens the head of the deer and separates leaves that \pif merges (more examples: Sec.~\sExamples).

\paragraph{Accuracy of the entire depth map.}
AbsRel and $\delta_1$ also measure the depth away from the boundaries, where \method keeps the base depth.
Averaged over the four datasets, $\delta_1$ changes by at most \dAvgD{} points and AbsRel by at most \dAvgR{} for any base model and resolution. Thus, \method keeps the base geometry but does not improve it.

\input{sections/floats/systems}
\subsection{Comparison with refinement methods}
\label{sec:refiners}

We compare \method with four refinement methods. Prior Depth Anything~\cite{wang2025priorda}, Prompt Depth Anything~\cite{lin2025promptda} and MonoManiac~\cite{olech2026monomaniac} use their official weights and the input format with the highest F1 at 360p.
HairGuard~\cite{zhang2026hairguard} has no public code, so we reimplement its depth refinement and train it on the data of \method (version A).

On the same frames and the same base depth, \method has the highest F1 and the highest photo recall for all base models and resolutions (\cref{tab:refiners,fig:qualitative}).
It outperforms the second-best method, mostly Prompt Depth Anything, by \dGapMin{} to \dGapMax{} F1 points. Averaged over the five video datasets and iBims-1, its F1 is also the highest in all cases (Tab.~\sIbimsRef).
It also outperforms joint bilateral upsampling~\cite{kopf2007joint} and the guided filter~\cite{he2013guided}, which need no training (Tab.~\sClassic).
Prompt Depth Anything also loses more of the boundaries present in the base depth: at 360p, it preserves \nKeepPdaMin{} to \nKeepPdaMax{}\% of them and \method \nKeepOursMin{}\% (\cref{sec:analysis}, Tab.~\sEdges).
MonoManiac predicts many sharp boundaries one or two pixels off, which count as errors. With a tolerance of two pixels at 360p, it improves every base model, and \method outperforms it by \dTolMin{} to \dTolMax{} points (Tab.~\sTol).
\Cref{tab:refiners} gives means over three training runs of \method. Unless stated otherwise, all other results use the first run (Tab.~\sSeeds).

\input{sections/floats/speed}
\input{sections/floats/steps}
\subsection{Sharp video depth from a multi-view model}
\label{sec:systems}

\Cref{tab:systems,fig:speed} compare complete systems for video depth.
\pif with \method has on average sharper boundaries than \hp H+ at all three resolutions, with less than half the parameters. At 360p, its F1 is \nSysFB{} at \nMsFB{}~ms per frame, compared with \nSysHB{} at \nMsHB{}~ms for \hp H+, and it is also faster at 480p, but slower at 240p.
On iBims-1, it leads at 240p and 360p, and \hp H+ at 480p (Tab.~\sIbims).
The smaller \hp L is faster but has a lower F1.
On average over the four datasets, \pif with \method also has a lower AbsRel and a higher $\delta_1$ than \hp H+ at all three resolutions (Tabs.~\sStdA, \sStdB). Its AbsRel remains lower without the sequence on which the alignment of \hp H+ fails (Sec.~\sStdSec). \hp H+ is better on NYUv2, on Bonn at 240p and 360p, and in $\delta_1$ on KITTI. \pif with \method leads in F1, photo recall and AbsRel at every resolution in all three training runs (Tab.~\sSysSeeds).

To improve the geometry, we also fine-tune \pif for low-resolution frames and leave \method unchanged (Sec.~\sTuned). This lowers the average AbsRel to \tnAvgRelMA{}, \tnAvgRelMB{} and \tnAvgRelMC{} and keeps the boundaries equally sharp. Without alignment or camera parameters, the tuned system also has the most accurate metric depth of these systems at all three resolutions, on average over KITTI, Bonn and NYUv2 (AbsRel of \nMtOursA, \nMtOursB{} and \nMtOursC{} compared with \nMtHpA, \nMtHpB{} and \nMtHpC{} for \hp H+, Sec.~\sMetric). Averaged over the three resolutions, its depth error near boundaries also varies less from frame to frame: by \fkAvgTS{}\%, compared with \fkAvgT{}\% without \method and \fkAvgH{}\% for \hp H+ (Sec.~\sFlick).

\input{sections/floats/focal}
\input{sections/focal_exp}

\input{sections/floats/retrain}
\subsection{Which boundaries are restored}
\label{sec:analysis}

\method relies on what the base model has retained of a boundary.
We follow a line of ten pixels across each point of a true boundary and divide the depth change of a predicted map by the true change. A boundary counts as present, even if blurred, if this ratio is at least 30\%.

For \pif at 480p, the base depth retains \nBoBefore{}\% of the boundaries, and \method preserves \nHasAll{}\% of them (\cref{fig:steps}).
The other \nLack{}\% are missing, and \method restores \nDrawn{}\% of these. Over all base models, the retained share is \nRetainMin{} to \nRetainMax{}\% at 360p (Tab.~\sEdges).

At 360p, \method also removes \flyDropMin{} to \flyDropMax{}\% of the flying pixels on preserved boundaries. Over entire frames, their number changes less, by $-\flyAllHp{}$ to $+\flyAllMoUp{}$\%, because the boundaries that \method adds bring new ones (Sec.~\sEdgesSec).
Within three pixels of a boundary, the share of pixels on the correct surface rises from \olBaseB{} to \olOursB{}\%, and that between the two surfaces falls from \olBaseBtw{} to \olOursBtw{}\% on average (Tab.~\sNear).

\subsection{Ablation study}
\label{sec:ablation}

\input{sections/parts_reading}

\subsection{Limitations}
\label{sec:limits}
\method processes each frame separately and does not enforce temporal consistency.
Most boundaries missed by the base model stay missing.

%% file: sections/floats/five.tex
\begin{figure*}[t]
  \centering
  \includegraphics[width=\linewidth]{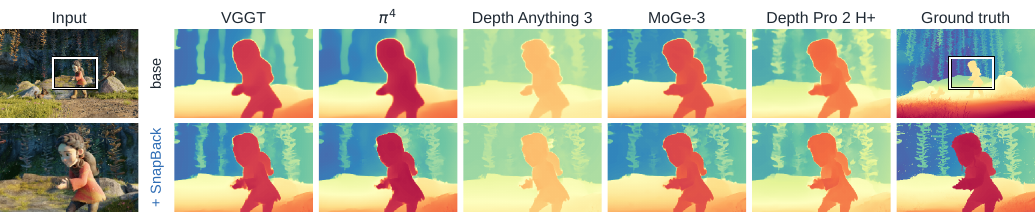}
  \caption{\textbf{Five depth models} before (top) and after \method (bottom) at 360p in the marked region. The first and last columns also show the entire frame. Frame from Spring~\cite{mehl2023spring}.}
  \label{fig:five}
\end{figure*}

%% file: sections/floats/refiners.tex
\begin{table*}[t]
  \centering\footnotesize
  \setlength{\tabcolsep}{5.45pt}
  \input{tables/refiners}
  \caption{\textbf{Refinement methods} on the same frames and base depth. Best values are bold, second-best underlined. For \method: mean and standard deviation of three training runs.
  HairGuard$^{\dagger}$ is our reimplementation, trained on the data of \method (A).}
  \label{tab:refiners}
\end{table*}

%% file: tables/refiners.tex
\begin{tabular}{@{}l*{5}{ccc}@{}}
\toprule
 & \multicolumn{3}{c}{VGGT} & \multicolumn{3}{c}{\pif} & \multicolumn{3}{c}{Depth Anything~3} & \multicolumn{3}{c}{MoGe-3} & \multicolumn{3}{c}{Depth Pro~2 H+} \\
\cmidrule(lr){2-4}\cmidrule(lr){5-7}\cmidrule(lr){8-10}\cmidrule(lr){11-13}\cmidrule(l){14-16}
Method & 240p & 360p & 480p & 240p & 360p & 480p & 240p & 360p & 480p & 240p & 360p & 480p & 240p & 360p & 480p \\
\midrule
\multicolumn{16}{@{}l}{\emph{Boundary F1}\,$\uparrow$} \\
No refinement & 6.2 & 6.5 & 6.7 & 6.3 & 7.6 & 10.3 & 9.5 & 9.8 & 9.8 & 14.2 & 17.1 & 18.6 & 12.4 & 18.9 & 23.0 \\
Prior Depth Anything~\cite{wang2025priorda} & 13.1 & 14.5 & 15.1 & 14.3 & 16.3 & 17.5 & 15.0 & 16.5 & 16.9 & \underline{17.4} & 18.7 & 19.1 & 16.0 & 18.2 & 18.8 \\
Prompt Depth Anything~\cite{lin2025promptda} & \underline{14.7} & \underline{17.5} & \underline{19.0} & \underline{15.1} & \underline{18.0} & \underline{20.1} & \underline{15.6} & \underline{18.0} & \underline{19.4} & 17.3 & \underline{20.1} & \underline{21.6} & \underline{17.4} & \underline{21.4} & \underline{23.2} \\
MonoManiac~\cite{olech2026monomaniac} & 6.4 & 6.7 & 6.8 & 6.7 & 7.2 & 7.8 & 7.3 & 7.6 & 7.6 & 8.2 & 8.5 & 8.5 & 8.2 & 9.0 & 9.2 \\
HairGuard$^{\dagger}$~\cite{zhang2026hairguard} (A) & 12.4 & 14.1 & 15.0 & 12.9 & 15.1 & 17.3 & 14.0 & 16.0 & 16.9 & 15.7 & 18.2 & 19.6 & 14.3 & 18.3 & 20.9 \\
\cmidrule{1-16}
\method (ours) & \textbf{19.0} & \textbf{21.9} & \textbf{23.1} & \textbf{19.7} & \textbf{23.3} & \textbf{26.3} & \textbf{20.2} & \textbf{23.2} & \textbf{24.9} & \textbf{21.0} & \textbf{24.8} & \textbf{27.3} & \textbf{21.1} & \textbf{25.7} & \textbf{28.9} \\
\quad standard deviation & {\scriptsize $\pm$.27} & {\scriptsize $\pm$.28} & {\scriptsize $\pm$.36} & {\scriptsize $\pm$.13} & {\scriptsize $\pm$.16} & {\scriptsize $\pm$.27} & {\scriptsize $\pm$.14} & {\scriptsize $\pm$.18} & {\scriptsize $\pm$.28} & {\scriptsize $\pm$.20} & {\scriptsize $\pm$.16} & {\scriptsize $\pm$.23} & {\scriptsize $\pm$.12} & {\scriptsize $\pm$.07} & {\scriptsize $\pm$.14} \\
\midrule
\multicolumn{16}{@{}l}{\emph{Photo recall}\,$\uparrow$} \\
No refinement & 0.7 & 0.4 & 0.3 & 1.2 & 1.8 & 2.5 & 3.1 & 3.2 & 3.3 & 3.6 & 5.4 & 6.6 & 2.8 & 5.6 & 7.8 \\
Prior Depth Anything~\cite{wang2025priorda} & 2.1 & 1.9 & 2.0 & 4.2 & 5.1 & 5.7 & 5.3 & 6.1 & 6.3 & 6.1 & 6.9 & 7.0 & 6.2 & 7.0 & 7.2 \\
Prompt Depth Anything~\cite{lin2025promptda} & \underline{3.8} & \underline{4.3} & \underline{4.4} & \underline{5.5} & \underline{6.6} & 6.9 & 5.5 & 6.6 & 6.7 & 5.8 & 7.0 & 7.2 & 6.1 & 7.2 & 7.4 \\
MonoManiac~\cite{olech2026monomaniac} & 2.8 & 2.0 & 1.9 & 5.0 & 5.6 & 5.8 & \underline{6.0} & 6.2 & 6.2 & \underline{6.3} & 6.4 & 6.4 & \underline{7.0} & 7.3 & 7.3 \\
HairGuard$^{\dagger}$~\cite{zhang2026hairguard} (A) & 2.2 & 2.2 & 2.6 & 4.2 & 6.0 & \underline{7.3} & 5.1 & \underline{6.9} & \underline{8.1} & 5.6 & \underline{7.4} & \underline{8.5} & 6.2 & \underline{8.5} & \underline{10.0} \\
\cmidrule{1-16}
\method (ours) & \textbf{6.1} & \textbf{5.5} & \textbf{4.7} & \textbf{9.6} & \textbf{11.2} & \textbf{12.2} & \textbf{9.0} & \textbf{10.0} & \textbf{10.8} & \textbf{9.9} & \textbf{11.4} & \textbf{12.4} & \textbf{9.8} & \textbf{11.1} & \textbf{11.9} \\
\quad standard deviation & {\scriptsize $\pm$.25} & {\scriptsize $\pm$.30} & {\scriptsize $\pm$.37} & {\scriptsize $\pm$.15} & {\scriptsize $\pm$.19} & {\scriptsize $\pm$.50} & {\scriptsize $\pm$.15} & {\scriptsize $\pm$.21} & {\scriptsize $\pm$.39} & {\scriptsize $\pm$.25} & {\scriptsize $\pm$.20} & {\scriptsize $\pm$.33} & {\scriptsize $\pm$.12} & {\scriptsize $\pm$.08} & {\scriptsize $\pm$.45} \\
\bottomrule
\end{tabular}

%% file: sections/floats/qualitative.tex
\begin{figure*}[t]
  \centering
  \includegraphics[width=\linewidth]{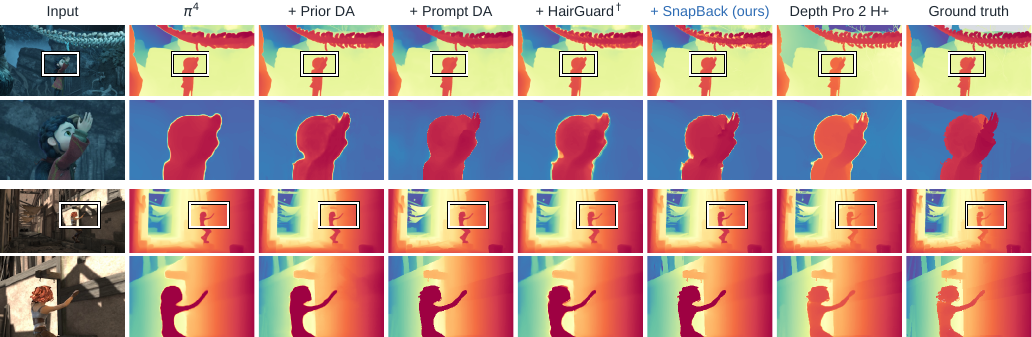}
  \caption{\textbf{Refinement of the same base depth}, predicted by \pif at 360p, and \hp H+ for comparison (DA: Depth Anything; $^{\dagger}$: our reimplementation, trained on our data). The second rows enlarge the marked regions. Frames from Spring~\cite{mehl2023spring} and Sintel~\cite{butler2012sintel}.}
  \label{fig:qualitative}
\end{figure*}

%% file: sections/floats/systems.tex
\begin{table*}[t]
  \centering\footnotesize
  \setlength{\tabcolsep}{2.75pt}
  \input{tables/systems}
  \caption{\textbf{Complete systems} on all frames and photographs.
  Time per frame for $960{\times}540$ output pixels on one RTX~5090. AbsRel: mean over Sintel, Bonn, KITTI and NYUv2. Metric: AbsRel without alignment (Sec.~\sMetric), mean over KITTI, Bonn, NYUv2 and all resolutions (--: not available from images alone). \pif alone includes its own depth refiner; without it, as the base model of \method (Sec.~\sEval), its AbsRel is \nStdAvgRelPiBA{}, \nStdAvgRelPiBB{} and \nStdAvgRelPiBC. Tuned: fine-tuned by us. Best values are bold, second-best underlined.}
  \label{tab:systems}
\end{table*}

%% file: tables/systems.tex
\begin{tabular}{@{}lc*{3}{cccc}c@{}}
\toprule
 & Params & \multicolumn{4}{c}{240p} & \multicolumn{4}{c}{360p} & \multicolumn{4}{c}{480p} & All \\
\cmidrule(lr){3-6}\cmidrule(lr){7-10}\cmidrule(lr){11-14}\cmidrule(l){15-15}
Method & (M) & ms\,$\downarrow$ & F1\,$\uparrow$ & Photo\,$\uparrow$ & AbsRel\,$\downarrow$ & ms\,$\downarrow$ & F1\,$\uparrow$ & Photo\,$\uparrow$ & AbsRel\,$\downarrow$ & ms\,$\downarrow$ & F1\,$\uparrow$ & Photo\,$\uparrow$ & AbsRel\,$\downarrow$ & Metric\,$\downarrow$ \\
\midrule
VGGT~\cite{wang2025vggt} & 942 & 23.3 & 6.5 & 0.7 & .124 & 23.3 & 6.9 & 0.4 & .119 & 23.3 & 7.1 & 0.4 & .116 & -- \\
$\pi^3$~\cite{wang2026pi3} & 825 & 33.9 & 8.9 & 1.7 & .086 & 33.9 & 9.1 & 1.3 & \underline{.085} & 34.0 & 9.2 & 1.0 & .089 & -- \\
\pif~\cite{wang2026pi4} & 331 & 39.5 & 6.8 & 1.5 & .085 & 62.8 & 10.4 & 2.6 & .095 & 99.9 & 12.6 & 3.5 & .107 & .133 \\
Depth Anything~3~\cite{lin2026depthanything3} & 334 & \underline{5.6} & 9.5 & 3.2 & .149 & \textbf{5.6} & 9.8 & 3.3 & .145 & \textbf{5.7} & 9.9 & 3.3 & .148 & -- \\
MoGe-3~\cite{kong2026moge3} & 370 & 88.1 & 14.7 & 3.6 & .133 & 88.6 & 17.6 & 5.4 & .128 & 88.4 & 19.1 & 6.5 & .126 & .171 \\
Depth Pro~2 L~\cite{hu2026depthpro2} & 334 & \textbf{4.1} & 11.7 & 3.3 & .130 & \underline{11.1} & 17.9 & 6.2 & .132 & 24.6 & 22.3 & 8.2 & .115 & .196 \\
Depth Pro~2 H+~\cite{hu2026depthpro2} & 872 & 7.6 & 12.4 & 2.9 & .102 & 20.5 & 18.9 & 5.8 & .095 & 44.3 & 22.9 & 8.0 & .089 & .175 \\
\midrule
Depth Anything~3 + \method (ours) & 435 & 8.9 & \textbf{20.5} & 9.1 & .148 & 12.9 & 23.5 & 10.2 & .151 & \underline{21.0} & 25.5 & \underline{11.2} & .149 & -- \\
\pif + \method (ours) & 383 & 9.5 & 20.1 & \underline{9.5} & \underline{.084} & 17.3 & \underline{23.7} & \underline{11.0} & .086 & 36.2 & \underline{26.9} & \textbf{12.4} & \underline{.079} & \underline{.128} \\
Tuned \pif + \method (ours) & 383 & 9.5 & \underline{20.2} & \textbf{9.6} & \textbf{.080} & 17.3 & \textbf{23.8} & \textbf{11.1} & \textbf{.080} & 36.2 & \textbf{27.0} & \textbf{12.4} & \textbf{.076} & \textbf{.105} \\
\bottomrule
\end{tabular}

%% file: sections/floats/speed.tex
\begin{figure}[t]
  \centering
  \includegraphics[width=\linewidth]{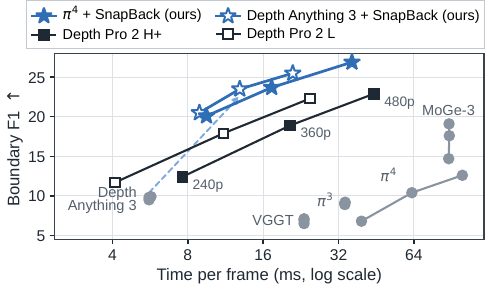}
  \caption{\textbf{Boundary accuracy and speed} of the systems in \cref{tab:systems}. Dashed line: adding \method to Depth Anything~3 at 360p.}
  \label{fig:speed}
\end{figure}

%% file: sections/floats/steps.tex
\begin{figure}[t]
  \centering
  \includegraphics[width=\linewidth]{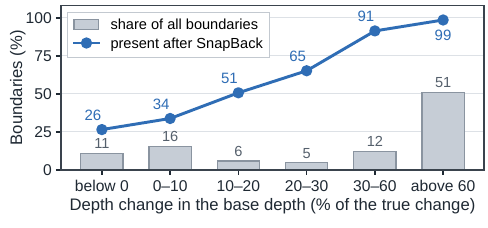}
  \caption{\textbf{Boundaries before and after \method} for \pif at 480p. True boundaries are grouped by the share of the depth change that the base depth contains (below 0: wrong sign). The line gives the share of each group that is present after \method.}
  \label{fig:steps}
\end{figure}

%% file: sections/floats/focal.tex
\begin{table}[t]
  \centering\footnotesize
  \setlength{\tabcolsep}{4pt}
  \input{tables/focal}
  \caption{\textbf{Focal length estimated from video}, average over \fcSets{} datasets: median relative error over the videos of a dataset, and share of videos with an error below 10 and 25\%.}
  \label{tab:focal}
\end{table}

%% file: tables/focal.tex
\begin{tabular}{@{}lccc@{}}
\toprule
Method & Mean error (\%)\,$\downarrow$ & Within 10\%\,$\uparrow$ & Within 25\%\,$\uparrow$ \\
\midrule
\hp~\cite{hu2026depthpro2} & 13.5 & 51 & 88 \\
MoGe-3~\cite{kong2026moge3} & 16.1 & 39 & 81 \\
VGGT~\cite{wang2025vggt} & 7.8 & 65 & 87 \\
AnyCalib~\cite{tirado2025anycalib} & 10.5 & 59 & 85 \\
GeoCalib~\cite{veicht2024geocalib} & 16.6 & 43 & 72 \\
\midrule
Ours, 240p & 8.5 & 69 & 91 \\
Ours, 360p & 7.2 & \textbf{76} & 92 \\
Ours, 480p & \textbf{6.7} & 75 & \textbf{93} \\
\bottomrule
\end{tabular}

%% file: sections/focal_exp.tex
\paragraph{Focal length.}
\Cref{tab:focal} compares our estimate of the focal length (\cref{sec:focal}) with \hp, MoGe-3, VGGT and two models made for camera calibration, AnyCalib and GeoCalib, which all receive full-size frames.
On average over \fcSets{} datasets with \fcVid{} videos with known cameras, our error at 360p and 480p is lower than that of all other methods. With the same low-resolution frames, it is lower than that of VGGT, the best of these methods, at all three resolutions (\fcOursMin{} to \fcOursMax{}\% compared with \fcVgMin{} to \fcVgMax{}\%). The share of videos within 10\% and within 25\% of the true focal length is the highest at all three resolutions.
On single photographs and with long lenses, \hp is usually more accurate (Sec.~\sFocal).

%% file: sections/floats/retrain.tex
\begin{table}[t]
  \centering\footnotesize
  \setlength{\tabcolsep}{4pt}
  \input{tables/retrain}
  \caption{\textbf{Ablation study} on four base models (not VGGT): mean and standard deviation of three runs, 12k iterations (final: 38k).}
  \label{tab:retrain}
\end{table}

%% file: tables/retrain.tex
\begin{tabular}{@{}l*{2}{cc}@{}}
\toprule
 & \multicolumn{2}{c}{Boundary F1\,$\uparrow$} & \multicolumn{2}{c}{Photo recall\,$\uparrow$} \\
\cmidrule(lr){2-3}\cmidrule(l){4-5}
Variant & 240p & 360p & 240p & 360p \\
\midrule
Base models & 10.6 & 13.3 & 2.7 & 4.0 \\
\midrule
w/o low-resolution inputs & 14.9{\scriptsize $\pm$.26} & 20.6{\scriptsize $\pm$.30} & 4.1{\scriptsize $\pm$.07} & 7.5{\scriptsize $\pm$.14} \\
w/o smooth-error removal & 17.3{\scriptsize $\pm$.30} & 21.1{\scriptsize $\pm$.27} & 8.3{\scriptsize $\pm$.11} & 9.5{\scriptsize $\pm$.07} \\
w/o boundary loss & 18.0{\scriptsize $\pm$.20} & 21.6{\scriptsize $\pm$.16} & 9.0{\scriptsize $\pm$.17} & 10.3{\scriptsize $\pm$.21} \\
\midrule
w/o learned upsampling & 14.5{\scriptsize $\pm$.17} & 18.7{\scriptsize $\pm$.24} & 3.9{\scriptsize $\pm$.05} & 6.4{\scriptsize $\pm$.08} \\
\quad w/o convex upsampling & 18.4{\scriptsize $\pm$.37} & 22.1{\scriptsize $\pm$.28} & 7.5{\scriptsize $\pm$.16} & 9.3{\scriptsize $\pm$.12} \\
\quad w/o displacement & 19.2{\scriptsize $\pm$.34} & 23.2{\scriptsize $\pm$.24} & 9.0{\scriptsize $\pm$.09} & \textbf{10.7}{\scriptsize $\pm$.06} \\
w/o image encoder & 17.1{\scriptsize $\pm$.19} & 20.7{\scriptsize $\pm$.20} & 7.8{\scriptsize $\pm$.09} & 9.4{\scriptsize $\pm$.11} \\
\midrule
\method (full) & \textbf{19.5}{\scriptsize $\pm$.12} & \textbf{23.3}{\scriptsize $\pm$.01} & \textbf{9.1}{\scriptsize $\pm$.28} & 10.6{\scriptsize $\pm$.17} \\
\bottomrule
\end{tabular}

%% file: sections/parts_reading.tex
We remove one component at a time and train \method from scratch (\cref{tab:retrain}).
At 240p, the learned upsampling contributes most: with bilinear interpolation instead, F1 drops by \rtUpFA{} points.
Training on low-resolution inputs is almost as important (\rtLowFA{} points).
The image encoder, the removal of smooth errors from the target (\cref{eq:target}) and the boundary loss each contribute \rtPairFA{} to \rtEncFA{} points.
The displacement adds \rtDspFA{} points on average and also helps the final model (Sec.~\sParts).

%% file: sections/5_conclusion.tex
\section{Conclusion}
\label{sec:conclusion}
Blurred object boundaries can be sharpened without replacing or retraining the model.
The predicted depth often retains both surfaces, and the image locates the boundary, which reduces the task to choosing the correct surface for each pixel.
\method learns this choice once and also applies to unseen models, even to those designed for sharp boundaries.
A model can thus be chosen for its geometry and still provide sharp boundaries, as our results on video depth show.
Boundaries absent from the predicted depth remain the main open problem. Neighboring frames may supply the missing evidence and stabilize the depth over time.

%% file: tables/s_schedule.tex
\begin{tabular}{@{}lllcc@{}}
\toprule
Weights & Base depth & Encoder & Iterations & Peak LR \\
\midrule
both, correction only & VGGT, fine-tuned & ViT-L & 20{,}000 & $3{\times}10^{-4}$ \\
both & VGGT, fine-tuned & ViT-L & 4{,}000 & $5{\times}10^{-5}$ \\
\midrule
240p, 360p & \pif & ViT-L & 2{,}000 & $2.5{\times}10^{-5}$ \\
240p, 360p & \pif & ViT-B & 12{,}000 & $4{\times}10^{-4}$ \\
\midrule
480p & \pif & ViT-B & 12{,}000 & $4{\times}10^{-4}$ \\
480p & \pif, coarser & ViT-B & 12{,}000 & $4{\times}10^{-4}$ \\
\bottomrule
\end{tabular}

%% file: tables/s_train.tex
\begin{tabular}{@{}lc@{}}
\toprule
Dataset & Clips \\
\midrule
Dynamic Replica~\cite{karaev2023dynamicstereo} & 481 \\
Kubric~\cite{greff2022kubric} & 400 \\
MVS-Synth~\cite{huang2018deepmvs} & 240 \\
PointOdyssey~\cite{zheng2023pointodyssey} & 524 \\
Hypersim~\cite{roberts2021hypersim} & 286 \\
TartanAir~\cite{wang2020tartanair} & 569 \\
Virtual KITTI 2~\cite{cabon2020vkitti2} & 296 \\
\midrule
Total & 2{,}796 \\
\bottomrule
\end{tabular}

%% file: sections/floats/scratch.tex
\begin{table}[t]
  \centering\footnotesize
  \setlength{\tabcolsep}{4.6pt}
  \input{tables/scratch}
  \caption{\textbf{Training with a single base model.} Boundary F1 of \method (ours) and of a version that was trained only on the depth of \pif. At 480p, both were trained with the point refinement and are used without it. Better values are bold.}
  \label{tab:scratch}
\end{table}

%% file: tables/scratch.tex
\begin{tabular}{@{}l*{3}{cc}@{}}
\toprule
 & \multicolumn{2}{c}{240p} & \multicolumn{2}{c}{360p} & \multicolumn{2}{c}{480p} \\
\cmidrule(lr){2-3}\cmidrule(lr){4-5}\cmidrule(l){6-7}
Base model & ours & \pif only & ours & \pif only & ours & \pif only \\
\midrule
VGGT & \textbf{19.2} & 18.9 & \textbf{22.0} & 21.4 & \textbf{23.5} & 22.7 \\
Depth Anything~3 & \textbf{20.1} & 20.0 & \textbf{23.2} & 22.9 & \textbf{25.2} & 24.5 \\
MoGe-3 & 20.9 & \textbf{21.0} & \textbf{24.8} & \textbf{24.8} & \textbf{27.6} & 26.9 \\
Depth Pro~2 H+ & \textbf{21.2} & 21.1 & \textbf{25.8} & 25.7 & \textbf{29.1} & 28.5 \\
\bottomrule
\end{tabular}

%% file: tables/s_sets.tex
\begin{tabular}{@{}l*{3}{ccccc}@{}}
\toprule
 & \multicolumn{5}{c}{240p} & \multicolumn{5}{c}{360p} & \multicolumn{5}{c}{480p} \\
\cmidrule(lr){2-6}\cmidrule(lr){7-11}\cmidrule(l){12-16}
Method & Sin. & Mon. & Spr. & Unr. & Urb. & Sin. & Mon. & Spr. & Unr. & Urb. & Sin. & Mon. & Spr. & Unr. & Urb. \\
\midrule
VGGT & 12.3 & 6.9 & 6.2 & 3.7 & 2.0 & 13.0 & 7.5 & 6.4 & 3.9 & 1.9 & 14.0 & 7.5 & 6.4 & 3.8 & 2.0 \\
\quad + \method & \textbf{38.0} & \textbf{19.5} & \textbf{15.2} & \textbf{12.6} & \textbf{10.5} & \textbf{40.6} & \textbf{20.7} & \textbf{17.4} & \textbf{16.5} & \textbf{15.0} & \textbf{39.9} & \textbf{23.4} & \textbf{16.6} & \textbf{19.2} & \textbf{18.4} \\
\midrule
\pif & 14.8 & 6.4 & 6.1 & 2.2 & 2.1 & 16.0 & 8.7 & 7.6 & 3.3 & 2.4 & 21.6 & 12.0 & 9.2 & 5.0 & 3.7 \\
\quad + \method & \textbf{36.8} & \textbf{23.0} & \textbf{15.5} & \textbf{11.5} & \textbf{11.4} & \textbf{40.5} & \textbf{25.0} & \textbf{18.5} & \textbf{16.0} & \textbf{16.7} & \textbf{42.8} & \textbf{29.3} & \textbf{19.6} & \textbf{19.6} & \textbf{21.6} \\
\midrule
Depth Anything~3 & 19.9 & 10.7 & 8.4 & 4.2 & 4.3 & 20.4 & 11.2 & 8.7 & 4.2 & 4.4 & 20.8 & 11.1 & 8.7 & 4.3 & 4.3 \\
\quad + \method & \textbf{38.9} & \textbf{22.3} & \textbf{14.9} & \textbf{11.7} & \textbf{12.9} & \textbf{42.1} & \textbf{23.8} & \textbf{17.1} & \textbf{14.9} & \textbf{18.4} & \textbf{42.2} & \textbf{26.7} & \textbf{17.4} & \textbf{17.3} & \textbf{22.5} \\
\midrule
MoGe-3 & 28.0 & 18.7 & 12.6 & 5.8 & 6.1 & 33.1 & 22.3 & 14.3 & 8.0 & 8.0 & 34.8 & 24.4 & 15.0 & 9.8 & 9.0 \\
\quad + \method & \textbf{40.2} & \textbf{21.6} & \textbf{16.9} & \textbf{12.9} & \textbf{12.9} & \textbf{44.5} & \textbf{24.2} & \textbf{19.7} & \textbf{16.8} & \textbf{18.6} & \textbf{45.4} & \textbf{27.7} & \textbf{20.6} & \textbf{20.5} & \textbf{23.5} \\
\midrule
Depth Pro~2 H+ & 24.1 & 14.6 & 11.7 & 4.6 & 7.1 & 34.8 & 22.4 & 16.5 & 8.7 & 12.0 & 41.1 & 26.5 & 19.6 & 11.8 & 16.0 \\
\quad + \method & \textbf{40.7} & \textbf{21.7} & \textbf{16.8} & \textbf{12.5} & \textbf{14.3} & \textbf{46.3} & \textbf{24.3} & \textbf{20.3} & \textbf{17.0} & \textbf{21.0} & \textbf{48.2} & \textbf{26.8} & \textbf{22.5} & \textbf{21.0} & \textbf{26.7} \\
\bottomrule
\end{tabular}

%% file: tables/s_pr.tex
\begin{tabular}{@{}l*{3}{ccc}@{}}
\toprule
 & \multicolumn{3}{c}{240p} & \multicolumn{3}{c}{360p} & \multicolumn{3}{c}{480p} \\
\cmidrule(lr){2-4}\cmidrule(lr){5-7}\cmidrule(l){8-10}
Method & P\,$\uparrow$ & R\,$\uparrow$ & $\delta_1$\,$\uparrow$ & P\,$\uparrow$ & R\,$\uparrow$ & $\delta_1$\,$\uparrow$ & P\,$\uparrow$ & R\,$\uparrow$ & $\delta_1$\,$\uparrow$ \\
\midrule
VGGT & 10.8 & 5.8 & 79.3 & 11.0 & 6.3 & 78.9 & 11.1 & 6.5 & 79.1 \\
\quad + \method & \textbf{27.1} & \textbf{18.2} & \textbf{79.4} & \textbf{31.0} & \textbf{20.4} & \textbf{79.1} & \textbf{32.7} & \textbf{21.5} & \textbf{79.3} \\
\midrule
\pif & 9.8 & 7.0 & 85.6 & 11.3 & 8.4 & 87.2 & 14.4 & 11.1 & 87.7 \\
\quad + \method & \textbf{25.5} & \textbf{20.2} & \textbf{86.2} & \textbf{29.7} & \textbf{23.2} & \textbf{87.5} & \textbf{32.6} & \textbf{26.1} & \textbf{87.9} \\
\midrule
Depth Anything~3 & 15.0 & 9.1 & \textbf{69.8} & 15.1 & 9.5 & 70.5 & 15.0 & 9.7 & 70.5 \\
\quad + \method & \textbf{27.4} & \textbf{19.1} & 69.7 & \textbf{31.1} & \textbf{21.6} & \textbf{70.6} & \textbf{33.3} & \textbf{23.2} & \textbf{70.7} \\
\midrule
MoGe-3 & 17.7 & 16.1 & \textbf{75.7} & 21.0 & 19.1 & \textbf{76.4} & 22.6 & 20.2 & 76.5 \\
\quad + \method & \textbf{24.6} & \textbf{22.8} & 75.3 & \textbf{28.8} & \textbf{26.1} & 76.3 & \textbf{31.5} & \textbf{28.7} & 76.5 \\
\midrule
Depth Pro~2 H+ & 15.8 & 14.5 & \textbf{79.4} & 22.1 & 21.6 & \textbf{82.5} & 26.1 & 25.9 & \textbf{83.5} \\
\quad + \method & \textbf{24.5} & \textbf{22.9} & 79.2 & \textbf{28.4} & \textbf{27.6} & 82.2 & \textbf{30.5} & \textbf{31.5} & 83.2 \\
\bottomrule
\end{tabular}

%% file: tables/s_setsall.tex
\begin{tabular}{@{}l*{3}{cc}@{}}
\toprule
 & \multicolumn{2}{c}{240p} & \multicolumn{2}{c}{360p} & \multicolumn{2}{c}{480p} \\
\cmidrule(lr){2-3}\cmidrule(lr){4-5}\cmidrule(l){6-7}
Dataset & H+ & ours & H+ & ours & H+ & ours \\
\midrule
Sintel & 23.7 & \textbf{37.0} & 34.4 & \textbf{40.8} & 40.4 & \textbf{42.7} \\
Monkaa & 15.6 & \textbf{25.0} & 23.2 & \textbf{27.2} & 27.4 & \textbf{31.6} \\
Spring & 11.6 & \textbf{15.7} & 16.4 & \textbf{18.5} & 19.4 & \textbf{19.8} \\
UnrealStereo4K & 3.9 & \textbf{11.6} & 7.8 & \textbf{15.7} & 10.9 & \textbf{19.3} \\
UrbanSyn & 7.4 & \textbf{11.2} & 12.5 & \textbf{16.2} & 16.6 & \textbf{20.9} \\
\midrule
Mean & 12.4 & \textbf{20.1} & 18.9 & \textbf{23.7} & 22.9 & \textbf{26.9} \\
\bottomrule
\end{tabular}

%% file: tables/s_syspr.tex
\begin{tabular}{@{}l*{3}{cc}@{}}
\toprule
 & \multicolumn{2}{c}{240p} & \multicolumn{2}{c}{360p} & \multicolumn{2}{c}{480p} \\
\cmidrule(lr){2-3}\cmidrule(lr){4-5}\cmidrule(l){6-7}
Method & P\,$\uparrow$ & R\,$\uparrow$ & P\,$\uparrow$ & R\,$\uparrow$ & P\,$\uparrow$ & R\,$\uparrow$ \\
\midrule
\hp H+ & 14.8 & 15.2 & 21.1 & 22.4 & 25.0 & 26.9 \\
\pif + \method & 26.2 & 20.6 & 30.4 & 23.5 & 33.3 & 26.3 \\
Tuned \pif + \method & 26.3 & 20.5 & 30.7 & 23.3 & 33.7 & 26.2 \\
\bottomrule
\end{tabular}

%% file: tables/s_ibims.tex
\begin{tabular}{@{}l*{3}{ccc}@{}}
\toprule
 & \multicolumn{3}{c}{F1\,$\uparrow$} & \multicolumn{3}{c}{Precision\,$\uparrow$} & \multicolumn{3}{c}{Recall\,$\uparrow$} \\
\cmidrule(lr){2-4}\cmidrule(lr){5-7}\cmidrule(l){8-10}
Method & 240p & 360p & 480p & 240p & 360p & 480p & 240p & 360p & 480p \\
\midrule
VGGT & 8.3 & 3.7 & 5.2 & 15.1 & 9.0 & 11.8 & 6.8 & 2.8 & 4.0 \\
\quad + \method & \textbf{18.8} & \textbf{15.1} & \textbf{15.7} & \textbf{22.0} & \textbf{22.2} & \textbf{21.3} & \textbf{17.7} & \textbf{12.5} & \textbf{13.3} \\
\midrule
\pif & 5.2 & 8.9 & 11.3 & 11.2 & 16.2 & 18.9 & 4.4 & 7.5 & 9.6 \\
\quad + \method & \textbf{17.1} & \textbf{19.1} & \textbf{19.7} & \textbf{21.5} & \textbf{22.9} & \textbf{23.2} & \textbf{15.5} & \textbf{17.7} & \textbf{18.3} \\
\midrule
Depth Anything~3 & 12.2 & 12.7 & 12.8 & 19.5 & 19.8 & 19.8 & 10.3 & 10.9 & 11.0 \\
\quad + \method & \textbf{19.2} & \textbf{20.3} & \textbf{20.3} & \textbf{21.3} & \textbf{22.3} & \textbf{22.2} & \textbf{18.8} & \textbf{19.9} & \textbf{20.0} \\
\midrule
MoGe-3 & 12.4 & 16.3 & 20.1 & \textbf{22.7} & \textbf{26.3} & \textbf{27.0} & 10.8 & 14.1 & 17.7 \\
\quad + \method & \textbf{19.7} & \textbf{21.1} & \textbf{21.6} & 21.4 & 22.9 & 23.2 & \textbf{19.8} & \textbf{21.1} & \textbf{21.6} \\
\midrule
\hp H+ & 10.3 & 16.0 & 21.0 & 19.6 & \textbf{25.0} & \textbf{26.2} & 8.9 & 13.9 & 18.7 \\
\quad + \method & \textbf{18.7} & \textbf{20.7} & \textbf{21.5} & \textbf{20.4} & 22.0 & 22.0 & \textbf{18.7} & \textbf{21.0} & \textbf{22.5} \\
\midrule
Tuned \pif + \method & 17.2 & 19.1 & 19.8 & 21.5 & 22.8 & 23.2 & 15.6 & 17.7 & 18.4 \\
\bottomrule
\end{tabular}

%% file: tables/s_ibims_ref.tex
\begin{tabular}{@{}l*{5}{ccc}c@{}}
\toprule
 & \multicolumn{3}{c}{VGGT} & \multicolumn{3}{c}{\pif} & \multicolumn{3}{c}{Depth Anything~3} & \multicolumn{3}{c}{MoGe-3} & \multicolumn{3}{c}{Depth Pro~2 H+} & \\
\cmidrule(lr){2-4}\cmidrule(lr){5-7}\cmidrule(lr){8-10}\cmidrule(lr){11-13}\cmidrule(lr){14-16}
Method & 240p & 360p & 480p & 240p & 360p & 480p & 240p & 360p & 480p & 240p & 360p & 480p & 240p & 360p & 480p & Mean \\
\midrule
\multicolumn{17}{@{}l}{\emph{Boundary F1}\,$\uparrow$} \\
No refinement & 8.3 & 3.7 & 5.2 & 5.2 & 8.9 & 11.3 & 12.2 & 12.7 & 12.8 & 12.4 & 16.3 & 20.1 & 10.3 & 16.0 & 21.0 & 11.8 \\
Guided filter & 6.2 & 3.2 & 5.4 & 4.9 & 8.0 & 10.7 & 7.8 & 10.0 & 12.2 & 8.9 & 11.8 & 15.9 & 8.2 & 11.7 & 16.7 & 9.5 \\
Joint bilateral upsampling & 9.9 & 4.9 & 6.8 & 8.3 & 10.5 & 12.7 & 11.6 & 12.8 & 14.2 & 13.6 & 15.5 & 18.8 & 12.1 & 15.0 & 19.3 & 12.4 \\
Prior Depth Anything & 13.6 & 12.2 & 13.9 & 12.5 & 15.3 & 16.4 & 14.6 & 16.3 & 16.9 & 16.0 & 17.7 & 18.6 & 15.2 & 17.5 & 18.8 & 15.7 \\
Prompt Depth Anything & \textbf{18.9} & \textbf{19.3} & \textbf{19.6} & \textbf{18.4} & \textbf{19.5} & \textbf{19.8} & \textbf{19.3} & 20.0 & 20.1 & \textbf{20.1} & 20.8 & 20.9 & \textbf{19.6} & 20.6 & 21.2 & \textbf{19.9} \\
MonoManiac & 9.0 & 5.8 & 7.4 & 7.9 & 9.4 & 10.0 & 10.2 & 10.7 & 10.8 & 11.0 & 11.4 & 11.5 & 10.3 & 11.3 & 11.7 & 9.9 \\
HairGuard$^{\dagger}$ (A) & 13.1 & 8.8 & 12.3 & 11.1 & 14.2 & 16.8 & 14.5 & 16.8 & 18.5 & 14.8 & 17.9 & 21.6 & 13.5 & 17.5 & \textbf{21.9} & 15.6 \\
\method (ours) & 18.8 & 15.3 & 15.5 & 17.2 & 19.2 & 19.7 & 19.2 & \textbf{20.3} & \textbf{20.5} & 19.8 & \textbf{21.2} & \textbf{21.8} & 18.7 & \textbf{20.8} & 21.6 & 19.3 \\
\midrule
\multicolumn{17}{@{}l}{\emph{Precision}\,$\uparrow$} \\
No refinement & 15.1 & 9.0 & 11.8 & 11.2 & 16.2 & 18.9 & 19.5 & 19.8 & 19.8 & 22.7 & 26.3 & \textbf{27.0} & 19.6 & 25.0 & \textbf{26.2} & 19.2 \\
Guided filter & 15.7 & 11.5 & 15.9 & 13.5 & 18.5 & 21.8 & 18.1 & 21.3 & 23.3 & 19.8 & 23.5 & 25.8 & 18.2 & 22.5 & 24.9 & 19.6 \\
Joint bilateral upsampling & 19.0 & 16.3 & 19.2 & 16.9 & 20.3 & 23.0 & 19.6 & 21.6 & 23.5 & 22.3 & 24.9 & 26.9 & 20.4 & 23.6 & 25.7 & 21.5 \\
Prior Depth Anything & \textbf{24.3} & \textbf{24.8} & \textbf{25.4} & \textbf{23.1} & \textbf{25.5} & \textbf{25.8} & 24.4 & \textbf{25.2} & \textbf{25.4} & \textbf{25.7} & \textbf{26.6} & 26.7 & \textbf{24.8} & \textbf{25.5} & 26.0 & \textbf{25.3} \\
Prompt Depth Anything & 22.7 & 23.2 & 23.1 & 22.4 & 22.8 & 22.7 & 23.2 & 23.1 & 22.8 & 23.6 & 23.8 & 23.3 & 22.8 & 23.0 & 23.0 & 23.0 \\
MonoManiac & 12.1 & 9.2 & 10.9 & 11.2 & 12.3 & 12.5 & 12.7 & 12.8 & 12.6 & 13.1 & 13.2 & 12.9 & 12.6 & 13.0 & 12.7 & 12.3 \\
HairGuard$^{\dagger}$ (A) & 24.0 & 20.7 & 22.8 & 22.7 & 24.5 & 24.5 & \textbf{24.5} & \textbf{25.2} & 24.4 & 25.2 & 26.1 & 24.9 & 24.0 & 25.2 & 23.8 & 24.2 \\
\method (ours) & 22.0 & 22.2 & 21.5 & 21.5 & 22.9 & 23.3 & 21.2 & 22.3 & 22.4 & 21.4 & 22.9 & 23.4 & 20.4 & 22.1 & 22.1 & 22.1 \\
\midrule
\multicolumn{17}{@{}l}{\emph{Recall}\,$\uparrow$} \\
No refinement & 6.8 & 2.8 & 4.0 & 4.4 & 7.5 & 9.6 & 10.3 & 10.9 & 11.0 & 10.8 & 14.1 & 17.7 & 8.9 & 13.9 & 18.7 & 10.1 \\
Guided filter & 5.2 & 2.4 & 4.1 & 4.1 & 6.6 & 9.0 & 6.6 & 8.4 & 10.2 & 7.6 & 10.1 & 13.9 & 7.0 & 10.1 & 15.0 & 8.0 \\
Joint bilateral upsampling & 7.9 & 3.4 & 4.8 & 6.6 & 8.4 & 10.2 & 9.7 & 10.6 & 11.5 & 11.4 & 13.0 & 16.0 & 10.2 & 12.7 & 16.7 & 10.2 \\
Prior Depth Anything & 11.2 & 9.5 & 11.1 & 10.2 & 12.8 & 14.0 & 12.2 & 14.0 & 14.6 & 13.7 & 15.4 & 16.4 & 13.0 & 15.5 & 16.9 & 13.4 \\
Prompt Depth Anything & 17.0 & \textbf{17.5} & \textbf{18.0} & \textbf{16.4} & \textbf{18.0} & \textbf{18.4} & 17.4 & 18.4 & 18.7 & 18.5 & 19.5 & 19.8 & 18.2 & 19.6 & 20.6 & 18.4 \\
MonoManiac & 7.8 & 4.6 & 6.1 & 6.8 & 8.2 & 9.0 & 9.2 & 9.8 & 10.0 & 10.2 & 10.7 & 11.0 & 9.5 & 10.8 & 11.4 & 9.0 \\
HairGuard$^{\dagger}$ (A) & 10.3 & 6.4 & 9.5 & 8.5 & 11.3 & 14.2 & 11.6 & 13.9 & 16.3 & 11.8 & 15.0 & 20.5 & 10.6 & 14.9 & 21.7 & 13.1 \\
\method (ours) & \textbf{17.7} & 12.7 & 13.1 & 15.5 & 17.7 & 18.3 & \textbf{18.8} & \textbf{20.0} & \textbf{20.1} & \textbf{19.8} & \textbf{21.1} & \textbf{21.7} & \textbf{18.7} & \textbf{21.1} & \textbf{22.5} & \textbf{18.6} \\
\bottomrule
\end{tabular}

%% file: tables/s_edges.tex
\begin{tabular}{@{}lccccccc@{}}
\toprule
 & Missing & \multicolumn{2}{c}{Preserved\,$\uparrow$} & \multicolumn{2}{c}{Restored\,$\uparrow$} & \multicolumn{2}{c}{Flying pixels\,$\downarrow$} \\
\cmidrule(lr){3-4}\cmidrule(lr){5-6}\cmidrule(l){7-8}
Base model & base & Prompt & ours & Prompt & ours & base & ours \\
\midrule
VGGT & 46.8 & 88.5 & 95.7 & 37.8 & 38.4 & 2.54 & 1.31 \\
\pif & 43.9 & 89.8 & 95.7 & 41.7 & 42.4 & 2.65 & 1.32 \\
Depth Anything~3 & 44.5 & 90.0 & 96.2 & 30.3 & 27.8 & 2.49 & 1.21 \\
MoGe-3 & 26.4 & 88.1 & 96.0 & 22.1 & 25.1 & 2.10 & 1.19 \\
Depth Pro~2 H+ & 22.3 & 88.7 & 95.8 & 23.5 & 27.9 & 2.19 & 1.23 \\
\bottomrule
\end{tabular}

%% file: tables/s_outline.tex
\begin{tabular}{@{}l*{5}{ccc}@{}}
\toprule
 & \multicolumn{3}{c}{Correct surface\,$\uparrow$} & \multicolumn{3}{c}{Between\,$\downarrow$} & \multicolumn{3}{c}{Wrong surface\,$\downarrow$} & \multicolumn{3}{c}{Log error\,$\downarrow$} & \multicolumn{3}{c}{AbsRel\,$\downarrow$} \\
\cmidrule(lr){2-4}\cmidrule(lr){5-7}\cmidrule(lr){8-10}\cmidrule(lr){11-13}\cmidrule(l){14-16}
Method & 240p & 360p & 480p & 240p & 360p & 480p & 240p & 360p & 480p & 240p & 360p & 480p & 240p & 360p & 480p \\
\midrule
VGGT & 53.6 & 54.4 & 54.5 & 29.0 & 28.4 & 28.4 & 17.3 & 17.2 & 17.1 & .394 & .390 & .389 & .571 & .569 & .569 \\
\quad + \method & \textbf{59.2} & \textbf{60.3} & \textbf{61.1} & \textbf{27.3} & \textbf{26.8} & \textbf{26.1} & \textbf{13.5} & \textbf{12.9} & \textbf{12.8} & \textbf{.357} & \textbf{.348} & \textbf{.346} & \textbf{.516} & \textbf{.511} & \textbf{.517} \\
\midrule
\pif & 56.1 & 59.6 & 63.1 & 27.3 & 25.1 & 23.3 & 16.5 & 15.3 & 13.6 & .351 & .330 & .308 & .286 & .269 & .252 \\
\quad + \method & \textbf{64.6} & \textbf{67.5} & \textbf{70.2} & \textbf{24.2} & \textbf{22.8} & \textbf{20.8} & \textbf{11.2} & \textbf{9.8} & \textbf{9.0} & \textbf{.293} & \textbf{.269} & \textbf{.256} & \textbf{.261} & \textbf{.239} & \textbf{.229} \\
\midrule
Depth Anything~3 & 51.4 & 51.9 & 52.0 & 30.6 & 30.4 & 30.5 & 18.0 & 17.7 & 17.4 & .426 & .421 & .420 & .590 & .585 & .575 \\
\quad + \method & \textbf{56.2} & \textbf{56.6} & \textbf{57.2} & \textbf{27.5} & \textbf{27.9} & \textbf{27.6} & \textbf{16.3} & \textbf{15.5} & \textbf{15.2} & \textbf{.409} & \textbf{.400} & \textbf{.396} & \textbf{.559} & \textbf{.552} & \textbf{.540} \\
\midrule
MoGe-3 & 58.9 & 61.5 & 63.1 & 29.3 & 27.5 & 25.7 & 11.7 & 11.0 & 11.2 & .356 & .344 & .341 & \textbf{.362} & \textbf{.351} & \textbf{.346} \\
\quad + \method & \textbf{63.1} & \textbf{64.6} & \textbf{65.9} & \textbf{25.7} & \textbf{25.3} & \textbf{24.4} & \textbf{11.2} & \textbf{10.1} & \textbf{9.6} & \textbf{.346} & \textbf{.328} & \textbf{.321} & .368 & .357 & .353 \\
\midrule
\hp H+ & 54.0 & 61.5 & 65.4 & 35.3 & 30.4 & 27.6 & 10.8 & \textbf{8.0} & \textbf{7.0} & .334 & .288 & .269 & \textbf{.333} & \textbf{.281} & \textbf{.267} \\
\quad + \method & \textbf{60.4} & \textbf{65.2} & \textbf{68.6} & \textbf{29.0} & \textbf{26.5} & \textbf{24.1} & \textbf{10.6} & 8.3 & 7.3 & \textbf{.324} & \textbf{.284} & .269 & .378 & .324 & .324 \\
\midrule
Mean & 54.8 & 57.8 & 59.6 & 30.3 & 28.4 & 27.1 & 14.9 & 13.8 & 13.3 & .372 & .355 & .345 & .428 & .411 & .402 \\
\quad + \method & \textbf{60.7} & \textbf{62.8} & \textbf{64.6} & \textbf{26.8} & \textbf{25.8} & \textbf{24.6} & \textbf{12.6} & \textbf{11.3} & \textbf{10.8} & \textbf{.346} & \textbf{.326} & \textbf{.318} & \textbf{.416} & \textbf{.397} & \textbf{.393} \\
\bottomrule
\end{tabular}

%% file: tables/s_shift.tex
\begin{tabular}{@{}llccccccccc@{}}
\toprule
 & & \multicolumn{2}{c}{Base model} & \multicolumn{2}{c}{Base + \method} & Share of & \multicolumn{2}{c}{Base + Prompt} & \multicolumn{2}{c}{Lead of \method} \\
\cmidrule(lr){3-4}\cmidrule(lr){5-6}\cmidrule(lr){8-9}\cmidrule(l){10-11}
Base model & Input & as is & moved & as is & moved & the gain (\%) & as is & moved & as is & moved \\
\midrule
VGGT & 240p & 6.2 & 8.4 & 19.2 & 19.2 & 17\,[13,\,21] & 14.7 & 15.4 & 4.5 & 3.8\,[2.8,\,4.9] \\
 & 360p & 6.5 & 8.7 & 22.0 & 22.0 & 14\,[11,\,17] & 17.5 & 18.2 & 4.6 & 3.7\,[2.7,\,4.8] \\
 & 480p & 6.7 & 8.9 & 23.5 & 23.6 & 13\,[10,\,16] & 19.0 & 19.9 & 4.5 & 3.7\,[2.6,\,4.9] \\
\midrule
\pif & 240p & 6.3 & 7.2 & 19.6 & 19.8 & 7\,[6,\,8] & 15.1 & 15.5 & 4.5 & 4.2\,[3.0,\,5.8] \\
 & 360p & 7.6 & 9.1 & 23.4 & 23.4 & 9\,[7,\,11] & 18.0 & 18.5 & 5.3 & 4.9\,[3.4,\,6.6] \\
 & 480p & 10.3 & 12.1 & 26.6 & 26.7 & 11\,[9,\,13] & 20.1 & 20.6 & 6.5 & 6.1\,[4.5,\,8.3] \\
\midrule
Depth Anything~3 & 240p & 9.5 & 10.9 & 20.1 & 20.1 & 13\,[11,\,16] & 15.6 & 16.1 & 4.5 & 4.0\,[2.9,\,5.4] \\
 & 360p & 9.8 & 11.2 & 23.2 & 23.2 & 11\,[9,\,13] & 18.0 & 18.7 & 5.2 & 4.5\,[3.2,\,6.1] \\
 & 480p & 9.8 & 11.3 & 25.2 & 25.2 & 9\,[7,\,11] & 19.4 & 20.1 & 5.8 & 5.0\,[3.5,\,7.1] \\
\midrule
MoGe-3 & 240p & 14.2 & -- & 20.9 & -- & 0 & 17.3 & -- & 3.6 & -- \\
 & 360p & 17.1 & -- & 24.8 & -- & 0 & 20.1 & -- & 4.6 & -- \\
 & 480p & 18.6 & -- & 27.6 & -- & 0 & 21.6 & -- & 5.9 & -- \\
\bottomrule
\end{tabular}

%% file: tables/s_classic.tex
\begin{tabular}{@{}l*{5}{ccc}@{}}
\toprule
 & \multicolumn{3}{c}{VGGT} & \multicolumn{3}{c}{\pif} & \multicolumn{3}{c}{Depth Anything~3} & \multicolumn{3}{c}{MoGe-3} & \multicolumn{3}{c}{Depth Pro~2 H+} \\
\cmidrule(lr){2-4}\cmidrule(lr){5-7}\cmidrule(lr){8-10}\cmidrule(lr){11-13}\cmidrule(l){14-16}
Method & 240p & 360p & 480p & 240p & 360p & 480p & 240p & 360p & 480p & 240p & 360p & 480p & 240p & 360p & 480p \\
\midrule
\multicolumn{16}{@{}l}{\emph{Boundary F1}\,$\uparrow$} \\
No refinement & 6.2 & 6.5 & 6.7 & 6.3 & 7.6 & 10.3 & 9.5 & 9.8 & 9.8 & 14.2 & 17.1 & 18.6 & 12.4 & 18.9 & 23.0 \\
Guided filter~\cite{he2013guided} & 7.2 & 8.6 & 9.3 & 7.8 & 9.9 & 12.3 & 9.1 & 11.1 & 12.0 & 12.9 & 15.5 & 16.7 & 11.9 & 16.2 & 18.3 \\
Joint bilateral upsampling~\cite{kopf2007joint} & 9.2 & 10.5 & 11.0 & 10.0 & 12.1 & 14.5 & 11.3 & 13.4 & 14.1 & 15.5 & 18.3 & 19.8 & 14.4 & 19.6 & 22.7 \\
\method (ours) & \textbf{19.0} & \textbf{21.9} & \textbf{23.1} & \textbf{19.7} & \textbf{23.3} & \textbf{26.3} & \textbf{20.2} & \textbf{23.2} & \textbf{24.9} & \textbf{21.0} & \textbf{24.8} & \textbf{27.3} & \textbf{21.1} & \textbf{25.7} & \textbf{28.9} \\
\midrule
\multicolumn{16}{@{}l}{\emph{Photo recall}\,$\uparrow$} \\
No refinement & 0.7 & 0.4 & 0.3 & 1.2 & 1.8 & 2.5 & 3.1 & 3.2 & 3.3 & 3.6 & 5.4 & 6.6 & 2.8 & 5.6 & 7.8 \\
Guided filter~\cite{he2013guided} & 0.4 & 0.4 & 0.4 & 1.3 & 2.5 & 3.7 & 2.4 & 3.6 & 4.4 & 3.7 & 5.8 & 7.0 & 4.4 & 7.4 & 9.0 \\
Joint bilateral upsampling~\cite{kopf2007joint} & 1.8 & 1.2 & 1.2 & 4.2 & 5.4 & 6.4 & 5.0 & 5.9 & 6.3 & 6.9 & 8.7 & 9.7 & 7.3 & 9.6 & 11.0 \\
\method (ours) & \textbf{6.1} & \textbf{5.5} & \textbf{4.7} & \textbf{9.6} & \textbf{11.2} & \textbf{12.2} & \textbf{9.0} & \textbf{10.0} & \textbf{10.8} & \textbf{9.9} & \textbf{11.4} & \textbf{12.4} & \textbf{9.8} & \textbf{11.1} & \textbf{11.9} \\
\bottomrule
\end{tabular}

%% file: sections/tol_reading.tex
The boundaries of MonoManiac are sharp, but many of them lie one or two pixels away from the true ones.
F1 counts such a boundary as an error, so the F1 of MonoManiac is below that of the base depth in most cases.
\Cref{tab:s-tol} repeats the measurement at 360p with a tolerance, as in recent work on flying points~\cite{bian2026mda}. With a tolerance of two pixels, MonoManiac improves every base model, and \method remains ahead by \dTolMin{} to \dTolMax{} points.
With the frame at its input size instead of the upsampled one, the F1 of MonoManiac changes by less than 0.1 points.
\input{sections/tol_examples}

%% file: sections/tol_examples.tex
As a check of our setup, we blur the true depth of the six examples that come with its public code. MonoManiac then raises the mean F1 from 1.4 to 9.2.

%% file: tables/s_tol.tex
\begin{tabular}{@{}llccc@{}}
\toprule
 & & \multicolumn{3}{c}{Tolerance} \\
\cmidrule(l){3-5}
Base model & Refinement & 0 px & 1 px & 2 px \\
\midrule
VGGT & No refinement & 6.5 & 16.5 & 21.8 \\
 & MonoManiac & 6.7 & 24.7 & 34.7 \\
 & \method & \textbf{22.0} & \textbf{40.1} & \textbf{46.2} \\
\midrule
\pif & No refinement & 7.6 & 18.2 & 23.8 \\
 & MonoManiac & 7.2 & 26.4 & 37.1 \\
 & \method & \textbf{23.4} & \textbf{42.9} & \textbf{49.3} \\
\midrule
Depth Anything~3 & No refinement & 9.8 & 22.2 & 27.2 \\
 & MonoManiac & 7.6 & 27.6 & 38.3 \\
 & \method & \textbf{23.2} & \textbf{42.1} & \textbf{48.1} \\
\midrule
MoGe-3 & No refinement & 17.1 & 33.5 & 38.3 \\
 & MonoManiac & 8.5 & 30.1 & 41.5 \\
 & \method & \textbf{24.8} & \textbf{45.6} & \textbf{52.1} \\
\midrule
Depth Pro~2 H+ & No refinement & 18.9 & 36.6 & 42.1 \\
 & MonoManiac & 9.0 & 32.0 & 44.5 \\
 & \method & \textbf{25.8} & \textbf{47.6} & \textbf{54.6} \\
\bottomrule
\end{tabular}

%% file: tables/refiners_full.tex
\begin{tabular}{@{}l*{5}{ccc}@{}}
\toprule
 & \multicolumn{3}{c}{VGGT} & \multicolumn{3}{c}{\pif} & \multicolumn{3}{c}{Depth Anything~3} & \multicolumn{3}{c}{MoGe-3} & \multicolumn{3}{c}{Depth Pro~2 H+} \\
\cmidrule(lr){2-4}\cmidrule(lr){5-7}\cmidrule(lr){8-10}\cmidrule(lr){11-13}\cmidrule(l){14-16}
Method & 240p & 360p & 480p & 240p & 360p & 480p & 240p & 360p & 480p & 240p & 360p & 480p & 240p & 360p & 480p \\
\midrule
\multicolumn{16}{@{}l}{\emph{Boundary F1}\,$\uparrow$} \\
No refinement & 6.2 & 6.5 & 6.7 & 6.3 & 7.6 & 10.3 & 9.5 & 9.8 & 9.8 & 14.2 & 17.1 & 18.6 & 12.4 & 18.9 & 23.0 \\
Prior Depth Anything~\cite{wang2025priorda} & 13.1 & 14.5 & 15.1 & 14.3 & 16.3 & 17.5 & 15.0 & 16.5 & 16.9 & \underline{17.4} & 18.7 & 19.1 & 16.0 & 18.2 & 18.8 \\
Prompt Depth Anything~\cite{lin2025promptda} & \underline{14.7} & \underline{17.5} & \underline{19.0} & \underline{15.1} & \underline{18.0} & \underline{20.1} & \underline{15.6} & \underline{18.0} & \underline{19.4} & 17.3 & \underline{20.1} & \underline{21.6} & \underline{17.4} & \underline{21.4} & \underline{23.2} \\
MonoManiac~\cite{olech2026monomaniac} & 6.4 & 6.7 & 6.8 & 6.7 & 7.2 & 7.8 & 7.3 & 7.6 & 7.6 & 8.2 & 8.5 & 8.5 & 8.2 & 9.0 & 9.2 \\
HairGuard$^{\dagger}$~\cite{zhang2026hairguard} (A) & 12.4 & 14.1 & 15.0 & 12.9 & 15.1 & 17.3 & 14.0 & 16.0 & 16.9 & 15.7 & 18.2 & 19.6 & 14.3 & 18.3 & 20.9 \\
HairGuard$^{\dagger}$~\cite{zhang2026hairguard} (B) & 4.6 & 5.6 & 6.1 & 4.6 & 6.3 & 8.7 & 5.7 & 7.2 & 8.2 & 9.4 & 12.0 & 14.2 & 7.8 & 12.6 & 16.6 \\
\cmidrule{1-16}
\method (ours) & \textbf{19.0} & \textbf{21.9} & \textbf{23.1} & \textbf{19.7} & \textbf{23.3} & \textbf{26.3} & \textbf{20.2} & \textbf{23.2} & \textbf{24.9} & \textbf{21.0} & \textbf{24.8} & \textbf{27.3} & \textbf{21.1} & \textbf{25.7} & \textbf{28.9} \\
\quad standard deviation & {\scriptsize $\pm$.27} & {\scriptsize $\pm$.28} & {\scriptsize $\pm$.36} & {\scriptsize $\pm$.13} & {\scriptsize $\pm$.16} & {\scriptsize $\pm$.27} & {\scriptsize $\pm$.14} & {\scriptsize $\pm$.18} & {\scriptsize $\pm$.28} & {\scriptsize $\pm$.20} & {\scriptsize $\pm$.16} & {\scriptsize $\pm$.23} & {\scriptsize $\pm$.12} & {\scriptsize $\pm$.07} & {\scriptsize $\pm$.14} \\
\midrule
\multicolumn{16}{@{}l}{\emph{Photo recall}\,$\uparrow$} \\
No refinement & 0.7 & 0.4 & 0.3 & 1.2 & 1.8 & 2.5 & 3.1 & 3.2 & 3.3 & 3.6 & 5.4 & 6.6 & 2.8 & 5.6 & 7.8 \\
Prior Depth Anything~\cite{wang2025priorda} & 2.1 & 1.9 & 2.0 & 4.2 & 5.1 & 5.7 & 5.3 & 6.1 & 6.3 & 6.1 & 6.9 & 7.0 & 6.2 & 7.0 & 7.2 \\
Prompt Depth Anything~\cite{lin2025promptda} & \underline{3.8} & \underline{4.3} & \underline{4.4} & \underline{5.5} & \underline{6.6} & 6.9 & 5.5 & 6.6 & 6.7 & 5.8 & 7.0 & 7.2 & 6.1 & 7.2 & 7.4 \\
MonoManiac~\cite{olech2026monomaniac} & 2.8 & 2.0 & 1.9 & 5.0 & 5.6 & 5.8 & \underline{6.0} & 6.2 & 6.2 & \underline{6.3} & 6.4 & 6.4 & \underline{7.0} & 7.3 & 7.3 \\
HairGuard$^{\dagger}$~\cite{zhang2026hairguard} (A) & 2.2 & 2.2 & 2.6 & 4.2 & 6.0 & \underline{7.3} & 5.1 & \underline{6.9} & \underline{8.1} & 5.6 & \underline{7.4} & \underline{8.5} & 6.2 & \underline{8.5} & \underline{10.0} \\
HairGuard$^{\dagger}$~\cite{zhang2026hairguard} (B) & 0.5 & 0.5 & 0.7 & 1.0 & 1.5 & 2.3 & 1.7 & 2.9 & 4.2 & 1.7 & 2.8 & 3.7 & 2.1 & 4.0 & 6.1 \\
\cmidrule{1-16}
\method (ours) & \textbf{6.1} & \textbf{5.5} & \textbf{4.7} & \textbf{9.6} & \textbf{11.2} & \textbf{12.2} & \textbf{9.0} & \textbf{10.0} & \textbf{10.8} & \textbf{9.9} & \textbf{11.4} & \textbf{12.4} & \textbf{9.8} & \textbf{11.1} & \textbf{11.9} \\
\quad standard deviation & {\scriptsize $\pm$.25} & {\scriptsize $\pm$.30} & {\scriptsize $\pm$.37} & {\scriptsize $\pm$.15} & {\scriptsize $\pm$.19} & {\scriptsize $\pm$.50} & {\scriptsize $\pm$.15} & {\scriptsize $\pm$.21} & {\scriptsize $\pm$.39} & {\scriptsize $\pm$.25} & {\scriptsize $\pm$.20} & {\scriptsize $\pm$.33} & {\scriptsize $\pm$.12} & {\scriptsize $\pm$.08} & {\scriptsize $\pm$.45} \\
\bottomrule
\end{tabular}

%% file: tables/s_prompt.tex
\begin{tabular}{@{}ll*{15}{c}@{}}
\toprule
 & & \multicolumn{5}{c}{240p} & \multicolumn{5}{c}{360p} & \multicolumn{5}{c}{480p} \\
\cmidrule(lr){3-7}\cmidrule(lr){8-12}\cmidrule(l){13-17}
Base model & Refinement & Sin. & Mon. & Spr. & Unr. & Urb. & Sin. & Mon. & Spr. & Unr. & Urb. & Sin. & Mon. & Spr. & Unr. & Urb. \\
\midrule
VGGT & Prompt Depth Anything & 32.6 & 13.6 & 8.8 & 8.2 & 10.1 & 37.5 & 14.8 & 10.0 & 11.4 & 13.6 & \textbf{40.4} & 14.4 & 10.7 & 13.5 & 16.2 \\
 & \method (ours) & \textbf{38.0} & \textbf{19.5} & \textbf{15.2} & \textbf{12.6} & \textbf{10.5} & \textbf{40.6} & \textbf{20.7} & \textbf{17.4} & \textbf{16.5} & \textbf{15.0} & 39.9 & \textbf{23.4} & \textbf{16.6} & \textbf{19.2} & \textbf{18.4} \\
\midrule
\pif & Prompt Depth Anything & 32.4 & 15.6 & 9.0 & 8.0 & 10.5 & 37.6 & 16.0 & 11.0 & 11.5 & 14.1 & 41.9 & 15.9 & 12.3 & 13.9 & 16.5 \\
 & \method (ours) & \textbf{36.8} & \textbf{23.0} & \textbf{15.5} & \textbf{11.5} & \textbf{11.4} & \textbf{40.5} & \textbf{25.0} & \textbf{18.5} & \textbf{16.0} & \textbf{16.7} & \textbf{42.8} & \textbf{29.3} & \textbf{19.6} & \textbf{19.6} & \textbf{21.6} \\
\midrule
Depth Anything~3 & Prompt Depth Anything & 34.8 & 16.0 & 8.8 & 8.3 & 10.3 & 39.4 & 15.9 & 10.0 & 11.2 & 13.7 & 41.5 & 15.4 & 10.7 & 13.3 & 16.1 \\
 & \method (ours) & \textbf{38.9} & \textbf{22.3} & \textbf{14.9} & \textbf{11.7} & \textbf{12.9} & \textbf{42.1} & \textbf{23.8} & \textbf{17.1} & \textbf{14.9} & \textbf{18.4} & \textbf{42.2} & \textbf{26.7} & \textbf{17.4} & \textbf{17.3} & \textbf{22.5} \\
\midrule
MoGe-3 & Prompt Depth Anything & 36.2 & 18.4 & 11.6 & 9.1 & 10.9 & 41.4 & 18.7 & 13.1 & 12.8 & 14.7 & 43.9 & 18.2 & 13.8 & 15.1 & 17.3 \\
 & \method (ours) & \textbf{40.2} & \textbf{21.6} & \textbf{16.9} & \textbf{12.9} & \textbf{12.9} & \textbf{44.5} & \textbf{24.2} & \textbf{19.7} & \textbf{16.8} & \textbf{18.6} & \textbf{45.4} & \textbf{27.7} & \textbf{20.6} & \textbf{20.5} & \textbf{23.5} \\
\midrule
\hp H+ & Prompt Depth Anything & 37.0 & 18.8 & 11.2 & 8.8 & 11.4 & 44.3 & 20.6 & 13.7 & 12.6 & 15.6 & 47.5 & 19.8 & 15.0 & 15.4 & 18.6 \\
 & \method (ours) & \textbf{40.7} & \textbf{21.7} & \textbf{16.8} & \textbf{12.5} & \textbf{14.3} & \textbf{46.3} & \textbf{24.3} & \textbf{20.3} & \textbf{17.0} & \textbf{21.0} & \textbf{48.2} & \textbf{26.8} & \textbf{22.5} & \textbf{21.0} & \textbf{26.7} \\
\bottomrule
\end{tabular}

%% file: tables/s_ci.tex
\begin{tabular}{@{}ll*{6}{c}@{}}
\toprule
 & & \multicolumn{3}{c}{Boundary F1} & \multicolumn{3}{c}{Photo recall} \\
\cmidrule(lr){3-5}\cmidrule(l){6-8}
Base model & Compared with & 240p & 360p & 480p & 240p & 360p & 480p \\
\midrule
VGGT & Prior Depth Anything & 6.1\,[5.1,\,7.2] & 7.6\,[6.7,\,8.4] & 8.4\,[7.4,\,9.4] & 4.3\,[3.7,\,4.9] & 3.9\,[3.4,\,4.3] & 3.1\,[2.6,\,3.6] \\
 & Prompt Depth Anything & 4.5\,[3.4,\,5.6] & 4.6\,[3.5,\,5.7] & 4.5\,[3.2,\,5.7] & 2.6\,[2.0,\,3.2] & 1.5\,[0.9,\,2.1] & 0.7\,[0.0,\,1.2] \\
 & MonoManiac & 12.7\,[11.6,\,14.0] & 15.3\,[14.1,\,16.5] & 16.7\,[15.4,\,18.0] & 3.5\,[3.0,\,4.2] & 3.8\,[3.4,\,4.4] & 3.2\,[2.8,\,3.7] \\
 & HairGuard$^{\dagger}$ (A) & 6.8\,[6.0,\,7.5] & 7.9\,[7.1,\,8.7] & 8.5\,[7.6,\,9.3] & 4.2\,[3.6,\,4.8] & 3.6\,[3.2,\,4.1] & 2.5\,[2.1,\,2.9] \\
 & HairGuard$^{\dagger}$ (B) & 14.6\,[13.1,\,16.0] & 16.5\,[15.0,\,18.0] & 17.4\,[15.8,\,18.9] & 5.9\,[5.2,\,6.6] & 5.3\,[4.8,\,5.9] & 4.4\,[3.7,\,5.0] \\
\midrule
\pif & Prior Depth Anything & 5.3\,[4.4,\,6.2] & 7.1\,[6.2,\,8.0] & 9.1\,[8.0,\,10.2] & 5.6\,[4.7,\,6.5] & 6.2\,[5.2,\,7.1] & 7.0\,[6.0,\,7.9] \\
 & Prompt Depth Anything & 4.5\,[3.2,\,6.0] & 5.3\,[3.9,\,7.0] & 6.5\,[4.8,\,8.7] & 4.3\,[3.7,\,4.9] & 4.7\,[4.0,\,5.5] & 5.8\,[5.1,\,6.5] \\
 & MonoManiac & 12.9\,[11.6,\,14.4] & 16.1\,[14.7,\,17.5] & 18.8\,[17.2,\,20.3] & 4.8\,[4.0,\,5.7] & 5.7\,[4.8,\,6.7] & 6.8\,[5.8,\,7.8] \\
 & HairGuard$^{\dagger}$ (A) & 6.8\,[6.0,\,7.5] & 8.3\,[7.4,\,9.1] & 9.3\,[8.3,\,10.2] & 5.6\,[4.7,\,6.5] & 5.3\,[4.4,\,6.3] & 5.4\,[4.4,\,6.3] \\
 & HairGuard$^{\dagger}$ (B) & 15.1\,[13.3,\,16.9] & 17.1\,[15.5,\,18.7] & 17.8\,[16.2,\,19.5] & 8.8\,[7.9,\,9.8] & 9.8\,[8.7,\,10.9] & 10.4\,[9.3,\,11.6] \\
\midrule
Depth Anything~3 & Prior Depth Anything & 5.1\,[4.4,\,6.0] & 6.7\,[6.1,\,7.5] & 8.3\,[7.3,\,9.3] & 3.9\,[3.4,\,4.5] & 4.0\,[3.6,\,4.5] & 4.9\,[4.3,\,5.5] \\
 & Prompt Depth Anything & 4.5\,[3.4,\,5.9] & 5.2\,[3.9,\,6.8] & 5.8\,[4.2,\,8.1] & 3.6\,[3.1,\,4.2] & 3.6\,[3.0,\,4.1] & 4.6\,[3.8,\,5.2] \\
 & MonoManiac & 12.8\,[11.5,\,14.1] & 15.7\,[14.3,\,17.1] & 17.6\,[16.0,\,19.3] & 3.2\,[2.5,\,4.0] & 4.0\,[3.1,\,4.8] & 5.0\,[4.1,\,6.0] \\
 & HairGuard$^{\dagger}$ (A) & 6.2\,[5.5,\,6.8] & 7.2\,[6.4,\,7.9] & 8.3\,[7.5,\,9.2] & 4.1\,[3.3,\,4.9] & 3.2\,[2.6,\,3.9] & 3.1\,[2.5,\,3.7] \\
 & HairGuard$^{\dagger}$ (B) & 14.5\,[12.8,\,16.2] & 16.1\,[14.5,\,17.6] & 17.1\,[15.3,\,19.0] & 7.5\,[6.6,\,8.4] & 7.2\,[6.2,\,8.3] & 7.0\,[5.8,\,8.1] \\
\midrule
MoGe-3 & Prior Depth Anything & 3.5\,[2.7,\,4.3] & 6.1\,[5.1,\,7.1] & 8.5\,[7.3,\,9.6] & 3.9\,[3.3,\,4.6] & 4.7\,[4.0,\,5.4] & 5.7\,[5.0,\,6.5] \\
 & Prompt Depth Anything & 3.6\,[2.6,\,4.9] & 4.6\,[3.4,\,6.2] & 5.9\,[4.5,\,7.7] & 4.2\,[3.6,\,4.9] & 4.6\,[3.8,\,5.4] & 5.5\,[4.6,\,6.4] \\
 & MonoManiac & 12.7\,[11.6,\,13.8] & 16.3\,[15.1,\,17.5] & 19.0\,[17.6,\,20.4] & 3.7\,[2.9,\,4.5] & 5.2\,[4.4,\,6.1] & 6.4\,[5.4,\,7.3] \\
 & HairGuard$^{\dagger}$ (A) & 5.2\,[4.0,\,6.1] & 6.6\,[5.4,\,7.6] & 8.0\,[6.9,\,9.0] & 4.4\,[3.6,\,5.3] & 4.2\,[3.4,\,5.1] & 4.2\,[3.4,\,5.0] \\
 & HairGuard$^{\dagger}$ (B) & 11.5\,[10.0,\,13.0] & 12.8\,[11.3,\,14.3] & 13.4\,[12.0,\,15.1] & 8.3\,[7.3,\,9.3] & 8.8\,[7.8,\,9.9] & 9.0\,[7.8,\,10.1] \\
\midrule
Depth Pro~2 H+ & Prior Depth Anything & 5.2\,[4.2,\,6.1] & 7.6\,[6.3,\,8.8] & 10.3\,[8.8,\,11.7] & 3.6\,[3.1,\,4.2] & 4.2\,[3.7,\,4.8] & 5.2\,[4.5,\,5.9] \\
 & Prompt Depth Anything & 3.8\,[2.7,\,4.9] & 4.5\,[3.3,\,5.8] & 5.8\,[4.6,\,7.1] & 3.7\,[3.3,\,4.3] & 4.0\,[3.4,\,4.6] & 5.0\,[4.3,\,5.7] \\
 & MonoManiac & 13.0\,[11.8,\,14.1] & 16.8\,[15.7,\,18.0] & 19.9\,[18.6,\,21.0] & 2.8\,[2.1,\,3.5] & 3.9\,[3.1,\,4.8] & 5.1\,[4.2,\,5.9] \\
 & HairGuard$^{\dagger}$ (A) & 6.8\,[5.6,\,7.8] & 7.5\,[6.3,\,8.5] & 8.1\,[7.1,\,9.1] & 3.6\,[3.0,\,4.4] & 2.7\,[1.9,\,3.4] & 2.3\,[1.5,\,3.1] \\
 & HairGuard$^{\dagger}$ (B) & 13.4\,[12.0,\,14.8] & 13.2\,[11.8,\,14.6] & 12.4\,[11.0,\,14.0] & 7.7\,[6.9,\,8.6] & 7.2\,[6.3,\,8.2] & 6.3\,[5.3,\,7.5] \\
\bottomrule
\end{tabular}

%% file: tables/s_photos.tex
\begin{tabular}{@{}l*{5}{ccc}@{}}
\toprule
 & \multicolumn{3}{c}{VGGT} & \multicolumn{3}{c}{\pif} & \multicolumn{3}{c}{Depth Anything~3} & \multicolumn{3}{c}{MoGe-3} & \multicolumn{3}{c}{Depth Pro~2 H+} \\
\cmidrule(lr){2-4}\cmidrule(lr){5-7}\cmidrule(lr){8-10}\cmidrule(lr){11-13}\cmidrule(l){14-16}
Method & 240p & 360p & 480p & 240p & 360p & 480p & 240p & 360p & 480p & 240p & 360p & 480p & 240p & 360p & 480p \\
\midrule
\multicolumn{16}{@{}l}{\emph{AM-2k}\,$\uparrow$} \\
No refinement & 0.5 & 0.2 & 0.2 & 0.8 & 1.4 & 2.0 & 2.5 & 2.5 & 2.5 & 3.7 & 5.5 & \underline{7.2} & 3.7 & 6.4 & 8.0 \\
Prior Depth Anything & 1.6 & 1.1 & 1.1 & 4.3 & 5.4 & \underline{5.8} & 4.6 & 5.0 & 5.0 & 6.1 & \underline{6.7} & 6.8 & 6.6 & 6.9 & 7.0 \\
Prompt Depth Anything & \underline{2.7} & \textbf{3.1} & \textbf{3.0} & \underline{5.1} & \underline{5.7} & 5.5 & 4.7 & 5.2 & 4.8 & 4.9 & 5.7 & 5.4 & 5.1 & 5.6 & 5.1 \\
MonoManiac & 2.3 & \underline{1.2} & 1.1 & 4.8 & 5.4 & 5.6 & \underline{5.8} & \underline{5.8} & 5.7 & \underline{6.4} & 6.1 & 6.0 & \textbf{7.6} & 7.4 & 7.3 \\
HairGuard$^{\dagger}$ (A) & 1.5 & 1.1 & 1.3 & 3.5 & 4.7 & 5.3 & 4.4 & 5.4 & 5.9 & 5.0 & 6.2 & 6.8 & 6.3 & \underline{7.9} & \textbf{8.8} \\
HairGuard$^{\dagger}$ (B) & 0.6 & 0.8 & 1.3 & 0.9 & 1.9 & 3.1 & 1.7 & 4.3 & \underline{7.3} & 1.5 & 3.2 & 5.1 & 2.0 & 5.0 & \underline{8.5} \\
\cmidrule{1-16}
\method (ours) & \textbf{4.4} & \textbf{3.1} & \underline{2.9} & \textbf{8.3} & \textbf{9.6} & \textbf{11.2} & \textbf{6.9} & \textbf{7.1} & \textbf{7.5} & \textbf{8.1} & \textbf{9.7} & \textbf{10.6} & \underline{7.4} & \textbf{8.2} & \underline{8.5} \\
\midrule
\multicolumn{16}{@{}l}{\emph{P3M-500}\,$\uparrow$} \\
No refinement & 1.2 & 0.7 & 0.6 & 2.5 & 3.5 & 4.8 & 5.7 & 5.9 & 6.1 & 6.2 & 8.8 & 10.0 & 3.9 & 8.3 & 11.8 \\
Prior Depth Anything & 3.6 & 3.7 & 3.8 & 7.2 & 8.4 & 9.3 & 8.8 & 10.5 & 11.0 & \underline{10.1} & 11.4 & 11.6 & 9.5 & 10.9 & 11.5 \\
Prompt Depth Anything & \underline{5.8} & \underline{6.0} & \underline{6.0} & 8.3 & 9.6 & 10.1 & 8.4 & 9.8 & 10.0 & 9.0 & 10.5 & 11.0 & 9.0 & 10.7 & 11.1 \\
MonoManiac & 4.8 & 3.4 & 3.2 & \underline{8.5} & 9.2 & 9.5 & \underline{9.3} & 9.7 & 9.8 & 9.7 & 9.9 & 9.9 & \underline{10.4} & 10.8 & 10.8 \\
HairGuard$^{\dagger}$ (A) & 4.0 & 3.8 & 4.4 & 7.9 & \underline{10.8} & \underline{13.0} & 8.5 & \underline{11.7} & \underline{13.8} & 9.4 & \underline{12.2} & \underline{14.1} & 9.4 & \underline{12.9} & \underline{15.2} \\
HairGuard$^{\dagger}$ (B) & 0.7 & 0.6 & 0.7 & 1.8 & 2.4 & 3.2 & 2.8 & 3.6 & 4.3 & 3.0 & 3.8 & 4.3 & 3.3 & 4.8 & 6.2 \\
\cmidrule{1-16}
\method (ours) & \textbf{11.2} & \textbf{10.1} & \textbf{8.3} & \textbf{16.8} & \textbf{18.6} & \textbf{20.3} & \textbf{15.4} & \textbf{16.8} & \textbf{18.8} & \textbf{16.7} & \textbf{18.5} & \textbf{20.4} & \textbf{16.4} & \textbf{18.1} & \textbf{20.2} \\
\midrule
\multicolumn{16}{@{}l}{\emph{DIS5K}\,$\uparrow$} \\
No refinement & 0.3 & 0.3 & 0.2 & 0.2 & 0.4 & 0.7 & 1.1 & 1.2 & 1.2 & 1.0 & 1.8 & 2.5 & 0.8 & 2.1 & 3.5 \\
Prior Depth Anything & 0.9 & 1.0 & 1.0 & 1.1 & 1.6 & 1.9 & 2.3 & 2.8 & 2.9 & 2.0 & 2.4 & 2.6 & 2.4 & 3.0 & 3.1 \\
Prompt Depth Anything & \underline{2.8} & \underline{3.8} & \textbf{4.2} & \underline{3.2} & \underline{4.3} & \underline{5.0} & \underline{3.6} & \underline{4.7} & \underline{5.2} & \underline{3.5} & \underline{4.7} & \underline{5.3} & \underline{4.0} & \underline{5.4} & 6.0 \\
MonoManiac & 1.5 & 1.4 & 1.4 & 1.6 & 2.1 & 2.4 & 2.8 & 3.1 & 3.1 & 2.8 & 3.1 & 3.1 & 3.2 & 3.7 & 3.8 \\
HairGuard$^{\dagger}$ (A) & 1.2 & 1.7 & 2.0 & 1.3 & 2.4 & 3.5 & 2.3 & 3.7 & 4.6 & 2.3 & 3.8 & 4.7 & 2.7 & 4.7 & \underline{6.1} \\
HairGuard$^{\dagger}$ (B) & 0.2 & 0.2 & 0.2 & 0.2 & 0.3 & 0.6 & 0.6 & 0.9 & 1.1 & 0.7 & 1.3 & 1.9 & 1.0 & 2.2 & 3.5 \\
\cmidrule{1-16}
\method (ours) & \textbf{3.6} & \textbf{4.3} & \underline{4.0} & \textbf{4.3} & \textbf{5.7} & \textbf{6.5} & \textbf{5.2} & \textbf{6.5} & \textbf{7.3} & \textbf{5.2} & \textbf{6.6} & \textbf{7.3} & \textbf{5.7} & \textbf{7.3} & \textbf{8.4} \\
\bottomrule
\end{tabular}

%% file: tables/s_seeds.tex
\begin{tabular}{@{}l*{5}{ccc}@{}}
\toprule
 & \multicolumn{3}{c}{VGGT} & \multicolumn{3}{c}{\pif} & \multicolumn{3}{c}{Depth Anything~3} & \multicolumn{3}{c}{MoGe-3} & \multicolumn{3}{c}{Depth Pro~2 H+} \\
\cmidrule(lr){2-4}\cmidrule(lr){5-7}\cmidrule(lr){8-10}\cmidrule(lr){11-13}\cmidrule(l){14-16}
Training run & 240p & 360p & 480p & 240p & 360p & 480p & 240p & 360p & 480p & 240p & 360p & 480p & 240p & 360p & 480p \\
\midrule
\multicolumn{16}{@{}l}{\emph{Boundary F1}\,$\uparrow$} \\
No refinement & 6.2 & 6.5 & 6.7 & 6.3 & 7.6 & 10.3 & 9.5 & 9.8 & 9.8 & 14.2 & 17.1 & 18.6 & 12.4 & 18.9 & 23.0 \\
Run 1 (used elsewhere) & 19.2 & 22.0 & 23.5 & 19.6 & 23.4 & 26.6 & 20.1 & 23.2 & 25.2 & 20.9 & 24.8 & 27.6 & 21.2 & 25.8 & 29.1 \\
Run 2 & 19.2 & 22.1 & 23.1 & 19.9 & 23.5 & 26.3 & 20.4 & 23.4 & 24.9 & 21.3 & 25.0 & 27.4 & 21.2 & 25.7 & 28.9 \\
Run 3 & 18.7 & 21.6 & 22.8 & 19.6 & 23.2 & 26.0 & 20.1 & 23.0 & 24.7 & 20.9 & 24.6 & 27.1 & 21.0 & 25.7 & 28.8 \\
\cmidrule{1-16}
Mean & 19.0 & 21.9 & 23.1 & 19.7 & 23.3 & 26.3 & 20.2 & 23.2 & 24.9 & 21.0 & 24.8 & 27.3 & 21.1 & 25.7 & 28.9 \\
Standard deviation & 0.27 & 0.28 & 0.36 & 0.13 & 0.16 & 0.27 & 0.14 & 0.18 & 0.28 & 0.20 & 0.16 & 0.23 & 0.12 & 0.07 & 0.14 \\
\midrule
\multicolumn{16}{@{}l}{\emph{Photo recall}\,$\uparrow$} \\
No refinement & 0.7 & 0.4 & 0.3 & 1.2 & 1.8 & 2.5 & 3.1 & 3.2 & 3.3 & 3.6 & 5.4 & 6.6 & 2.8 & 5.6 & 7.8 \\
Run 1 (used elsewhere) & 6.4 & 5.8 & 5.1 & 9.8 & 11.3 & 12.7 & 9.2 & 10.1 & 11.2 & 10.0 & 11.6 & 12.7 & 9.8 & 11.2 & 12.4 \\
Run 2 & 6.1 & 5.5 & 4.3 & 9.6 & 11.0 & 11.7 & 8.9 & 9.8 & 10.4 & 10.0 & 11.4 & 12.1 & 9.8 & 11.0 & 11.5 \\
Run 3 & 5.9 & 5.2 & 4.7 & 9.5 & 11.3 & 12.2 & 9.0 & 10.2 & 10.7 & 9.6 & 11.2 & 12.4 & 9.6 & 11.1 & 11.9 \\
\cmidrule{1-16}
Mean & 6.1 & 5.5 & 4.7 & 9.6 & 11.2 & 12.2 & 9.0 & 10.0 & 10.8 & 9.9 & 11.4 & 12.4 & 9.8 & 11.1 & 11.9 \\
Standard deviation & 0.25 & 0.30 & 0.37 & 0.15 & 0.19 & 0.50 & 0.15 & 0.21 & 0.39 & 0.25 & 0.20 & 0.33 & 0.12 & 0.08 & 0.45 \\
\bottomrule
\end{tabular}

%% file: tables/s_sys_seeds.tex
\begin{tabular}{@{}l*{3}{ccc}@{}}
\toprule
 & \multicolumn{3}{c}{240p} & \multicolumn{3}{c}{360p} & \multicolumn{3}{c}{480p} \\
\cmidrule(lr){2-4}\cmidrule(lr){5-7}\cmidrule(l){8-10}
Method & F1\,$\uparrow$ & Photo\,$\uparrow$ & AbsRel\,$\downarrow$ & F1\,$\uparrow$ & Photo\,$\uparrow$ & AbsRel\,$\downarrow$ & F1\,$\uparrow$ & Photo\,$\uparrow$ & AbsRel\,$\downarrow$ \\
\midrule
\hp H+ & 12.4 & 2.9 & .102 & 18.9 & 5.8 & .095 & 22.9 & 8.0 & .089 \\
\midrule
Depth Anything~3 + \method & 20.6 {\scriptsize $\pm$.16} & 9.0 {\scriptsize $\pm$.20} & .149 {\scriptsize $\pm$.0009} & 23.5 {\scriptsize $\pm$.17} & 10.0 {\scriptsize $\pm$.24} & .149 {\scriptsize $\pm$.0012} & 25.2 {\scriptsize $\pm$.28} & 10.8 {\scriptsize $\pm$.37} & .150 {\scriptsize $\pm$.0013} \\
\pif + \method & 20.1 {\scriptsize $\pm$.14} & 9.4 {\scriptsize $\pm$.10} & .084 {\scriptsize $\pm$.0004} & 23.7 {\scriptsize $\pm$.20} & 10.9 {\scriptsize $\pm$.20} & .086 {\scriptsize $\pm$.0003} & 26.6 {\scriptsize $\pm$.31} & 12.0 {\scriptsize $\pm$.43} & .079 {\scriptsize $\pm$.0002} \\
Tuned \pif + \method & 20.2 {\scriptsize $\pm$.13} & 9.5 {\scriptsize $\pm$.10} & .080 {\scriptsize $\pm$.0006} & 23.7 {\scriptsize $\pm$.20} & 10.9 {\scriptsize $\pm$.21} & .080 {\scriptsize $\pm$.0003} & 26.6 {\scriptsize $\pm$.31} & 12.1 {\scriptsize $\pm$.43} & .075 {\scriptsize $\pm$.0004} \\
\bottomrule
\end{tabular}

%% file: sections/floats/parts.tex
\begin{table}[t]
  \centering\footnotesize
  \setlength{\tabcolsep}{4.8pt}
  \input{tables/parts}
  \caption{\textbf{Components disabled after training,} with \pif as the base model. Best values are bold.}
  \label{tab:parts}
\end{table}

%% file: tables/parts.tex
\begin{tabular}{@{}l*{2}{ccc}@{}}
\toprule
 & \multicolumn{3}{c}{Boundary F1\,$\uparrow$} & \multicolumn{3}{c}{Photo recall\,$\uparrow$} \\
\cmidrule(lr){2-4}\cmidrule(l){5-7}
Variant & 240p & 360p & 480p & 240p & 360p & 480p \\
\midrule
\pif (base) & 6.3 & 7.6 & 10.3 & 1.2 & 1.8 & 2.5 \\
\midrule
w/o learned upsampling & 12.8 & 17.2 & 21.5 & 3.7 & 6.4 & 8.7 \\
\quad w/o convex upsampling & 16.4 & 20.9 & 24.5 & 6.2 & 8.7 & 10.5 \\
\quad w/o displacement & 18.5 & 22.2 & 25.8 & 9.5 & \textbf{11.5} & \textbf{13.0} \\
w/o image encoder & 17.3 & 19.7 & 19.6 & 7.6 & 9.3 & 8.8 \\
\midrule
\method (full) & \textbf{19.6} & \textbf{23.4} & \textbf{26.6} & \textbf{9.8} & 11.3 & 12.7 \\
\bottomrule
\end{tabular}

%% file: tables/s_standard_a.tex
\begin{tabular}{@{}l*{2}{ccccccc}@{}}
\toprule
 & \multicolumn{7}{c}{Sintel} & \multicolumn{7}{c}{Bonn} \\
\cmidrule(lr){2-8}\cmidrule(l){9-15}
Method & AbsRel & SqRel & RMSE & RMSE$_\mathrm{log}$ & $\delta_1$ & $\delta_2$ & $\delta_3$ & AbsRel & SqRel & RMSE & RMSE$_\mathrm{log}$ & $\delta_1$ & $\delta_2$ & $\delta_3$ \\
\midrule
\multicolumn{15}{@{}l}{\emph{240p}} \\
VGGT & \textbf{.295} & 1.953 & 5.314 & .409 & 64.6 & 80.1 & 86.9 & \textbf{.064} & .047 & .321 & .145 & 96.3 & 97.5 & 98.3 \\
\quad + \method & .298 & \textbf{1.909} & \textbf{5.185} & \textbf{.397} & \textbf{64.7} & \textbf{80.3} & \textbf{87.1} & .065 & \textbf{.045} & \textbf{.292} & \textbf{.132} & 96.3 & \textbf{97.9} & \textbf{98.7} \\
\pif & .185 & .648 & 2.978 & .362 & 75.2 & 85.9 & 91.2 & \textbf{.055} & \textbf{.036} & \textbf{.236} & \textbf{.110} & \textbf{97.3} & \textbf{98.5} & \textbf{99.1} \\
\quad + \method & .185 & \textbf{.628} & \textbf{2.840} & \textbf{.353} & 75.2 & \textbf{86.6} & \textbf{91.4} & .057 & .039 & .244 & .112 & 97.2 & 98.4 & 99.0 \\
Tuned \pif & .184 & .673 & 2.946 & .341 & 75.9 & 85.1 & 91.7 & \textbf{.048} & \textbf{.033} & \textbf{.225} & \textbf{.102} & \textbf{97.5} & \textbf{98.5} & 99.1 \\
\quad + \method & \textbf{.180} & \textbf{.643} & \textbf{2.810} & \textbf{.333} & \textbf{76.4} & \textbf{85.9} & \textbf{91.8} & .051 & .036 & .237 & .107 & 97.4 & 98.4 & 99.1 \\
Depth Anything~3 & .413 & \textbf{2.330} & 5.361 & .445 & 52.7 & 73.6 & 84.2 & \textbf{.063} & \textbf{.045} & \textbf{.259} & \textbf{.118} & \textbf{97.1} & \textbf{98.3} & 98.9 \\
\quad + \method & \textbf{.406} & 2.351 & \textbf{5.348} & \textbf{.444} & \textbf{53.0} & \textbf{74.4} & \textbf{84.6} & .066 & .049 & .274 & .123 & 96.8 & 98.2 & 98.9 \\
MoGe-3 & .358 & 1.802 & 4.239 & .505 & \textbf{54.6} & 73.9 & 82.2 & \textbf{.080} & \textbf{.042} & \textbf{.280} & \textbf{.129} & \textbf{95.7} & \textbf{98.5} & \textbf{99.1} \\
\quad + \method & \textbf{.354} & \textbf{1.746} & \textbf{4.180} & \textbf{.500} & 54.5 & \textbf{74.1} & \textbf{82.4} & .084 & .048 & .299 & .136 & 95.2 & 98.3 & 99.0 \\
Depth Pro~2 H+ & \textbf{.267} & \textbf{1.065} & \textbf{3.133} & \textbf{.436} & \textbf{61.4} & 77.5 & 84.9 & \textbf{.050} & \textbf{.036} & \textbf{.233} & \textbf{.106} & \textbf{97.4} & \textbf{98.4} & \textbf{99.0} \\
\quad + \method & .269 & 1.104 & 3.134 & .582 & 60.7 & 77.5 & \textbf{85.4} & .053 & .041 & .251 & .113 & 97.1 & 98.3 & 98.9 \\
\midrule
\multicolumn{15}{@{}l}{\emph{360p}} \\
VGGT & .300 & 1.936 & 5.243 & .403 & 64.7 & 80.0 & 87.2 & .063 & .043 & .328 & .150 & 95.6 & 97.3 & 98.2 \\
\quad + \method & \textbf{.296} & \textbf{1.874} & \textbf{5.140} & \textbf{.392} & \textbf{65.0} & \textbf{80.2} & \textbf{87.5} & \textbf{.061} & \textbf{.036} & \textbf{.276} & \textbf{.124} & \textbf{95.9} & \textbf{98.0} & \textbf{99.0} \\
\pif & .186 & .632 & 2.934 & .357 & 75.3 & 85.4 & 91.3 & \textbf{.067} & \textbf{.038} & \textbf{.249} & \textbf{.118} & \textbf{96.8} & \textbf{98.5} & 99.1 \\
\quad + \method & \textbf{.183} & \textbf{.604} & \textbf{2.792} & \textbf{.345} & \textbf{75.5} & \textbf{85.8} & \textbf{91.6} & .069 & .040 & .256 & .121 & 96.6 & 98.4 & 99.1 \\
Tuned \pif & .185 & .658 & 2.875 & .335 & 75.3 & 85.4 & 92.0 & \textbf{.049} & \textbf{.031} & \textbf{.217} & \textbf{.099} & \textbf{97.7} & \textbf{98.6} & \textbf{99.2} \\
\quad + \method & \textbf{.179} & \textbf{.615} & \textbf{2.731} & \textbf{.324} & \textbf{76.4} & \textbf{85.7} & \textbf{92.1} & .052 & .034 & .232 & .105 & 97.5 & 98.5 & 99.1 \\
Depth Anything~3 & \textbf{.401} & \textbf{2.321} & 5.405 & .442 & \textbf{53.7} & \textbf{74.6} & \textbf{84.8} & \textbf{.063} & \textbf{.046} & \textbf{.262} & \textbf{.119} & \textbf{97.1} & \textbf{98.3} & 98.9 \\
\quad + \method & .418 & 2.373 & \textbf{5.358} & .442 & 53.1 & 73.1 & 84.2 & .065 & .048 & .270 & .122 & 96.9 & 98.2 & 98.9 \\
MoGe-3 & .343 & 1.629 & 4.184 & .496 & 55.1 & 73.9 & 82.5 & \textbf{.074} & \textbf{.040} & \textbf{.271} & \textbf{.124} & \textbf{96.3} & \textbf{98.5} & 99.1 \\
\quad + \method & \textbf{.341} & \textbf{1.601} & \textbf{4.130} & \textbf{.489} & 55.1 & \textbf{74.1} & \textbf{82.7} & .077 & .044 & .282 & .128 & 96.0 & 98.4 & 99.1 \\
Depth Pro~2 H+ & \textbf{.242} & \textbf{1.082} & 3.024 & .562 & 67.5 & 79.9 & 86.6 & \textbf{.048} & \textbf{.035} & \textbf{.230} & \textbf{.103} & \textbf{97.5} & \textbf{98.5} & \textbf{99.1} \\
\quad + \method & .243 & 1.106 & 3.024 & \textbf{.561} & \textbf{67.6} & 79.9 & \textbf{86.9} & .050 & .037 & .241 & .107 & 97.3 & 98.4 & 99.0 \\
\midrule
\multicolumn{15}{@{}l}{\emph{480p}} \\
VGGT & .296 & 1.868 & 5.115 & .400 & 64.5 & 80.1 & 87.1 & \textbf{.055} & \textbf{.036} & .253 & .116 & \textbf{97.1} & 98.4 & 99.0 \\
\quad + \method & .296 & \textbf{1.828} & \textbf{5.006} & \textbf{.390} & 64.5 & \textbf{80.5} & 87.1 & .056 & .037 & \textbf{.247} & \textbf{.114} & 97.0 & 98.4 & 99.0 \\
\pif & .188 & .618 & 2.836 & .351 & 75.1 & 84.9 & 91.0 & \textbf{.042} & \textbf{.022} & \textbf{.195} & \textbf{.087} & \textbf{98.1} & \textbf{98.9} & \textbf{99.4} \\
\quad + \method & \textbf{.184} & \textbf{.594} & \textbf{2.728} & \textbf{.344} & \textbf{75.6} & \textbf{85.2} & \textbf{91.2} & .044 & .025 & .205 & .092 & 97.9 & 98.8 & 99.3 \\
Tuned \pif & .179 & .614 & 2.762 & .335 & 76.1 & 85.8 & 91.2 & \textbf{.041} & \textbf{.023} & \textbf{.194} & \textbf{.086} & \textbf{98.1} & \textbf{98.9} & \textbf{99.4} \\
\quad + \method & \textbf{.177} & \textbf{.588} & \textbf{2.642} & \textbf{.327} & \textbf{76.4} & \textbf{86.7} & \textbf{91.3} & .043 & .026 & .206 & .092 & 97.9 & 98.8 & 99.3 \\
Depth Anything~3 & \textbf{.409} & \textbf{2.374} & 5.396 & .443 & 53.2 & 74.3 & 84.5 & .064 & .046 & \textbf{.261} & \textbf{.119} & \textbf{97.2} & 98.3 & 98.9 \\
\quad + \method & .411 & 2.388 & \textbf{5.376} & \textbf{.442} & 53.2 & 74.3 & 84.5 & .064 & .046 & .265 & .120 & 97.0 & 98.3 & 98.9 \\
MoGe-3 & \textbf{.338} & 1.631 & 4.226 & .487 & \textbf{55.3} & \textbf{74.1} & \textbf{82.7} & \textbf{.073} & \textbf{.040} & \textbf{.270} & \textbf{.124} & \textbf{96.3} & \textbf{98.5} & 99.1 \\
\quad + \method & .342 & \textbf{1.628} & \textbf{4.155} & \textbf{.482} & 55.1 & 73.9 & 82.6 & .074 & .041 & .272 & .125 & 96.1 & 98.4 & 99.1 \\
Depth Pro~2 H+ & \textbf{.219} & \textbf{.817} & \textbf{2.790} & \textbf{.327} & \textbf{68.6} & \textbf{80.6} & \textbf{87.5} & .051 & .038 & .241 & .107 & \textbf{97.4} & 98.4 & 99.0 \\
\quad + \method & .243 & 1.043 & 2.936 & .565 & 66.8 & 78.4 & 85.6 & .051 & \textbf{.037} & \textbf{.240} & .107 & 97.3 & 98.4 & 99.0 \\
\bottomrule
\end{tabular}

%% file: tables/s_standard_b.tex
\begin{tabular}{@{}l*{2}{ccccccc}@{}}
\toprule
 & \multicolumn{7}{c}{KITTI} & \multicolumn{7}{c}{NYUv2} \\
\cmidrule(lr){2-8}\cmidrule(l){9-15}
Method & AbsRel & SqRel & RMSE & RMSE$_\mathrm{log}$ & $\delta_1$ & $\delta_2$ & $\delta_3$ & AbsRel & SqRel & RMSE & RMSE$_\mathrm{log}$ & $\delta_1$ & $\delta_2$ & $\delta_3$ \\
\midrule
\multicolumn{15}{@{}l}{\emph{240p}} \\
VGGT & .065 & .324 & 3.290 & .109 & 96.5 & 98.6 & 99.4 & .072 & .070 & .333 & .113 & 92.6 & 97.1 & 98.6 \\
\quad + \method & \textbf{.064} & \textbf{.310} & \textbf{3.189} & \textbf{.105} & \textbf{96.7} & \textbf{98.7} & 99.4 & .072 & .070 & \textbf{.332} & \textbf{.112} & 92.6 & 97.1 & 98.6 \\
\pif & \textbf{.039} & \textbf{.162} & \textbf{2.467} & \textbf{.075} & \textbf{98.5} & 99.5 & 99.8 & \textbf{.052} & \textbf{.024} & \textbf{.239} & \textbf{.081} & \textbf{96.6} & 99.1 & 99.8 \\
\quad + \method & .041 & .194 & 2.600 & .076 & 98.3 & 99.5 & 99.8 & .053 & .026 & .244 & .083 & 96.5 & 99.1 & 99.8 \\
Tuned \pif & \textbf{.037} & \textbf{.164} & \textbf{2.502} & \textbf{.073} & \textbf{98.5} & \textbf{99.6} & 99.8 & .051 & \textbf{.024} & \textbf{.234} & \textbf{.079} & \textbf{96.7} & \textbf{99.2} & 99.8 \\
\quad + \method & .039 & .203 & 2.666 & .074 & 98.4 & 99.5 & 99.8 & .051 & .025 & .239 & .081 & 96.6 & 99.1 & 99.8 \\
Depth Anything~3 & \textbf{.067} & \textbf{.308} & \textbf{3.032} & \textbf{.107} & \textbf{96.3} & \textbf{99.1} & \textbf{99.7} & \textbf{.051} & \textbf{.022} & \textbf{.219} & \textbf{.079} & \textbf{96.9} & 99.1 & 99.7 \\
\quad + \method & .069 & .340 & 3.173 & .109 & 96.2 & 99.0 & 99.6 & .052 & .024 & .225 & .081 & 96.8 & 99.1 & 99.7 \\
MoGe-3 & \textbf{.055} & \textbf{.189} & \textbf{2.454} & \textbf{.087} & \textbf{98.0} & \textbf{99.5} & 99.8 & \textbf{.040} & \textbf{.018} & \textbf{.192} & \textbf{.065} & \textbf{97.7} & 99.2 & \textbf{99.8} \\
\quad + \method & .057 & .252 & 2.841 & .091 & 97.7 & 99.4 & 99.8 & .041 & .020 & .205 & .069 & 97.5 & 99.2 & 99.7 \\
Depth Pro~2 H+ & \textbf{.050} & \textbf{.168} & \textbf{2.330} & \textbf{.078} & \textbf{98.5} & \textbf{99.6} & \textbf{99.9} & \textbf{.044} & \textbf{.035} & \textbf{.225} & \textbf{.069} & \textbf{98.1} & \textbf{99.6} & 99.8 \\
\quad + \method & .053 & .254 & 2.834 & .086 & 98.1 & 99.5 & 99.8 & .046 & .036 & .238 & .074 & 97.9 & 99.5 & 99.8 \\
\midrule
\multicolumn{15}{@{}l}{\emph{360p}} \\
VGGT & .068 & .341 & 3.360 & .112 & 96.5 & 98.6 & 99.3 & .046 & .029 & .237 & .080 & 96.7 & 99.0 & 99.6 \\
\quad + \method & .068 & \textbf{.330} & \textbf{3.285} & \textbf{.109} & 96.5 & 98.6 & \textbf{99.4} & .046 & .029 & \textbf{.236} & \textbf{.079} & 96.7 & 99.0 & 99.6 \\
\pif & \textbf{.039} & \textbf{.162} & \textbf{2.465} & .075 & \textbf{98.5} & 99.5 & 99.8 & \textbf{.052} & \textbf{.023} & \textbf{.234} & \textbf{.080} & \textbf{96.9} & 99.1 & 99.8 \\
\quad + \method & .040 & .182 & 2.521 & .075 & 98.4 & 99.5 & 99.8 & .053 & .024 & .240 & .082 & 96.8 & 99.1 & 99.8 \\
Tuned \pif & \textbf{.037} & \textbf{.165} & \textbf{2.504} & .073 & \textbf{98.5} & \textbf{99.6} & 99.8 & \textbf{.049} & \textbf{.022} & \textbf{.226} & \textbf{.077} & \textbf{97.1} & 99.2 & 99.8 \\
\quad + \method & .038 & .188 & 2.576 & .073 & 98.4 & 99.5 & 99.8 & .050 & .023 & .232 & .079 & 96.9 & 99.2 & 99.8 \\
Depth Anything~3 & \textbf{.067} & \textbf{.311} & \textbf{3.037} & \textbf{.107} & \textbf{96.3} & \textbf{99.1} & 99.7 & .051 & \textbf{.022} & \textbf{.217} & \textbf{.078} & 96.9 & 99.1 & 99.7 \\
\quad + \method & .068 & .326 & 3.112 & .108 & 96.2 & 99.0 & 99.7 & .051 & .023 & .222 & .079 & 96.9 & 99.1 & 99.7 \\
MoGe-3 & \textbf{.055} & \textbf{.188} & \textbf{2.440} & \textbf{.086} & \textbf{98.1} & \textbf{99.5} & 99.8 & \textbf{.039} & \textbf{.017} & \textbf{.190} & \textbf{.064} & \textbf{97.8} & \textbf{99.3} & 99.8 \\
\quad + \method & .056 & .233 & 2.712 & .089 & 97.8 & 99.4 & 99.8 & .040 & .019 & .199 & .067 & 97.6 & 99.2 & 99.8 \\
Depth Pro~2 H+ & \textbf{.049} & \textbf{.151} & \textbf{2.147} & \textbf{.076} & \textbf{98.8} & \textbf{99.7} & \textbf{99.9} & \textbf{.041} & .043 & \textbf{.239} & \textbf{.067} & \textbf{98.3} & \textbf{99.6} & 99.8 \\
\quad + \method & .052 & .213 & 2.546 & .082 & 98.4 & 99.5 & 99.8 & .043 & .043 & .249 & .070 & 98.1 & 99.5 & 99.8 \\
\midrule
\multicolumn{15}{@{}l}{\emph{480p}} \\
VGGT & .074 & .353 & 3.386 & .115 & 96.2 & 98.6 & 99.4 & .039 & .020 & .202 & .068 & 98.0 & 99.3 & 99.7 \\
\quad + \method & \textbf{.073} & \textbf{.350} & \textbf{3.366} & \textbf{.114} & \textbf{96.4} & 98.6 & 99.4 & .039 & .020 & .202 & .068 & 98.0 & 99.3 & 99.7 \\
\pif & \textbf{.039} & \textbf{.126} & \textbf{2.082} & \textbf{.069} & \textbf{98.9} & \textbf{99.7} & \textbf{99.9} & .047 & \textbf{.021} & \textbf{.217} & \textbf{.074} & \textbf{97.2} & 99.2 & 99.8 \\
\quad + \method & .041 & .160 & 2.292 & .072 & 98.7 & 99.6 & 99.8 & .047 & .022 & .221 & .076 & 97.1 & 99.2 & 99.8 \\
Tuned \pif & \textbf{.034} & \textbf{.122} & \textbf{2.075} & \textbf{.064} & \textbf{99.0} & \textbf{99.7} & \textbf{99.9} & \textbf{.045} & \textbf{.020} & \textbf{.214} & \textbf{.073} & \textbf{97.3} & 99.2 & 99.8 \\
\quad + \method & .036 & .162 & 2.316 & .068 & 98.8 & 99.6 & 99.8 & .046 & .021 & .218 & .074 & 97.2 & 99.2 & 99.8 \\
Depth Anything~3 & \textbf{.067} & \textbf{.313} & \textbf{3.048} & \textbf{.107} & \textbf{96.3} & \textbf{99.1} & \textbf{99.7} & .051 & \textbf{.022} & \textbf{.218} & \textbf{.078} & 96.9 & 99.1 & 99.7 \\
\quad + \method & .069 & .340 & 3.170 & .109 & 96.2 & 99.0 & 99.6 & .051 & .023 & .221 & .079 & 96.9 & 99.1 & 99.7 \\
MoGe-3 & \textbf{.055} & \textbf{.191} & \textbf{2.459} & \textbf{.087} & \textbf{98.1} & \textbf{99.5} & 99.8 & .039 & .018 & \textbf{.191} & \textbf{.065} & \textbf{97.7} & 99.2 & 99.8 \\
\quad + \method & .056 & .233 & 2.708 & .090 & 97.8 & 99.4 & 99.8 & .039 & .018 & .196 & .067 & 97.6 & 99.2 & 99.8 \\
Depth Pro~2 H+ & \textbf{.047} & \textbf{.149} & \textbf{2.119} & \textbf{.074} & \textbf{98.9} & \textbf{99.7} & \textbf{99.9} & \textbf{.041} & .092 & \textbf{.267} & \textbf{.068} & \textbf{98.2} & 99.5 & \textbf{99.8} \\
\quad + \method & .050 & .219 & 2.567 & .081 & 98.5 & 99.5 & 99.8 & .042 & \textbf{.089} & .268 & .069 & 98.1 & 99.5 & 99.7 \\
\bottomrule
\end{tabular}

%% file: tables/s_sysabs.tex
\begin{tabular}{@{}l*{3}{cccc}@{}}
\toprule
 & \multicolumn{4}{c}{240p} & \multicolumn{4}{c}{360p} & \multicolumn{4}{c}{480p} \\
\cmidrule(lr){2-5}\cmidrule(lr){6-9}\cmidrule(l){10-13}
Method & Sintel & Bonn & KITTI & NYUv2 & Sintel & Bonn & KITTI & NYUv2 & Sintel & Bonn & KITTI & NYUv2 \\
\midrule
$\pi^3$ & .228 & .036 & .038 & .040 & .224 & .037 & .038 & .039 & .228 & .050 & .038 & .040 \\
\pif with its refiner & .183 & .056 & .049 & .052 & .219 & .049 & .063 & .049 & .252 & .047 & .085 & .046 \\
\hp L & .366 & .047 & .054 & .052 & .380 & .050 & .052 & .047 & .311 & .052 & .052 & .047 \\
\bottomrule
\end{tabular}

%% file: tables/s_tuned_choice.tex
\providecommand{\worse}[1]{\textit{#1}}
\begin{tabular}{@{}llrccc@{}}
\toprule
Dataset & Content & Clips & 240p & 360p & 480p \\
\midrule
7-Scenes~\cite{shotton2013scenes} & indoor & 18 & $-$10.5 & $-$10.9 & $-$11.7 \\
ICL-NUIM~\cite{handa2014iclnuim} & synthetic, two rooms & 24 & $-$52.4 & $-$22.4 & \worse{$+$2.8} \\
SUN3D~\cite{xiao2013sun3d} & indoor & 24 & $-$13.0 & $-$20.7 & $-$3.4 \\
GrandTour~\cite{tuna2026grandtour} & walking robot, outdoors & 24 & $-$10.5 & $-$5.5 & $-$12.4 \\
DyDToF~\cite{sun2023dydtof} & synthetic, indoor, moving objects & 25 & $-$4.5 & $-$4.1 & $-$5.1 \\
PandaSet~\cite{xiao2021pandaset} & driving & 24 & $-$0.8 & $-$3.8 & $-$5.5 \\
TUM RGB-D~\cite{sturm2012tum} & indoor, moving people & 16 & $-$2.8 & $-$3.0 & $-$0.3 \\
Virtual KITTI 2~\cite{cabon2020vkitti2} & synthetic, driving & 15 & \worse{$+$0.9} & \worse{$+$1.6} & $-$4.6 \\
BEDLAM~\cite{black2023bedlam} & synthetic, people indoors & 24 & $-$0.2 & \worse{$+$3.4} & $-$1.2 \\
EDEN~\cite{le2021eden} & synthetic, gardens & 24 & \worse{$+$2.3} & $-$0.2 & \worse{$+$2.9} \\
Argoverse~2~\cite{wilson2021argoverse2} & driving & 24 & \worse{$+$4.3} & \worse{$+$4.3} & \worse{$+$2.7} \\
\midrule
Mean & & & $-$7.9 & $-$5.6 & $-$3.3 \\
Mean without the dataset that improves most & & & $-$3.5 & $-$3.9 & $-$2.4 \\
Mean without 7-Scenes and ICL-NUIM & & & $-$2.7 & $-$3.1 & $-$3.0 \\
Mean on single frames & & & $-$2.7 & $-$2.2 & $-$1.3 \\
\bottomrule
\end{tabular}

%% file: tables/s_tuned_data.tex
\begin{tabular}{@{}llrrl@{}}
\toprule
Dataset & Depth from & Clips & Iterations (\%) & License \\
\midrule
ARKitScenes~\cite{baruch2021arkitscenes} & LiDAR & 179 & 3.1 & non-commercial \\
BlendedMVS~\cite{yao2020blendedmvs} & multi-view stereo & 135 & 3.1 & CC BY 4.0 \\
BOP~\cite{hodan2018bop,hodan2020bopchallenge,huang2026xyzibd} & RGB-D camera, rendering & 396 & 8.3 & per subset \\
BundleFusion, RGB-D Scenes v2~\cite{dai2017bundlefusion,lai2014rgbdscenes} & RGB-D camera & 66 & 2.0 & per subset \\
ClearGrasp~\cite{sajjan2020cleargrasp} & rendering & 470 & 1.6 & not stated \\
CO3Dv2~\cite{reizenstein2021co3d} & multi-view stereo & 110 & 2.7 & CC BY-NC 4.0 \\
DDOS~\cite{kolbeinsson2024ddos} & rendering & 150 & 3.1 & CC BY-NC 4.0 \\
DL3DV~\cite{ling2024dl3dv} & structure from motion & 799 & 7.1 & CC BY-NC 4.0 \\
Dynamic Replica~\cite{karaev2023dynamicstereo} & rendering & 240 & 3.3 & CC BY-NC 4.0 \\
FLSea~\cite{randall2026flsea} & multi-view stereo & 54 & 2.8 & CC BY-NC-SA 4.0 \\
GraspNet-1Billion~\cite{fang2020graspnet} & RGB-D camera & 180 & 3.4 & CC BY-NC-SA 4.0 \\
Hypersim~\cite{roberts2021hypersim} & rendering & 1{,}088 & 7.3 & CC BY-SA 3.0 \\
Infinigen~\cite{raistrick2023infinigen,raistrick2024infinigenindoors,raistrick2026procfunc,jing2026infinigensv} & rendering & 303 & 5.9 & per subset \\
Kubric~\cite{greff2022kubric} & rendering & 160 & 2.5 & Apache-2.0 \\
MatrixCity~\cite{li2023matrixcity} & rendering & 118 & 4.0 & CC BY-NC 4.0 \\
MegaDepth~\cite{li2018megadepth} & multi-view stereo & 41 & 1.6 & CC BY 4.0 \\
MVS-Synth~\cite{huang2018deepmvs} & rendering & 160 & 2.6 & research only \\
OmniWorld~\cite{zhou2026omniworld} & rendering & 182 & 3.5 & CC BY-NC-SA 4.0 \\
PointOdyssey~\cite{zheng2023pointodyssey} & rendering & 240 & 3.1 & CC BY-NC-SA 4.0 \\
Replica, Neural RGB-D~\cite{straub2019replica,sucar2021imap,azinovic2022neuralrgbd} & rendering & 51 & 1.9 & per subset \\
SynthHuman~\cite{saleh2025david} & rendering & 481 & 1.6 & CDLA-Permissive-2.0 \\
TartanAir~\cite{wang2020tartanair} & rendering & 600 & 5.7 & CC BY 4.0 \\
TartanAir~V2~\cite{wang2020tartanair} & rendering & 169 & 3.2 & CC BY 4.0 \\
Waymo~\cite{sun2020waymo} & LiDAR & 758 & 9.9 & non-commercial \\
WildRGB-D~\cite{xia2024wildrgbd} & RGB-D camera & 340 & 6.7 & MIT \\
\midrule
Total & & 7{,}470 & 100 & \\
\bottomrule
\end{tabular}

%% file: sections/flicker.tex
Flicker is the change in the depth error from one frame to the next. \Cref{tab:s-flick} reports it for the first 32 frames of the \fkSeq{} sequences of Sintel, Monkaa and Spring. For each pixel, we take the absolute change in the log-depth error between two consecutive frames, clipped at 0.5, and report the mean, multiplied by 100. Depth Anything~3 was not measured.

In the first two parts of the table, we compare the errors of the same scene point in the two frames. The corresponding pixels follow from the true depth and the camera motion or, on moving objects, from optical flow. A pixel is near a boundary if it lies within three pixels of two neighbors whose true depths differ by more than a factor of 1.1. On these pixels, \method lowers the value of the tuned \pif by \fkDropMin{} to \fkDropMax{}\%. With \method, the tuned \pif has a lower value than \hp H+ at all three resolutions, both near boundaries and over entire frames. More accurate boundaries also lower this value, since the error at a blurred boundary moves with the boundary.

The third part excludes the effect of motion. It compares the errors at the same pixel and only uses pixels near a boundary in whose $17{\times}17$ neighborhood the true depth changes by less than 0.5\% between the two frames. In total, 40 sequences contain enough such pixels. Here, \method slightly increases the value for most models.

\begin{table}[t]
  \centering\footnotesize
  \setlength{\tabcolsep}{3.6pt}
  \input{tables/s_flick_all}
  \caption{\textbf{Flicker} (\%): mean change of the log-depth error between consecutive frames, without \method (base) and with it (ours). Lower is better.}
  \label{tab:s-flick}
\end{table}

%% file: tables/s_flick_all.tex
\begin{tabular}{@{}l*{3}{cc}@{}}
\toprule
 & \multicolumn{2}{c}{240p} & \multicolumn{2}{c}{360p} & \multicolumn{2}{c}{480p} \\
\cmidrule(lr){2-3}\cmidrule(lr){4-5}\cmidrule(l){6-7}
 & base & ours & base & ours & base & ours \\
\midrule
\multicolumn{7}{@{}l}{\textit{Near boundaries}} \\
\pif & 5.09 & 4.68 & 4.95 & 4.29 & 4.50 & 3.90 \\
Tuned \pif & 5.09 & 4.62 & 4.90 & 4.18 & 4.44 & 3.79 \\
VGGT & 3.68 & 3.72 & 3.82 & 3.46 & 3.86 & 3.42 \\
MoGe-3 & 9.22 & 8.96 & 8.64 & 8.39 & 8.42 & 8.21 \\
Depth Pro~2 H+ & 4.96 & 4.74 & 4.23 & 4.04 & 3.83 & 3.86 \\
\midrule
\multicolumn{7}{@{}l}{\textit{Entire frames}} \\
\pif & 1.75 & 1.79 & 1.65 & 1.62 & 1.44 & 1.41 \\
Tuned \pif & 1.67 & 1.71 & 1.57 & 1.54 & 1.38 & 1.35 \\
VGGT & 1.51 & 1.66 & 1.59 & 1.62 & 1.61 & 1.61 \\
MoGe-3 & 7.42 & 7.45 & 7.08 & 7.09 & 6.96 & 6.97 \\
Depth Pro~2 H+ & 1.87 & 2.02 & 1.55 & 1.64 & 1.41 & 1.54 \\
\midrule
\multicolumn{7}{@{}l}{\textit{Near boundaries, constant true depth}} \\
\pif & 0.86 & 1.10 & 0.81 & 0.98 & 0.75 & 0.81 \\
Tuned \pif & 0.87 & 1.10 & 0.81 & 0.94 & 0.73 & 0.79 \\
VGGT & 0.77 & 0.98 & 0.77 & 0.84 & 0.77 & 0.80 \\
MoGe-3 & 4.54 & 4.60 & 4.27 & 4.25 & 4.13 & 4.08 \\
Depth Pro~2 H+ & 0.95 & 1.20 & 0.87 & 1.02 & 0.82 & 0.92 \\
\bottomrule
\end{tabular}

%% file: sections/s_focal.tex
\section{Focal length from video}
\label{sec:s-focal}
\paragraph{Network.}
The first estimate is a least-squares fit of the pixel positions to the viewing directions that \pif predicts, one value per frame and image axis.
The attention network has two layers and 1.8 million parameters. Its inputs are this fit, the geometry features of \pif and the features of the second image encoder for all frames. It predicts a correction to the logarithm of the fitted focal length and the uncertainty of this correction.
Over the \fcSets{} datasets of \cref{tab:s-focal-sets}, the mean error is \fcFitA{}\% at 240p, \fcFitB{}\% at 360p and \fcFitC{}\% at 480p for the fit alone, and \fcOursA{}\%, \fcOursB{}\% and \fcOursC{}\% after the correction.
The second image encoder is a DINOv3 ViT-S~\cite{simeoni2026dinov3} with a small head, 23.5 million parameters in total. Like the estimator of \hp~\cite{hu2026depthpro2}, it is trained to predict the horizontal and vertical field of view of one frame. We use none of the weights of \hp.
\paragraph{Training.}
The training data are perspective views of panoramas~\cite{polyhaven2026hdris}, videos of DL3DV~\cite{ling2024dl3dv} and Waymo~\cite{sun2020waymo}, 4{,}413 short clips from other public datasets (\cref{tab:s-focal-train}), and freely licensed photographs from Wikimedia Commons~\cite{wikimedia2026commons}. The focal length of the photographs is read from their camera metadata. Center crops simulate longer focal lengths.
The second image encoder is trained for 16{,}000 iterations. Panoramas make up 25\% of its images, DL3DV 12\%, Waymo 8\%, the clips 25\% and 28{,}766 photographs 30\%.
The attention network is then trained for 16{,}000 iterations with this encoder and \pif frozen.
\paragraph{Evaluation.}
We take eight evenly spaced frames from each video. For long recordings, they come from a five-second window in the middle. Our network processes them together at the given resolution. MoGe-3, AnyCalib~\cite{tirado2025anycalib}, GeoCalib~\cite{veicht2024geocalib} and the focal length estimator of \hp process each full-size frame separately, and we use the median of their eight estimates. All versions of \hp share this estimator. On frames downsampled to our input sizes, the mean error of \hp is \fcDpSmMin{} to \fcDpSmMax{}\%.
VGGT~\cite{wang2025vggt} receives the eight frames together, resized as in its official code, and we take the focal length from the camera that it predicts. On frames downsampled to our input sizes, its mean error is \fcVgA{}\% at 240p, \fcVgB{}\% at 360p and \fcVgC{}\% at 480p, compared with \fcOursA{}\%, \fcOursB{}\% and \fcOursC{}\% for ours.
None of the \fcSets{} evaluation datasets was used to train our network or to choose its weights. Lens distortion is removed where a dataset provides distorted images.
\Cref{tab:s-focal-sets} lists the median error per dataset. The estimate assumes that the focal length does not change within a video.
We also give 95\% confidence intervals for the mean error of our estimate minus that of another method, from a bootstrap over datasets, cameras and videos. For \hp, the interval is [\fcLoA, \fcHiA{}] points at 240p, [\fcLoB, \fcHiB{}] at 360p and [\fcLoC, \fcHiC{}] at 480p. For AnyCalib, it is [\fcAnLoA, \fcAnHiA{}], [\fcAnLoB, \fcAnHiB{}] and [\fcAnLoC, \fcAnHiC{}], and for VGGT with the same low-resolution frames [\fcVgLoA, \fcVgHiA{}], [\fcVgLoB, \fcVgHiB{}] and [\fcVgLoC, \fcVgHiC{}].
\paragraph{Limitations.}
\Cref{tab:s-focal-fov} groups the videos by their field of view. Our estimate is weak for long lenses: below a horizontal field of view of $30^\circ$, its error at 360p is \fcTeleOurs{}\%, compared with \fcTeleDp{}\% for \hp.
This matters when the methods are compared per camera instead of per dataset, because \fcInCams{} of the \fcCams{} real cameras are different lens settings of a single cinema camera (InFlux), many of them with long lenses. In this comparison, our estimate at 360p is better than that of \hp for \fcCamBetter{} of the \fcCams{} cameras, and the average difference is close to zero.

Two further test sets are not part of the mean: clips of InFlux in which the lens zooms, so that a single value per video cannot be right, and the synthetic videos of DyDToF~\cite{sun2023dydtof}. On both test sets, the estimates of \hp and VGGT are more accurate than ours. The error of \hp is \fxZoomDp{}\% and \fxDydDp{}\%, compared with \fxZoomOB{}\% and \fxDydOB{}\% for ours at 360p. When both are included, our mean error over 19 datasets is \fxAllOA{}\% at 240p, \fxAllOB{}\% at 360p and \fxAllOC{}\% at 480p, compared with \fxAllDp{}\% for \hp.
\paragraph{Diversity of the training data.}
Trained on panoramas, DL3DV and Waymo alone, the network has a mean error of \fcOldA{}\% at 240p, \fcOldB{}\% at 360p and \fcOldC{}\% at 480p on the same 17 datasets. With the clips and photographs from many other cameras, the error is lower at every input size.
\paragraph{Single photographs.}
On photographs, our network receives one low-resolution image and loses the advantage of several frames. On NYUv2, its median error at 360p is \fcNyOurs{}\%, compared with \fcNyDp{}\% for \hp.

\begin{table*}[t]
  \centering\footnotesize
  \input{tables/s_focal_sets}
  \caption{\textbf{Focal length per dataset.} Median relative error (\%) over the videos of each dataset. Lower is better. Ours receives frames at the given resolution, the other methods receive full-size frames. The last row is the unweighted mean over the \fcSets{} datasets. Best values are bold.}
  \label{tab:s-focal-sets}
\end{table*}
\begin{table}[t]
  \centering\footnotesize
  \setlength{\tabcolsep}{4pt}
  \input{tables/s_focal_fov}
  \caption{\textbf{Focal length by field of view.} Median relative error (\%) over the videos of each group (\fcVid{} videos in total). Ours receives frames at the given resolution, the other methods receive full-size frames. Best values are bold.}
  \label{tab:s-focal-fov}
\end{table}
\begin{table}[t]
  \centering\footnotesize
  \setlength{\tabcolsep}{4pt}
  \input{tables/s_focal_train}
  \caption{\textbf{Clips added to the training data of the focal length estimator.} Per subset: the license differs between the parts of the dataset.}
  \label{tab:s-focal-train}
\end{table}

%% file: tables/s_focal_sets.tex
\begin{tabular}{@{}lc*{8}{c}@{}}
\toprule
Dataset & Videos & \hp & MoGe-3 & VGGT & AnyCalib & GeoCalib & Ours, 240p & Ours, 360p & Ours, 480p \\
\midrule
Sintel~\cite{butler2012sintel} & 14 & 18.0 & 29.9 & 13.6 & 22.1 & 17.2 & 13.7 & 11.0 & \textbf{9.7} \\
Bonn~\cite{palazzolo2019bonn} & 5 & 18.3 & 11.7 & 2.8 & 9.8 & 8.8 & \textbf{2.4} & 7.5 & 6.8 \\
KITTI~\cite{geiger2013kitti} & 13 & 5.2 & 12.2 & 11.2 & 15.5 & 34.7 & 4.9 & \textbf{3.6} & 3.8 \\
TUM RGB-D~\cite{sturm2012tum} & 17 & 13.7 & 12.4 & \textbf{1.6} & 8.7 & 8.7 & 4.1 & 9.2 & 3.4 \\
NYUv2, raw videos~\cite{silberman2012nyu} & 15 & 11.6 & 11.9 & \textbf{0.6} & 4.0 & 10.5 & 4.5 & 3.8 & 1.4 \\
ETH3D SLAM~\cite{schops2019badslam} & 20 & 12.6 & 20.1 & \textbf{4.8} & 8.3 & 11.1 & 7.8 & 6.3 & 7.0 \\
ADVIO~\cite{cortes2018advio} & 15 & 5.7 & 4.0 & 8.0 & \textbf{3.5} & 6.4 & 3.7 & 5.4 & 6.8 \\
Objectron~\cite{ahmadyan2021objectron} & 30 & 2.0 & 7.0 & \textbf{1.6} & 6.4 & 16.1 & 7.8 & 2.9 & \textbf{1.6} \\
DROID~\cite{khazatsky2024droid} & 27 & 9.4 & 19.0 & \textbf{8.4} & 11.3 & 13.3 & 14.6 & 12.6 & 11.5 \\
M3ED~\cite{chaney2023m3ed} & 15 & 6.7 & 20.3 & 15.4 & 5.8 & 9.3 & \textbf{4.9} & 5.5 & 5.3 \\
EuRoC~\cite{burri2016euroc} & 12 & 3.6 & 4.9 & 2.4 & 4.3 & 6.9 & 7.0 & 4.6 & \textbf{2.3} \\
UAVScenes~\cite{wang2025uavscenes} & 20 & 73.6 & 16.7 & \textbf{3.9} & 33.3 & 29.7 & 21.1 & 6.3 & 6.7 \\
nuScenes~\cite{caesar2020nuscenes} & 30 & 8.3 & 7.2 & 8.7 & 6.0 & 15.6 & 6.3 & \textbf{4.2} & 4.8 \\
DDAD~\cite{guizilini2020ddad} & 24 & 14.8 & 17.6 & 13.5 & 6.3 & 21.1 & 7.3 & \textbf{6.0} & 8.7 \\
M\'alaga~\cite{blanco2014malaga} & 15 & 7.2 & \textbf{3.6} & 12.7 & 4.6 & 14.8 & 6.2 & 7.5 & 6.2 \\
HAMMER~\cite{jung2023hammer} & 29 & 8.5 & 18.0 & \textbf{2.2} & 3.4 & 15.1 & 4.3 & 4.2 & 4.3 \\
InFlux~\cite{liang2025influx} & 30 & \textbf{10.9} & 56.5 & 21.0 & 26.1 & 43.5 & 24.5 & 21.4 & 23.3 \\
\midrule
Mean & 331 & 13.5 & 16.1 & 7.8 & 10.5 & 16.6 & 8.5 & 7.2 & \textbf{6.7} \\
\bottomrule
\end{tabular}

%% file: tables/s_focal_fov.tex
\begin{tabular}{@{}l*{5}{c}@{}}
\toprule
Horizontal field of view & $<30^\circ$ & 30--45$^\circ$ & 45--60$^\circ$ & 60--80$^\circ$ & $\geq80^\circ$ \\
Videos & 20 & 21 & 107 & 119 & 64 \\
\midrule
\hp & \textbf{19.1} & 5.7 & 7.2 & 10.1 & 9.8 \\
MoGe-3 & 68.4 & 8.4 & 14.0 & 10.7 & 12.5 \\
VGGT & 41.6 & 8.0 & \textbf{2.6} & \textbf{3.9} & 10.5 \\
AnyCalib & 54.9 & \textbf{3.8} & 6.9 & 7.1 & 10.1 \\
GeoCalib & 63.5 & 9.8 & 14.1 & 11.7 & 16.7 \\
\midrule
Ours, 240p & 31.7 & 4.6 & 7.1 & 6.2 & 8.0 \\
Ours, 360p & 35.8 & 5.6 & 5.7 & 4.7 & \textbf{5.1} \\
Ours, 480p & 34.9 & 7.6 & 3.6 & 4.0 & 6.0 \\
\bottomrule
\end{tabular}

%% file: tables/s_focal_train.tex
\begin{tabular}{@{}lcl@{}}
\toprule
Dataset & Clips & License \\
\midrule
Argoverse~2~\cite{wilson2021argoverse2} & 123 & CC BY-NC-SA 4.0 \\
ARKitScenes~\cite{baruch2021arkitscenes} & 175 & non-commercial \\
BlendedMVS~\cite{yao2020blendedmvs} & 132 & CC BY 4.0 \\
BOP~\cite{hodan2018bop,hodan2020bopchallenge,huang2026xyzibd} & 389 & per subset \\
BundleFusion~\cite{dai2017bundlefusion} & 24 & CC BY-NC-SA 4.0 \\
ClearGrasp~\cite{sajjan2020cleargrasp} & 470 & not stated \\
CO3Dv2~\cite{reizenstein2021co3d} & 110 & CC BY-NC 4.0 \\
DDOS~\cite{kolbeinsson2024ddos} & 149 & CC BY-NC 4.0 \\
GrandTour~\cite{tuna2026grandtour} & 56 & MIT \\
GraspNet-1Billion~\cite{fang2020graspnet} & 180 & CC BY-NC-SA 4.0 \\
Hypersim~\cite{roberts2021hypersim} & 198 & CC BY-SA 3.0 \\
Infinigen~\cite{raistrick2023infinigen,raistrick2024infinigenindoors,raistrick2026procfunc,jing2026infinigensv} & 301 & per subset \\
Kubric~\cite{greff2022kubric} & 160 & Apache-2.0 \\
MatrixCity~\cite{li2023matrixcity} & 108 & CC BY-NC 4.0 \\
MegaDepth~\cite{li2018megadepth} & 37 & CC BY 4.0 \\
MVS-Synth~\cite{huang2018deepmvs} & 160 & research only \\
OmniWorld~\cite{zhou2026omniworld} & 179 & CC BY-NC-SA 4.0 \\
PointOdyssey~\cite{zheng2023pointodyssey} & 222 & CC BY-NC-SA 4.0 \\
Replica, Neural RGB-D~\cite{straub2019replica,sucar2021imap,azinovic2022neuralrgbd} & 51 & per subset \\
SUN3D~\cite{xiao2013sun3d} & 200 & MIT \\
SynthHuman~\cite{saleh2025david} & 481 & CDLA-Permissive-2.0 \\
TartanAir~V2~\cite{wang2020tartanair} & 169 & CC BY 4.0 \\
WildRGB-D~\cite{xia2024wildrgbd} & 339 & MIT \\
\midrule
Total & 4{,}413 & \\
\bottomrule
\end{tabular}

%% file: sections/s_examples_figs.tex
\begin{figure*}[tp]
  \centering
  \includegraphics[width=\linewidth]{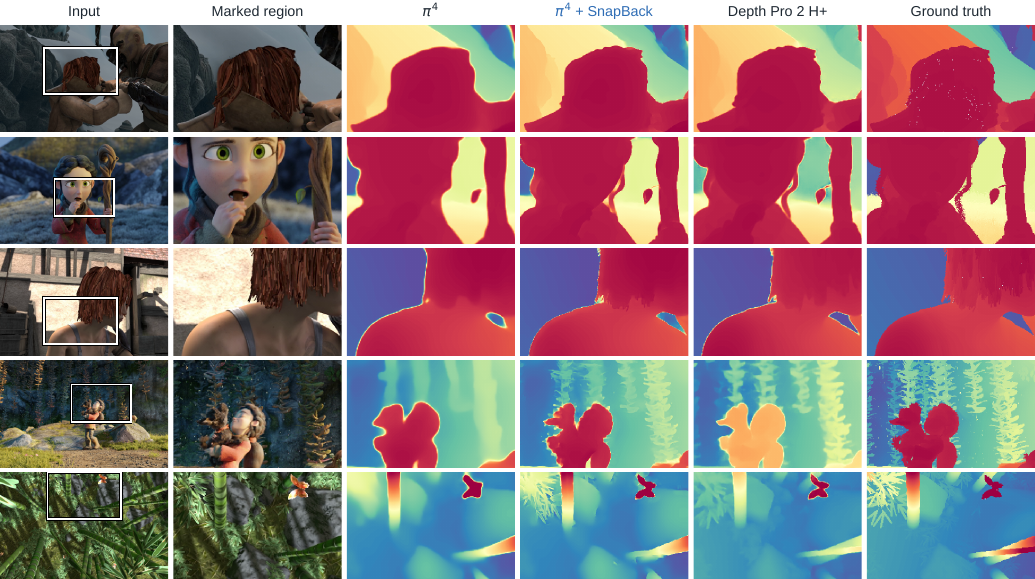}
  \caption{\textbf{Comparison with \hp H+ at 360p.} The first column shows the frame, cropped at the sides; all other columns show the marked region. Frames from Sintel~\cite{butler2012sintel} (rows 1, 3 and 5) and Spring~\cite{mehl2023spring} (rows 2 and 4).}
  \label{fig:s-ex-hplus}
\end{figure*}

\begin{figure*}[tp]
  \centering
  \includegraphics[width=\linewidth]{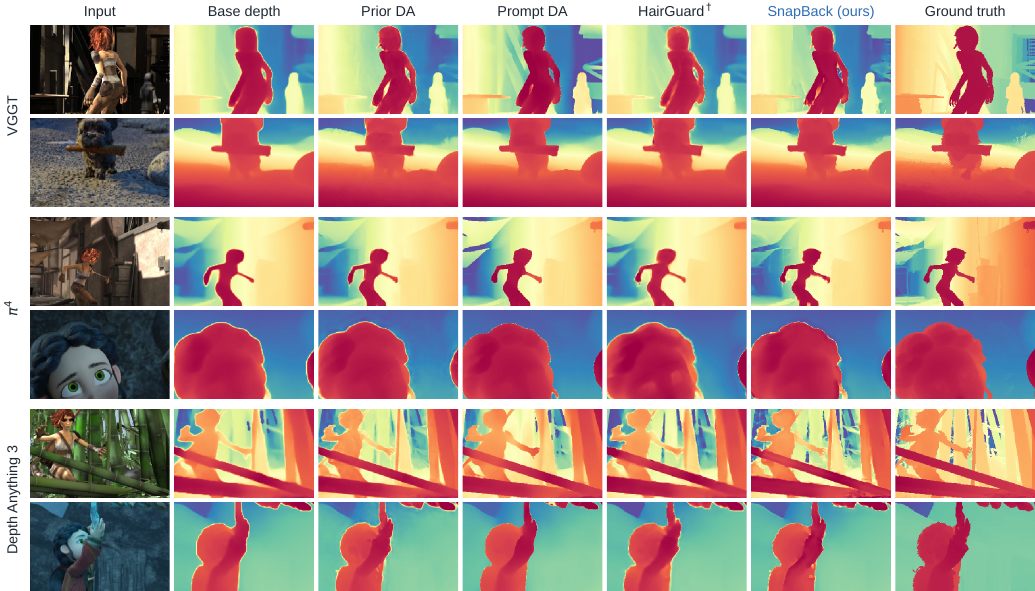}
  \caption{\textbf{Refinement of the depth of VGGT, \pif and Depth Anything~3 at 360p} (DA: Depth Anything; $^{\dagger}$: our reimplementation, version A). Each row shows a region of one frame. All predictions in a row share one color range; the ground truth has its own. Frames from Sintel~\cite{butler2012sintel} (rows 1, 3 and 5) and Spring~\cite{mehl2023spring} (rows 2, 4 and 6).}
  \label{fig:s-ex-refiners}
\end{figure*}

\begin{figure*}[tp]
  \centering
  \includegraphics[width=\linewidth]{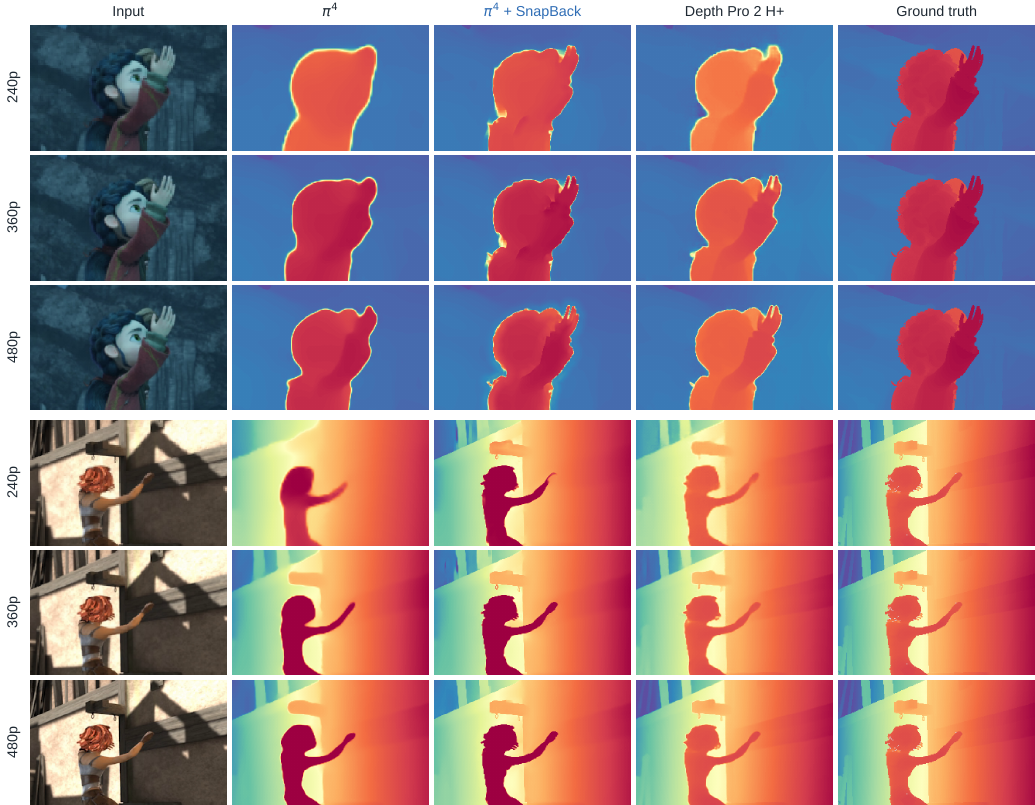}
  \caption{\textbf{Three input resolutions.} The marked regions of Fig.~6 of the main text at 240p, 360p and 480p. The input is shown at the given resolution. Frames from Spring~\cite{mehl2023spring} (top) and Sintel~\cite{butler2012sintel} (bottom).}
  \label{fig:s-ex-sizes}
\end{figure*}

\begin{figure*}[tp]
  \centering
  \includegraphics[width=\linewidth]{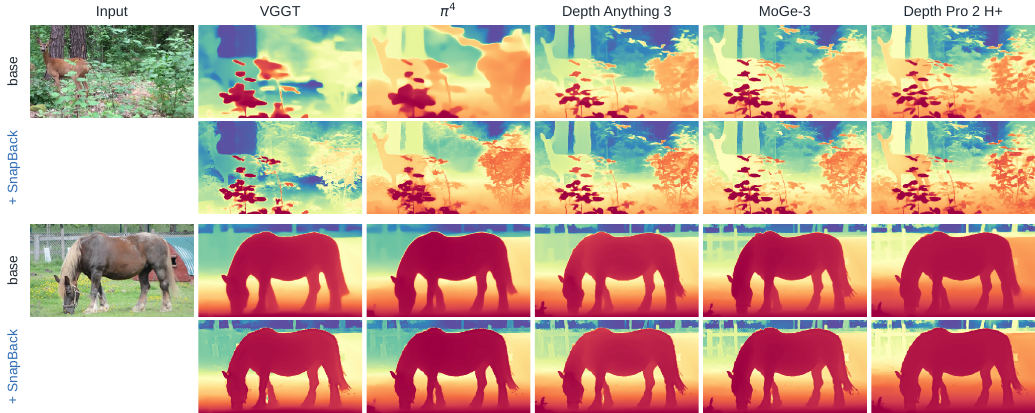}
  \caption{\textbf{Real video frames}~\cite{siil2021deer,seb35horse} (cropped) at 360p before (top) and after \method (bottom) for the five depth models. Both maps of a model share one color range. No ground truth is available.}
  \label{fig:s-ex-real}
\end{figure*}

%% file: sections/s_metric.tex
\section{Metric depth}
\label{sec:s-metric}
In the other sections, AbsRel is computed after the prediction has been aligned with the ground truth. Here, we compare the depth in meters directly, without any alignment and without giving camera parameters to the models.
VGGT and $\pi^3$ predict depth without a metric scale, and Depth Anything~3 needs the focal length to convert its output to meters. \pif predicts one metric scale factor for all frames that it processes together, and \method keeps this factor. \hp estimates the focal length itself, and its metric depth is proportional to this estimate. We test two settings: the focal length is estimated from the same low-resolution frames as the depth or from full-size frames.
We take the first 50 frames of each sequence of KITTI and Bonn, which the multi-view and video models process jointly, and the single images of NYUv2. In each frame, the error is measured at 8{,}000 randomly chosen pixels that have ground truth.

\Cref{tab:s-metric} lists the results. The tuned \pif with \method has the lowest average AbsRel of all models that estimate the metric scale themselves, at all three resolutions. With frames of the same resolution, it is more accurate than \hp H+ on each of the three datasets, at all three resolutions.
Its average is also lower than that of \hp H+ with the focal length estimated from full-size frames.
We give 95\% confidence intervals for the difference between the two averages (ours minus \hp H+), from a bootstrap over sequences and images. When both receive frames of the same resolution, the interval is [\nMtCiLoA, \nMtCiHiA{}] at 240p, [\nMtCiLoB, \nMtCiHiB{}] at 360p and [\nMtCiLoC, \nMtCiHiC{}] at 480p. When \hp H+ estimates the focal length from full-size frames, it is [\nMtCfLoA, \nMtCfHiA{}], [\nMtCfLoB, \nMtCfHiB{}] and [\nMtCfLoC, \nMtCfHiC{}].
Fine-tuning \pif helps most on Bonn at 360p, where the error falls from \nMtBonnPub{} to \nMtBonnOurs.

\paragraph{Our focal length in \hp.}
The metric depth of \hp H+ also benefits from our estimate of the focal length (\cref{sec:s-focal}). When the focal length that \hp H+ estimates from full-size frames is replaced by the one that our network estimates from low-resolution frames, the average AbsRel of \hp H+ falls from \nMtHfA{} to \nMtHoA{} at 240p, from \nMtHfB{} to \nMtHoB{} at 360p and from \nMtHfC{} to \nMtHoC{} at 480p. For reference, we also use the true focal length, which is known from the camera calibration of each dataset. The average is then \nMtHtA, \nMtHtB{} and \nMtHtC. An estimate can give a lower error than the true value because errors in the focal length and in the predicted depth partly cancel.

\begin{table*}[t]
  \centering\footnotesize
  \setlength{\tabcolsep}{2.8pt}
  \input{tables/s_metric}
  \caption{\textbf{Metric depth without alignment.} AbsRel per dataset and averaged over the three datasets (lower is better), and $\delta_1$ in percent, averaged over the three datasets (higher is better). Best values of the models that estimate the metric scale themselves are bold, second-best underlined. Full-size focal length: estimated from full-size frames. In the last two rows, \hp H+ is given an external focal length: our estimate (\cref{sec:s-focal}) or, for reference, the true one from the camera calibration of the dataset.}
  \label{tab:s-metric}
\end{table*}

%% file: tables/s_metric.tex
\begin{tabular}{@{}l*{3}{ccccc}@{}}
\toprule
 & \multicolumn{5}{c}{240p} & \multicolumn{5}{c}{360p} & \multicolumn{5}{c}{480p} \\
\cmidrule(lr){2-6}\cmidrule(lr){7-11}\cmidrule(l){12-16}
Method & KITTI & Bonn & NYUv2 & Mean & $\delta_1$ & KITTI & Bonn & NYUv2 & Mean & $\delta_1$ & KITTI & Bonn & NYUv2 & Mean & $\delta_1$ \\
\midrule
\pif with its refiner & \underline{.084} & .185 & .124 & .131 & 81.3 & .120 & .210 & .119 & \underline{.149} & 70.9 & .102 & \underline{.153} & .098 & .118 & 81.3 \\
MoGe-3 & .227 & .222 & \textbf{.097} & .182 & 57.7 & .227 & \underline{.191} & \textbf{.088} & .168 & 63.5 & .225 & .178 & \textbf{.084} & .162 & 66.4 \\
\hp L & .136 & .181 & .397 & .238 & 66.1 & .079 & .224 & .230 & .178 & 74.1 & .122 & .277 & .120 & .173 & 76.7 \\
\hp H+ & .151 & \underline{.136} & .276 & .188 & 75.0 & .078 & .220 & .201 & .166 & \underline{77.0} & .118 & .296 & .101 & .172 & 75.4 \\
\hp H+, full-size focal length & \textbf{.082} & .269 & \underline{.101} & .151 & 82.6 & .085 & .291 & \underline{.104} & .160 & 76.3 & \underline{.080} & .289 & .101 & .157 & 77.4 \\
\midrule
\pif + \method & .103 & \textbf{.079} & .128 & \underline{.103} & \textbf{93.4} & \underline{.071} & .295 & .137 & .168 & 60.2 & \textbf{.067} & .167 & .102 & \underline{.112} & \underline{82.8} \\
Tuned \pif + \method & \underline{.084} & \textbf{.079} & .134 & \textbf{.099} & \underline{93.3} & \textbf{.069} & \textbf{.188} & .120 & \textbf{.126} & \textbf{84.5} & .083 & \textbf{.093} & \underline{.096} & \textbf{.091} & \textbf{95.2} \\
\midrule
\hp H+, our focal length & .098 & .077 & .110 & .095 & 94.9 & .100 & .055 & .098 & .084 & 96.0 & .088 & .078 & .083 & .083 & 96.9 \\
\hp H+, true focal length & .088 & .092 & .088 & .089 & 96.8 & .104 & .111 & .092 & .102 & 96.8 & .090 & .109 & .088 & .096 & 97.3 \\
\bottomrule
\end{tabular}

%% file: sections/s_examples.tex
\section{Additional examples}
\label{sec:s-examples}

\Cref{fig:s-ex-hplus} compares \pif with \method to \hp H+ on people and animals in five dynamic scenes. \Cref{fig:s-ex-refiners} compares the refinement methods on the depth of three base models. \Cref{fig:s-ex-sizes} shows the two scenes of Fig.~6 of the main text at all three resolutions, and \cref{fig:s-ex-real} shows two real videos.

\paragraph{Selection of the examples.}
We selected the examples by hand, giving priority to people and animals, and marked regions in which the differences are visible in print. The F1 gain in a marked region is therefore often larger than in the entire sequence.
For entire sequences, the gains are close to the median or above it. At 360p, \method increases the F1 of the sequence in Fig.~5 of the main text by \exGain{} points on average over the five base models; the median over all 87 sequences is \exGainMed.
On the two sequences in Fig.~6, \method outperforms the second-best refinement method by \exLeadA{} and \exLeadB{} points; the median is \exLeadMed.